\documentclass[11pt]{article}

\usepackage[margin=0.92in,headheight=22pt]{geometry}
\usepackage[utf8]{inputenc}
\usepackage[T1]{fontenc}
\usepackage{lmodern}
\usepackage{microtype}
\usepackage{amsmath,amssymb,amsthm,mathtools}
\usepackage{booktabs,multirow,array,tabularx}
\usepackage{graphicx}
\usepackage{xcolor}
\usepackage{enumitem}
\usepackage[authoryear,round]{natbib}
\usepackage[colorlinks=true,linkcolor=HegelNavy,citecolor=HegelSteel,urlcolor=HegelSage]{hyperref}
\hypersetup{pdftitle={The Hegel Machine: Epistemic Recursive Self-Improvement Where the History of Assumptions Is the Theory Itself},pdfauthor={Yifan Zhang, Liang Zheng, Haoming Li, Qifan Zhang}}
\usepackage{caption}
\usepackage{subcaption}
\usepackage[most]{tcolorbox}
\usepackage{algorithm}
\usepackage{algpseudocode}
\usepackage{placeins}
\usepackage{fancyhdr}

\definecolor{HegelNavy}{HTML}{1E3A5F}
\definecolor{HegelInk}{HTML}{243447}
\definecolor{HegelSage}{HTML}{2B6E63}
\definecolor{HegelSageBg}{HTML}{EBF4F2}
\definecolor{HegelPlum}{HTML}{5A5296}
\definecolor{HegelPlumBg}{HTML}{F2F0FA}
\definecolor{HegelSteel}{HTML}{4B7299}
\definecolor{HegelSurface}{HTML}{F7F9FC}
\definecolor{HegelBorder}{HTML}{D4DCE6}
\definecolor{HegelMuted}{HTML}{5A6B7D}

\DeclareCaptionLabelSeparator{bar}{\;\textbar\;}
\renewcommand{\headrulewidth}{0.4pt}
\renewcommand{\headrule}{\hbox to\headwidth{\color{HegelBorder}\leaders\hrule height \headrulewidth\hfill}}
\newtcolorbox{abstractbox}{%
  colback=HegelSurface,
  colframe=HegelBorder,
  boxrule=0.6pt,
  borderline west={2.4pt}{0pt}{HegelSage},
  arc=3pt,
  left=9pt,right=9pt,top=6pt,bottom=6pt,
  before skip=1pt,after skip=5pt
}

\newtcolorbox{insightbox}[2][]{%
  colback=HegelSageBg,
  colframe=HegelSage,
  coltitle=white,
  fonttitle=\bfseries\small,
  title=#2,
  arc=3pt,
  boxrule=0.75pt,
  left=8pt,right=8pt,top=6pt,bottom=6pt,
  #1
}

\newtcolorbox{tracebox}[2][]{%
  colback=HegelPlumBg,
  colframe=HegelPlum,
  coltitle=white,
  fonttitle=\bfseries\small,
  title=#2,
  arc=3pt,
  boxrule=0.75pt,
  left=8pt,right=8pt,top=6pt,bottom=6pt,
  #1
}

\newtheorem{definition}{Definition}
\newtheorem{proposition}{Proposition}

\title{\vspace{-3.4em}{\color{HegelNavy}\rule{\textwidth}{1.5pt}}\\[0.32em]
\bfseries\LARGE\color{HegelNavy} The Hegel Machine:\\[0.12em]
\large\color{HegelInk} Epistemic Recursive Self-Improvement\\[0.02em]
Where the History of Assumptions Is the Theory Itself}

\author{\color{HegelInk}\textbf{Yifan Zhang}$^{1}$,\;\; \textbf{Liang Zheng}$^{1}$,\;\; \textbf{Haoming Li}$^{2}$,\;\; \textbf{Qifan Zhang}$^{3}$\\[-0.08em]
\footnotesize\color{HegelMuted}$^{1}$Central South University \;·\; $^{2}$Shanghai Jiao Tong University \;·\; $^{3}$Monash University Malaysia\\[-0.18em]
\footnotesize\color{HegelMuted}\href{mailto:erzhu419@gmail.com}{\texttt{erzhu419@gmail.com}},\; \href{mailto:zhengliang@csu.edu.cn}{\texttt{zhengliang@csu.edu.cn}},\; \href{mailto:lihaoming@sjtu.edu.cn}{\texttt{lihaoming@sjtu.edu.cn}},\; \href{mailto:zhangqifan0419@gmail.com}{\texttt{zhangqifan0419@gmail.com}}}
\date{\vspace{-0.60em}\small\color{HegelMuted}Preprint · December 2026 \;·\; Code: \href{https://github.com/erzhu419/Assumption-Agent}{\texttt{github.com/erzhu419/Assumption-Agent}}\vspace{-0.95em}}

\begin{document}
\maketitle
\thispagestyle{plain}
\vspace{-1.35em}

\begin{abstractbox}
\footnotesize\setlength{\parskip}{0.14em}\noindent\textbf{\color{HegelNavy}Abstract.}\quad
Science neither discards refuted theories to keep only the latest winner nor replays raw laboratory logs before every calculation. When an anomaly breaks a law, scientists narrow its domain of validity, keep the older equation where it still holds, and lift shared structure into a broader concept. Continual LLM agents instead sit at two brittle extremes: appending raw history inflates compute and degrades under drift, while flat memory archives lose the causal lineage needed to tell parameter drift from structural failure, upgrade shared abstractions safely, or keep old laws active as fast limiting cases.

\vspace{0.08em}\noindent
We introduce the \textbf{Hegel Machine}, an \emph{epistemic recursive self-improvement} (epistemic RSI) architecture built on our adaptation of \citet{hegel1892lectures}'s thesis: \emph{the history of assumptions is the theory itself}. Rather than rewriting agent code, it compiles past assumptions into executable structure, replacing winner-retaining \emph{Tree of Hypotheses} search with a \textbf{Tree-as-a-Hypothesis}: a living, versioned theory graph $\mathcal{H}_t$ (coupling genealogical edges with cross-domain links) paired with a contextual revision policy $\pi_t$. On structural anomalies, it executes operational \emph{Aufhebung} (sublation): narrowing broken scopes, preserving older fits as fast limiting cases, and lifting shared invariants across related domains under parsimony, identifiability, and localized dependency verification.

\vspace{0.08em}\noindent
Across 384 controlled runs (312 online streams plus 72 offline batch references) over four reasoning tiers under a shared solver, the Hegel Machine beats raw-history prompting on every tier at lower token cost. Against a structured \emph{Flat Archive}, it raises \texttt{GPT-6.2-Sol} online utility by $+3.58$ pp ($p=0.00390$, $N=24$; $+1.59$ pp, $p=0.0833$ on \texttt{Astra}, $N=16$), beats \emph{Self-Refine} on \texttt{Sol} ($+3.66$ pp, $p=9.63\times 10^{-4}$), cuts frontier LLM calls by $43$--$45\%$ via zero-call reuse, lowers composite Family~B degradation by $4.3\times$ ($0.0076$ vs.\ $0.0326$; local-only arms score $0.0058$--$0.0059$ without sharing), and lifts 4-shot valid-prior utility by $+13.5$ to $+26.9$ pp. Paired $2\times 2$ ablations on \texttt{Sol} isolate $+24.16$ pp ($p=1.19\times 10^{-7}$) in enabling the living-graph package $\mathcal{H}_t$ over \emph{Local + Policy}, while outer policy adaptation $\pi_t$ remains inconclusive ($+1.44$ pp, $p=0.169$). Across 90 passive real-world runs, it cuts unseen yacht wave-drag $\log(1{+}R_r)$ error by $3.3\times$ vs.\ \emph{Flat Archive} (all-8 short means trail \emph{Bare Prefix} by $0.38$ pp when two failed terminal probes in one stream with three logged errors score zero) and achieves the lowest aggregate token cost with $65\%$ smaller peak prompts on longer multi-family streams, while exposing backbone-dependent accuracy trade-offs and high-regime extrapolation tails.
\end{abstractbox}

\vspace{0.02em}
\noindent\begin{minipage}{\textwidth}
  \centering
  \captionsetup{hypcap=false,font=footnotesize}
  \includegraphics[width=0.87\textwidth]{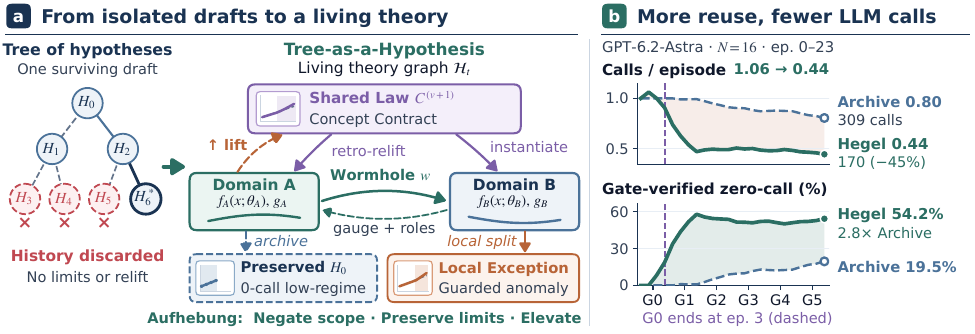}
  \captionof{figure}{\textbf{From Tree of Hypotheses to Tree-as-a-Hypothesis.}
  \textbf{(a)} Winner-retaining tree search (left) discards falsified drafts. The Hegel Machine (right) keeps its causal genealogy executable in a living theory graph coupling shared Concept Contracts, typed cross-domain Wormholes, preserved zero-call limiting cases, and guarded local exceptions.
  \textbf{(b)} Empirical epistemic amortization on flagship \texttt{GPT-6.2-Astra} ($N=16$, 24 episodes): cumulative LLM calls per episode fall from a Generation~0 peak of $1.06$ to $0.44$ by episode~23 ($170$ vs.\ $309$ calls, $-45\%$), while cumulative gate-verified zero-call closure reaches $54.2\%$ ($2.8\times$ \emph{Flat Archive}).}
  \label{fig:hero}
\end{minipage}
\clearpage

\section{Introduction and Intellectual Genesis}
\label{sec:intro}

Relativity did not make Newtonian mechanics useless. It narrowed where Newton's equations apply while keeping them intact as an accurate low-velocity limit ($v \ll c$). No civil engineer solves Einstein's field equations to design a bridge. Science neither throws out superseded theories nor copies raw laboratory notebooks into working memory before every calculation. Instead, it \emph{sublates} them: revoking an over-broad claim of universality, keeping the older equation as a fast limiting approximation, and lifting shared invariants into a broader law.

Continual large language model (LLM) agents fail at both ends of this spectrum. \emph{Bare Prefix} conditioning appends every past observation to the prompt, which drives up token cost and degrades performance when the underlying rules shift. \emph{Flat Archive}, iterative \emph{Self-Refine}, and graph-indexed passage-memory systems \citep{shinn2023reflexion,madaan2023selfrefine,wang2024voyager,gutierrez2024hipporag,gutierrez2025hipporag2} move per-domain models, critiques, or associative text graphs out of raw transcripts (though unbudgeted archive serialization that appends both observations and fitted state can still grow large over long multi-family horizons; Section~\ref{sec:long-real-science}). Neither flat dictionaries nor text-passage graphs maintain an executable causal lineage of scope-guarded laws that can upgrade a shared mathematical abstraction across related domains, retroactively lift older domains without corrupting unrelated ones, or keep an earlier equation active as a zero-call limiting case.

We introduce the \textbf{Hegel Machine}, an \textbf{epistemic recursive self-improvement (epistemic RSI)} architecture built on a computational thesis adapted from \citet{hegel1892lectures}:
\begin{quote}
\emph{Where Hegel wrote that ``the study of the history of Philosophy is the study of Philosophy itself'' \citep[p.~30]{hegel1892lectures}, continual machine discovery requires that \textbf{the history of assumptions is the theory itself}.}
\end{quote}
Whereas recent RSI agents rewrite their own source code, prompts, or evaluators, epistemic RSI improves an agent's future discovery capability by recursively reorganizing its executable knowledge into stronger, scope-bounded priors. Five design principles motivate the living theory graph at the core of our system.

\subsection{Five First-Principles Pillars}
\label{sec:genesis}

\paragraph{1. From Point Assumptions to Scoped Validity Regions.}
Chaotic physical systems quickly expose the fragility of bare point assumptions: an unguarded equation $f(x)$ carries no record of where it works or fails. Taking inspiration from robust optimization \citep{bental2009robust,bertsimas2011theory}, which replaces nominal point estimates with explicit uncertainty sets $\mathcal{U}$, we pair each executable mechanism $f$ with a covariate validity guard $g(x)$ and an error tolerance $\tau$, forming a scoped, falsifiable claim $(f, g, \tau)$. Unlike min--max robust optimization over parameter uncertainty, $g(x)$ specifies a physical domain of validity. When new data violate $(f, g, \tau)$, the agent chooses between two actions: \emph{reweight} parameters inside the current family, or \emph{split} the validity region into separate regimes.

\paragraph{2. Why Stronger Assumptions Make Deduction Easier.}
Mathematics and human reasoning share a useful tension: \emph{stronger assumptions make inference much easier}. Treating a solid as a rigid body or a planet as a point mass strips away infinite degrees of freedom and turns an intractable problem into a solvable law. Structural priors shrink the search space and improve sample efficiency, \emph{provided their scope stays falsifiable}. Otherwise, stored priors harden into systematic bias, a failure mode we test directly with adversarial-prior traps in Section~\ref{sec:results}. This distinction separates working laws from delusions:
\begin{insightbox}{Scoped Laws vs.\ Extrapolation Failures in Bounded Epistemology}
A \textbf{scoped law} is a hypothesis that has survived testing within its stated domain; an \textbf{extrapolation failure} arises when a local hypothesis is applied outside that domain, where error can blow up catastrophically. An accumulated web of falsifiable assumptions speeds up few-shot transfer only as long as incoming residuals can overturn mismatched priors. This creates the scoping trade-off examined in Section~\ref{sec:mdl} and tested in Section~\ref{sec:long-real-science}: optimistic falsification-driven scoping keeps a law broadly active until refuted (maximizing zero-call transfer when laws hold globally), while conservative covariate-hull scoping restricts predictions to observed support (giving up zero-call extrapolation to avoid tail blowups).
\end{insightbox}
Consider a simple developmental example. A learner conjectures $\text{red}(x) \Rightarrow \text{edible}(x)$, and poisonous red berries break that over-broad rule. A vague verbal patch (``some red berries are poisonous'') gives no predictive power, while an unconstrained guess (``berries that look like mushrooms are edible'') conflicts with background biological knowledge. Productive revision instead introduces a mediating feature, such as \emph{seed structure or botanical family} $z(x)$, that separates edible and poisonous berries under testable scope rules.

\paragraph{3. Recursive Assumptions and the Parallel to Reinforcement Learning.}
If good inference relies on strong structural priors, how can an agent bootstrap when it knows \emph{neither} the true laws $\mathcal{H}^*$ \emph{nor} the optimal revision policy $\pi^*$? Generalized Policy Iteration in reinforcement learning \citep{sutton2018rl} offers a natural analogy: knowing neither $Q^*$ nor $\pi^*$, an agent provisionally fixes one to improve the other ($Q^{\pi_k} \leftrightarrow \pi_{k+1}$). Scientific inquiry alternates in a similar way between object-level theories and methodological choices, such as switching from whole-system rewrites to single-variable edits after a failed revision. Continual symbolic revision lacks a stationary MDP contraction proof, but this analogy motivates pairing a living theory graph $\mathcal{H}_t$ with a generation-updated revision policy $\pi_t$, and testing in paired $2\times 2$ ablations how much gain comes from $\mathcal{H}_t$ versus $\pi_t$.

\paragraph{4. Cross-Domain Structural Morphisms Inspired by Category Theory.}
Most retrieval-augmented agents judge relatedness by lexical or embedding similarity ($x \approx y$). Yet deep scientific transfer often links domains with disjoint variables and units. \textbf{Le Chatelier's principle} in chemical equilibrium and \textbf{Lenz's law} in electromagnetic induction share no raw equations, yet both instantiate a \emph{negative-feedback morphism} in which an external disturbance induces an opposing response. Drawing inspiration from applied category theory \citep{spivak2014category,fong2019seven}, where cross-domain analogies act as typed, structure-preserving morphisms and shared abstract motifs (spans linking two domain schemas through a common core) rather than scalar proximities, we replace similarity retrieval with falsifiable structural transport. As a concrete, executable first realization rather than a full software-enforced functorial calculus, we formalize \emph{Generalized Wormholes} with explicit variable-role permutations, affine input/output gauge maps, pulled-back scope guards, and non-transitive error bounds.

\paragraph{5. Hegel's Principle and Tree-as-a-Hypothesis.}
Putting Pillars~1--4 together yields the representation in Figure~\ref{fig:hero}a. Rather than searching isolated drafts in a \emph{Tree of Hypotheses} and discarding losing branches, the Hegel Machine keeps a \textbf{Tree-as-a-Hypothesis}: a living, versioned, executable theory graph $\mathcal{H}_t$ (coupling genealogical ancestry edges with cross-domain wormhole links) in which shared ancestors, archived limiting cases, cross-domain wormholes, and falsification boundaries \emph{together form the active theory}. While routine local refits or abstentions execute only a subset of these steps, full structural revisions carry out operational Hegelian \textbf{\emph{Aufhebung} (sublation)}:
\begin{enumerate}[leftmargin=1.6em,itemsep=2pt]
  \item \textbf{Negation} (\emph{negare}): revoke the over-broad scope of a falsified law and trace blame along computational dependencies;
  \item \textbf{Preservation} (\emph{conservare}): keep the superseded empirical fit intact as a scope-guarded limiting case so returning regimes can close without calling the LLM;
  \item \textbf{Elevation} (\emph{elevare}): lift shared structure into a versioned Concept Contract or typed Generalized Wormhole, verified inside a fault-audited \textbf{Dynamic Revision Blanket} ($B_{\mathrm{edit}} \subseteq B_{\mathrm{verify}} \subseteq B_{\mathrm{inspect}}$) so unrelated domains stay undisturbed.
\end{enumerate}
In short, context-stuffing remembers raw transcripts and flat archives remember isolated patches; a living theory graph remembers the causal genealogy of where each law holds, why it broke, and how related laws change together.

\begin{table}[!htbp]
\centering
\caption{\textbf{Structural Comparison of Continual Discovery Paradigms.} Unlike stateless context conditioning, flat memory archives, iterative self-refinement, or offline wake--sleep program libraries, the Hegel Machine maintains a living genealogical theory graph with bounded local verification and online dialectical sublation.}
\label{tab:paradigm-compare}
\footnotesize
\setlength{\tabcolsep}{3pt}
\renewcommand{\arraystretch}{1.18}
\begin{tabularx}{\textwidth}{@{}>{\raggedright\arraybackslash}p{2.55cm}>{\raggedright\arraybackslash}p{2.35cm}>{\centering\arraybackslash}p{1.65cm}>{\centering\arraybackslash}p{1.88cm}>{\centering\arraybackslash}p{1.78cm}>{\raggedright\arraybackslash}X@{}}
\toprule
\textbf{Paradigm} & \textbf{Knowledge State} & \textbf{Preserves Limits?} & \textbf{Retroactive Relift?} & \textbf{Blanket Isolation?} & \textbf{Failure Mode Under Drift} \\
\midrule
Bare Prefix & Raw serialized prompt & Implicit & Re-derived (high cost) & $\times$ & Drift interference; high cost on long/weaker streams \\
Flat Archive & Per-domain dictionary & Partial & Near-zero & $\times$ & Isolated patches; unbudgeted archive prompt bloat \\
Self-Refine & Flat dict + 2-pass critique & Partial & $\times$ & $\times$ & More LLM calls without causal genealogy \\
Offline Program Library & Batch wake--sleep DSL & Pruned & Offline only & $\times$ & Assumes stationary offline task suite \\
\textbf{Hegel Machine} & \textbf{Living theory graph $\mathcal{H}_t$} & \textbf{$\checkmark$ (0-call)} & \textbf{$\checkmark$ (targeted)} & \textbf{$\checkmark$ (audited)} & \textbf{Weaker-proposer reuse drop; unguarded high-regime extrapolation} \\
\bottomrule
\end{tabularx}
\end{table}

\subsection{Summary of Contributions}
\label{sec:contributions}

Table~\ref{tab:paradigm-compare} summarizes how this design compares with existing continual-discovery systems. Our paper makes four contributions:
\begin{enumerate}[leftmargin=1.6em,itemsep=3pt]
  \item \textbf{Conceptual and Cognitive Formulation (Sections~\ref{sec:intro}--\ref{sec:cognitive}, \ref{sec:cog-synth}):} We formalize \emph{Tree-as-a-Hypothesis} with operational \emph{Aufhebung}, identify three gaps where continual falsification goes beyond fixed-grammar Bayesian cognitive models \citep{griffiths2024bayesian}, and connect our controlled and real-world findings back to those computational principles.
  \item \textbf{Executable Living-Tree Architecture and Conditional Guarantees (Section~\ref{sec:method}):} We build an executable theory graph that keeps valid older laws alive, revises shared concepts, transfers them across domains, probes disagreements when passive data tie, and verifies edits locally for complexity, empirical identifiability, and historical retention, backed by two conditional soundness propositions (Propositions~\ref{prop:schur} and~\ref{prop:blanket}).
  \item \textbf{Equal-Power Continual Discovery Benchmark (Section~\ref{sec:protocol}):} We construct a controlled benchmark spanning four non-stationary physical regimes, 15 episode modes, and two zero-call diagnostic suites in which all online baselines share the exact same regularized numerical optimizer.
  \item \textbf{Controlled Attribution and Real-World Evaluation (Section~\ref{sec:results}):} We evaluate the engine across 474 live runs (312 controlled online continual streams, 72 controlled offline batch references, and 90 passive real-world continual runs across short- and long-horizon physical and simulated archives), complemented by a 256-episode verification stress test and multi-effort robustness studies (Appendix~\ref{app:prior-study}). Controlled paired ablations isolate the combined living-graph package $\mathcal{H}_t$ as the main driver of online utility ($+24.16$ pp over \emph{Local + Policy}), while head-to-head comparisons against \emph{Flat Archive} establish frontier call amortization ($-43$--$45\%$), lower composite Family~B degradation ($4.3\times$), and higher 4-shot valid-prior utility; real-world archives demonstrate direct transfer and strong system-level token economy alongside clear accuracy and extrapolation boundaries.
\end{enumerate}

\section{Cognitive Motivation: Operational Demands Beyond Standard Fixed-Grammar Bayes}
\label{sec:cognitive}

Computational cognitive science studies scientific thinking at the computational level of analysis \citep{tenenbaum2011grow,griffiths2024bayesian}: what inductive problems a bounded mind faces, what representations support cross-domain generalization, and how finite thinkers allocate computation. Over two decades, this work has linked Bayesian Occam's razor \citep{mackay2003information}, causal graphical screening \citep{pearl2009causality}, hierarchical overhypotheses \citep{kemp2007learning,kemp2008discovery}, active inquiry, resource-rationality \citep{lieder2020resource}, and program-level rational constructivism \citep{goodman2008rational,gopnik2007bayesian,xu2013rational,rule2020child}.

Standard Bayesian cognitive models can represent regime-switching mixtures or growing program grammars in principle, yet practical online continual discovery under shifting physical laws highlights three operational gaps that shape our revision and verification architecture in Section~\ref{sec:method}:
\begin{enumerate}[leftmargin=1.6em,itemsep=2.5pt]
  \item \textbf{Keeping Superseded Laws Executable:} Under standard posterior updating over competing single-regime laws, posterior mass concentrates on the new winner $h_1$ and downweights the old law $h_0$ (even if $h_0$'s program remains stored, triggering it again requires either pre-specifying a regime-conditioned mixture or re-running inference). Continual discovery benefits from an explicit archive that keeps $h_0$ directly runnable as a scope-guarded empirical limiting case of $h_1$ at minimal representation-preference weight.
  \item \textbf{Localizing Verification Under Shared-Prior Edits:} Updating an abstract overhypothesis in a monolithic hierarchical model couples every descendant domain at once, creating a brittle trade-off between retroactive transfer and forgetting. A scalable engine needs to extend causal screening from random variables to \emph{symbolic program edits}, letting an upgraded abstraction relift compatible past domains while shielding unrelated families behind audited cut boundaries.
  \item \textbf{Treating Symbolic Synthesis as a Scarce Action:} Running fresh symbolic synthesis on every batch wastes compute and encourages overfitting on small samples. Combining Occam's razor with resource-rationality \citep{lieder2020resource} and library learning \citep{ellis2023dreamcoder} suggests invoking the LLM only when deterministic fitting over the living theory graph fails to explain incoming data within tolerance.
\end{enumerate}
Section~\ref{sec:method} turns these three requirements into executable graph operations and soundness conditions. After presenting our experiments in Section~\ref{sec:results}, Section~\ref{sec:cog-synth} maps each module and empirical pattern back to the themes of \citet{griffiths2024bayesian}.

\FloatBarrier
\section{Formal Framework: The Hegel Machine}
\label{sec:method}

We formulate continual scientific discovery over an online stream of episodes $e_0, e_1, \dots, e_{T-1}$ grouped into $G$ generations. At episode $t$, the environment reveals a public observation batch $\mathcal{O}_t = (d_t, \mathcal{F}_t, X_t, y_t, \tau_t)$ for an anonymized domain identifier $d_t \in \{1, \dots, M\}$, feature schema $\mathcal{F}_t$, design matrix $X_t \in \mathbb{R}^{n_t \times p_t}$, noisy targets $y_t \in \mathbb{R}^{n_t}$, and accuracy tolerance $\tau_t > 0$ (augmented in temporal-drift regimes by an observable time coordinate $c_t \in [0, 2]$), together with a public coordinate box $\mathcal{B}_t$ bounding any active queries to the measurement oracle $\mathcal{Q}_t$. No private family labels, regime indicators, or ground-truth generators are exposed. After updating its internal state, the agent predicts held-out evaluation probes for $d_t$ and historical retention probes before episode $t+1$ arrives.

Before defining the formal objects below, keep one concrete example in mind (illustrated later in Figure~\ref{fig:aufhebung-loop}a). Suppose early low-speed measurements support a linear drag law $H_0: F = a v$. When a high-speed experiment breaks $H_0$, a quick piecewise patch $H_1$ can absorb the anomaly locally, but leaves a discontinuity at the boundary and teaches nothing to sibling domains. Operational \emph{Aufhebung} instead elevates the law to $H_2: F = a v + b v |v|$: it revokes $H_0$'s universal claim, keeps $H_0$ executable as a zero-call low-velocity limiting case inside the explicit tolerance band $|b|v^2 \le \tau$, lifts coupled domains sharing the same physics, and checks only the affected neighborhood so unrelated physical families stay untouched. Every module in Sections~\ref{sec:state}--\ref{sec:aufhebung} turns one part of that revision cycle into an audited graph operation.

\subsection{Living Theory State \texorpdfstring{$\mathcal{H}_t$}{H\_t}, MAP Pooling, and Wormhole Algebra}
\label{sec:state}

\begin{definition}[Living Theory State]
\label{def:state}
At episode $t$, the Hegel Machine maintains a versioned, executable theory graph
\[
\mathcal{H}_t = \bigl(V_t,\; E_t,\; \mathcal{C}_t,\; \mathcal{W}_t,\; \mathcal{D}_t\bigr),
\]
comprising five coupled structures:
\begin{itemize}[leftmargin=1.5em,itemsep=2pt]
  \item \textbf{Theory Nodes ($V_t$):} Each node $v \in V_t$ stores a domain binding $d(v)$ (or wildcard for abstract principles), a layer role (abstract principle, mechanism, scoped branch, or concept), an executable symbolic law $f_v(x; \theta_v)$ with bounded parameters $\theta_v$, a conjunction of applicability guards $g_v(x)$, an epistemic status $\sigma(v) \in \{\text{active}, \text{limiting-case}, \text{retired}\}$, a monotonic version counter, and an optional limiting-case parent pointer.
  \item \textbf{Genealogical and Dependency Edges ($E_t$):} Directed edges recording specialization, conservative generalization, limiting-case reduction, and shared concept bindings.
  \item \textbf{Concept Contracts ($\mathcal{C}_t$):} A versioned library of reusable $k$-ary parametric symbolic operators $C(u_1, \dots, u_k; \theta_C)$ paired with an optional multi-domain MAP prior $(\mu_C, R_C)$ (square-root precision matrix $R_C$) and per-parameter Schur identifiability status ($\text{identified}$, $\text{regularized}$, or $\text{unidentified}$).\footnote{Although the graph schema supports general $k$-ary contracts throughout, automated deferred instantiation was restricted to unary contracts on the controlled and short-archive suites and extended to $k$-ary instantiation with in-place version upgrades for long multi-family horizons (Section~\ref{sec:aufhebung}).}
  \item \textbf{Generalized Wormholes ($\mathcal{W}_t$):} Typed cross-domain structural morphisms $w: v_a \to v_b$ specifying a variable-role routing matrix $P_w$ (per-donor-role coordinate selection, reducing to a permutation matrix in the bijective case), affine input/output gauge parameters $(s_w, t_{0,w}, A_w, b_w)$, pulled-back scope guard $g_w$, preservation contract $(\varepsilon_w, L_w)$, and revocation status.
  \item \textbf{Empirical Obligation Ledger ($\mathcal{D}_t$):} The cumulative archive of past observation batches $o \in \mathcal{D}_t$, storing validation status, cached prediction certificates, and accuracy tolerance $\tau_o$.
\end{itemize}
\end{definition}

\paragraph{Multi-Domain MAP Pooling and Unique-Input Support.}
When a Concept Contract $C$ with shared parameters $\theta$ binds to compatible domains $\mathcal{S}_C$ with local gauge or modifier parameters $\eta_d$, the canonical joint fitter first deduplicates exact copies and merges repeated identical inputs within each domain $d \in \mathcal{S}_C$. This produces unique-input support rows $\{(\tilde{x}_{d,i}, \tilde{y}_{d,i}, \tilde{\sigma}_{d,i})\}_{i=1}^{\tilde{n}_d}$ with precision-weighted response means and single-observation mean-precision scales:
\begin{equation}
\tilde{y}_{d,i} \;=\; \frac{\sum_{k=1}^{m_{d,i}} \sigma_{d,i,k}^{-2}\, y_{d,i,k}}{\sum_{k=1}^{m_{d,i}} \sigma_{d,i,k}^{-2}},
\qquad
\tilde{\sigma}_{d,i} \;=\; \sqrt{\frac{m_{d,i}}{\sum_{k=1}^{m_{d,i}} \sigma_{d,i,k}^{-2}}}.
\label{eq:dedup}
\end{equation}
By preserving single-observation variance instead of shrinking as $\sigma/\sqrt{m}$, Eq.~\eqref{eq:dedup} treats exact-coordinate revisits (keyed by domain, covariate vector, and observable time coordinate $c_t$ when present) as deduplicated replay obligations giving each distinct input one vote, rather than independent physical repeats whose standard error would shrink with $m$, while coinciding with raw batches whenever inputs are distinct. Over this replay-weighted support, the canonical optimizer solves a working Gaussian prior-anchored weighted least-squares objective:
\begin{equation}
\min_{\theta,\,\{\eta_d\}_{d \in \mathcal{S}_C}}
\;\sum_{d \in \mathcal{S}_C} \sum_{i=1}^{\tilde{n}_d} \frac{1}{\tilde{\sigma}_{d,i}^2}\bigl(\tilde{y}_{d,i} - f_{d}(\tilde{x}_{d,i};\,\theta,\eta_{d})\bigr)^2
\;+\; \bigl\|R_C(\theta - \mu_C)\bigr\|_2^2,
\label{eq:map-pool}
\end{equation}
where each raw batch scale uses public metadata ($\sigma_o = \max(\sigma_o^{\mathrm{pub},+},\, 0.20\tau_o)$ for $q=0.20, \tau_o \ge 5{\times}10^{-6}$; exact floors in Section~\ref{sec:mdl}), while raw obligations keep separate retention checks. Across our live runs, Hegel uses fixed donor-centered precision $R_C$ for partial pooling, frozen or fixed-strength priors for nested calibration, warm starts from $\hat{\theta}$ on direct shared-concept edits, exact incumbent evaluation without refitting when unchanged, and a dedicated residual objective for mixed cascades (mapped explicitly by pathway in Appendix~\ref{app:impl-notes}). For equal-power comparison on identical inputs and objectives, the same canonical solver also supports carrying a local Gauss--Newton Schur-marginalized precision approximation (active in the \emph{Flat Archive} baseline and given explicitly in Appendix~\ref{app:impl-notes}).

\paragraph{Executable Wormhole Evaluation and Non-Transitive Multi-Hop Composition.}
Motivated by typed morphisms and schema transport in applied category theory \citep{spivak2014category,fong2019seven}, a Generalized Wormhole $w: v_a \to v_b$ defines an affine transport operator $\mathcal{T}_w$ acting as a lens over function spaces: its input map $u_w$ maps target covariates $x$ to the donor schema, pulling donor guards $g_a$ back onto the target domain, evaluating donor law $f_a(u_w(x))$, and pushing predictions forward covariantly onto the target domain:
\begin{equation}
\begin{aligned}
u_w(x) &\;=\; \mathrm{diag}(s_w)\,P_w x + t_{0,w},
\qquad
(\mathcal{T}_w f_a)(x) \;=\; A_w\,f_a\bigl(u_w(x)\bigr) + b_w, \\
g_w^{\mathrm{eff}}(x) &\;=\; g_a\bigl(u_w(x)\bigr) \land g_{v_b}(x) \land g_w^{\mathrm{stored}}(x),
\end{aligned}
\label{eq:wormhole-eval}
\end{equation}
intersecting the pulled-back donor guard $g_a(u_w(x))$ with the target node's own scope and any stored wormhole constraints. Whereas exact algebraic morphisms compose strictly, approximate empirical laws are \emph{non-transitive}: along a flat multi-hop chain $v_0 \xrightarrow{w_1} v_1 \cdots \xrightarrow{w_k} v_k$ with independently defined reference functions $h_0, h_1, \dots, h_k$ on compatible pulled-back supports, let each hop carry a certified reference-to-reference preservation contract $(\varepsilon_j, L_{w_j})$ satisfying $\sup_x |h_j(x) - (\mathcal{T}_{w_j} h_{j-1})(x)| \le \varepsilon_j$ with raw output-amplification factor $L_{w_j}$ (reducing to $|A_{w_j}|$ for pure affine output chaining and generalizing to a coordinatewise operator Lipschitz bound under nested composition) and clamped multiplier $L_j = \max(1, L_{w_j})$. Defining the cumulative transport error of the initial donor predictor $f_0$ by $e_j := \sup_x |h_j(x) - (\mathcal{T}_{w_j}\cdots\mathcal{T}_{w_1} f_0)(x)|$ with initial donor discrepancy $e_0 := \sup_x |h_0(x) - f_0(x)|$, the triangle inequality yields $e_j \le \varepsilon_j + L_j e_{j-1}$. When $e_0 = 0$ (any nonzero $e_0$ adds $(\prod_{m=1}^{k} L_m)\,e_0$), hop budgets compose conservatively as
\begin{equation}
\varepsilon_{\mathrm{total}} \;=\; \sum_{j=1}^{k}\left(\prod_{m=j+1}^{k} L_m\right)\varepsilon_j.
\label{eq:wormhole-comp}
\end{equation}
Whenever $\varepsilon_{\mathrm{total}} > \tau_{\mathrm{target}}$ (up to numerical tolerance $10^{-12}$), multi-hop permissions downgrade to bounded candidate trial. By contrast, in live execution each stored edge records an empirical transfer RMSE against the fitted donor alongside a sampled amplification estimate (and regrouped stored compositions record $\max(1, L_{ab}L_{bc})$); thus Eq.~\eqref{eq:wormhole-comp} serves as a conservative operational heuristic unless chains are flattened and supplied with certified reference-to-reference budgets $\varepsilon_j$ and analytical Lipschitz constants on compatible pulled-back supports. Conservatively, Equation~\eqref{eq:wormhole-eval} implements the affine-gauge and role-permutation slice of cross-domain morphisms rather than general software-enforced Kan extensions or arbitrary natural transformations. Richer non-affine structural relations, such as symmetry, conservation, monotonicity, or negative-feedback spans like Le Chatelier--Lenz, remain for future category-theoretic and operator-level extensions (Section~\ref{sec:limitations}).

\subsection{Branch vs.\ Reweight: Phase Plane, Bit-Calibrated MDL, and Schur Screening}
\label{sec:mdl}

\begin{figure}[!htbp]
  \centering
  \includegraphics[width=\textwidth]{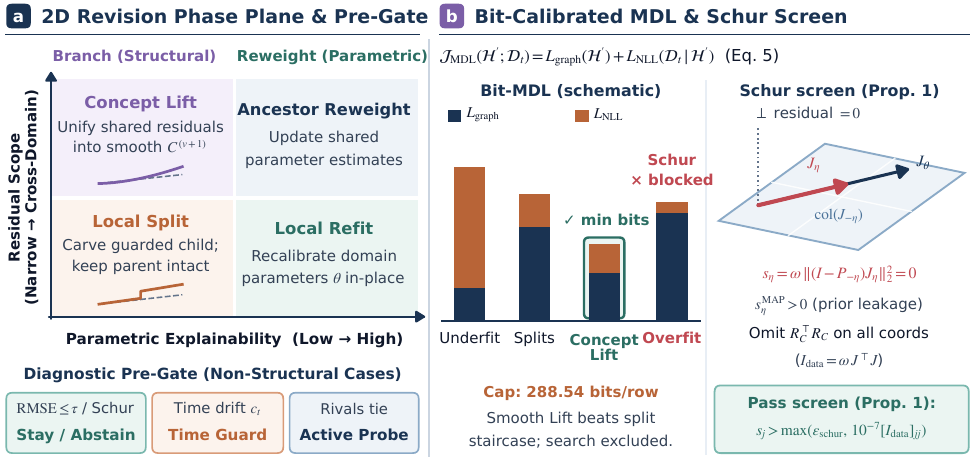}
  \caption{\textbf{Branch vs.\ Reweight: 2D Revision Phase Plane, Bit-Calibrated MDL, and Pure-Likelihood Schur Screening.}
  \textbf{(a)} Residual scope and parametric explainability separate quantitative updates (\emph{Ancestor Reweight}, \emph{Local Refit}) from structural edits (\emph{Local Split}, \emph{Concept Lift}), fronted by the three-case diagnostic pre-gate.
  \textbf{(b)} Schematic bit-calibrated MDL trade-off (Eq.~\ref{eq:mdl}, unresolved-anomaly cap $288.54$ bits/row, left) illustrating why one smooth \emph{Concept Lift} beats repeated local splits while search cost stays excluded, paired with the pure-likelihood Schur screen (Proposition~\ref{prop:schur}, right) showing geometrically why omitting $R_C^\top R_C$ on all coordinates blocks collinear local modifiers ($J_\eta \in \operatorname{col}(J_{-\eta}) \Rightarrow s_\eta = 0$) even when $s_\eta^{\mathrm{MAP}} > 0$.}
  \label{fig:phase-free-energy}
\end{figure}

A central rule of epistemic adaptation is that \textbf{a counterexample should not automatically spawn a new branch}. Unchecked branching turns a theory into an overfit lookup table. Every unresolved residual instead passes through a 2D revision phase plane (Figure~\ref{fig:phase-free-energy}a) and deterministic verification inside an isolated numerical evaluator.

Systematic anomalies separate along two axes: \emph{residual scope across domains} (narrow vs.\ cross-domain) and \emph{explainability within existing parametric families} (low vs.\ high). These two axes define four revision modes. When existing symbolic forms can absorb the residual, the engine performs quantitative updates (\emph{Ancestor Reweight} over shared concepts or \emph{Local Refit} on one domain) without branching. When existing forms fail systematically, narrow anomalies trigger \emph{Local Split} (carving a scope-guarded child while keeping the parent), while recurring cross-domain residuals trigger \emph{Concept Lift} (elevating a unified symbolic operator). Before structural branching runs, a \emph{Diagnostic Pre-Gate} handles three non-structural cases: residuals within tolerance $\tau_t$ or lacking parameter identifiability trigger calibrated \emph{Abstention}; temporal shifts with observable time $c_t$ route to time-window guards or explicit $c_t$-dependent laws instead of overwriting stationary laws; and underdetermined prefixes where rival laws tie on passive data trigger \emph{Disagreement Active Probing}.

\paragraph{Bit-Calibrated MDL Selection, Hard Retention, and Disagreement Probing.}
Three rules govern expansion versus compression (Figure~\ref{fig:phase-free-energy}b):
\begin{enumerate}[leftmargin=1.6em,itemsep=2pt]
  \item \textbf{Minimal Structural Commitment (Optimistic Scoping and the Scoping Duality):} When errors stay within tolerance ($\mathrm{RMSE}_t \le \tau_t$) or candidate parameters fail Schur identifiability, the engine refuses to invent unsupported splits or guards, keeping the broadest validated scope. (Small-sample $\mathrm{AIC}_c$ is logged only as a support diagnostic and flagged inapplicable when $n \le k_{\mathrm{eff}} + 1$; candidate ranking relies on Eq.~\ref{eq:mdl}.) This optimistic falsification-driven rule favors zero-call reuse when an early law holds globally. Its deliberate downside is leaving a locally verified fit unguarded outside its observed covariates until a high-regime counterexample arrives, a trade-off against conservative covariate-hull scoping that reappears directly in our real-world extrapolation diagnostics (Section~\ref{sec:long-real-science}).
  \item \textbf{Bit-Calibrated MDL Selection Criterion (Epistemic--Search Separation):} Motivated by minimum description length \citep{mackay2003information,grunwald2019mdl}, every gate-passing candidate $\mathcal{H}'$ is ranked by an ordered piecewise structural score that excludes search cost. Letting $\mathcal{D}_t^{\mathrm{uniq}}$ retain the earliest representative of each equal-content observation/replay equivalence class (distinct from the per-coordinate fitting support of Eq.~\ref{eq:dedup}), and letting $q > 0$ denote the configured noise-scale ratio (default $q = 0.20$, distinct from the implemented per-obligation scale $\sigma_o = \max\bigl(\sigma_o^{\mathrm{pub},+},\, \max(q, 10^{-4})\max(\tau_o, 10^{-6}),\, 10^{-6}\bigr)$, where unavailable, non-finite, or nonpositive public noise contributes $\sigma_o^{\mathrm{pub},+}=0$, reducing to $\max(\sigma_o^{\mathrm{pub},+}, q\tau_o)$ on our evaluated regime $q=0.20, \tau_o \ge 5\times 10^{-6}$),
  \begin{equation}
  \begin{aligned}
  \mathcal{J}_{\mathrm{MDL}}(\mathcal{H}'; \mathcal{D}_t)
  &\;=\; L_{\mathrm{graph}}(\mathcal{H}') \;+\; \frac{1}{2\ln 2}\sum_{o \in \mathcal{D}_t^{\mathrm{uniq}}} \ell_o(\mathcal{H}'), \\[2pt]
  \ell_o(\mathcal{H}')
  &\;=\; \begin{cases}
  n_o\,\bigl(4.0 / \max(q, 10^{-3})\bigr)^2, & \text{(1a) invalid on never-validated unres./ref.\ } o, \\[2pt]
  +\infty, & \text{(1b) structurally invalid on any other } o, \\[2pt]
  +\infty, & \text{(2) structurally valid, non-finite } \hat{y}_o(\mathcal{H}'), \\[2pt]
  \displaystyle\sum_{i=1}^{n_o} \left(\frac{y_{o,i} - \hat{y}_{o,i}(\mathcal{H}')}{\sigma_o}\right)^2, & \text{(3) structurally valid and finite on } o.
  \end{cases}
  \end{aligned}
  \label{eq:mdl}
  \end{equation}
  Here \emph{structurally valid} means $\mathcal{H}'$ returns an in-scope valid status, a nonempty explanation path, and $n_o$ outputs; branches are evaluated strictly in order (1a)$\to$(1b)$\to$(2)$\to$(3). For a structurally invalid return, branch~(1a) applies whenever obligation $o$ exists in the ledger, has never been validated (\texttt{ever\_validated = False}), and carries status \texttt{unresolved} or \texttt{refuted} (a reachable status when a new failed observation enters a domain where a different observation was previously validated); thus a structurally invalid return with no active predictor (carrying NaN placeholders) receives the bounded cap in~(1a) rather than falling into~(2). We call Eq.~\eqref{eq:mdl} a \emph{bit-calibrated MDL criterion} rather than a universal prefix-free code because it uses two explicit engineering conventions. First, the evidence term $L_{\mathrm{NLL}}(\mathcal{D}_t \mid \mathcal{H}') = \frac{1}{2\ln 2}\sum_{o \in \mathcal{D}_t^{\mathrm{uniq}}} \ell_o(\mathcal{H}')$ charges $n_o(4.0/\max(q, 10^{-3}))^2$ ($400$ per row, i.e., $400/(2\ln 2) \approx 288.54$ bits/row at default $q = 0.20$) in branch~(1a), $+\infty$ in branches~(1b) and~(2), and ordinary squared standardized residuals (scaled by $\sigma_o$, combining fresh blanket evaluations with cached certificates outside the blanket) in branch~(3). Second, $L_{\mathrm{graph}}(\mathcal{H}')$ assigns explicit representation-preference weights (tabulated in Appendix~\ref{app:impl-notes}): each active or referenced Concept Contract pays its structural, expression, guard, and free-parameter weights \emph{once}; active domain predictors pay fixed node, role-binding, guard, equation, and local-parameter weights; unreferenced archived limiting cases carry a $0.25$--$0.35$-bit index weight; and concept calls pay $0.75$ bits versus $6.0$ bits for ad-hoc domain-to-domain wormholes (encoding a preference for factored graph reuse rather than physical storage compression). Exact score ties break by intrinsic action cost.
  Separately from Eq.~\eqref{eq:mdl}, a structural revision commits only if it resolves episode $t$ (except conservative no-change or historical-repair updates) and passes a data-computed conservative-extension certificate verified over the affected nodes and obligations (Appendix~\ref{app:impl-notes}). That separate hard retention gate enforces tolerance-calibrated historical retention ($\mathrm{RMSE}_o(\mathcal{H}') \le \tau_o$ on every previously validated obligation $o \in \mathcal{D}_t^{\mathrm{val}}$, even when $\ell_o(\mathcal{H}')$ is finite), together with anti-bloat and strict score reduction on \emph{Collapse}, while logging six quantitative diagnostics: old-success preservation, residual explanation gain, limiting-case reduction fidelity, score delta, novel-prediction readiness, and worst-case historical regression.
  \item \textbf{Finite-Pool Disagreement Active Probing:} Following disagreement-based active learning \citep{cortes2019disagreement}, when rival valid hypotheses $h_1, h_2$ tie on passive observations, the agent evaluates a finite candidate pool $\mathcal{P}_t \subset \mathcal{B}_t$ inside the public coordinate box and queries up to four points (at most one budgeted query per episode). It prioritizes maximal disagreement $\max_{x \in \mathcal{P}_t} |h_1(x) - h_2(x)|$ with spatial diversification (falling back to space-filling points when rivals are absent) to falsify the wrong branch.
\end{enumerate}

\paragraph{Preventing Phantom Identifiability via Pure-Likelihood Schur Screening.}
A local parameter $\eta$ can fail first-order empirical identifiability in two distinct ways. First, it can have zero first-order data sensitivity (for example, an additive modifier $\gamma u z$ on a batch where $z \equiv 0$, so $J_\eta = 0$), which gives zero local \emph{Gauss--Newton} information under both likelihood and MAP precision matrices (note that a general nonlinear observed Hessian can still be nonzero via residual-times-second-derivative terms). Second, a \emph{nonzero} local modifier can be locally collinear with a shared concept parameter $\theta$ (for example, a local scale factor redundant with a shared slope, so $J_\eta \in \operatorname{col}(J_\theta)$ with $J_\eta \neq 0$). Under a MAP Gauss--Newton precision matrix, whenever no unpenalized linear combination of the remaining Jacobian columns reproduces $J_\eta$, the inherited prior precision $R_C^\top R_C$ pins down $\theta$ and pushes the profiled local information (marginal precision under the local Gaussian approximation) of $\eta$ strictly above zero even though local observations carry zero independent information about $\eta$. We call this second artifact \emph{phantom identifiability}. To block both failure modes locally at the fitted point $\hat{\phi}$, we screen every free coordinate $\phi_j \in (\theta, \eta)$ using only the \textbf{pure-likelihood} empirical Fisher matrix $I_{\mathrm{data}}(\hat{\phi}) = \omega\,J(\hat{\phi})^\top J(\hat{\phi})$ on the active episode batch (with batch noise weight $\omega = \sigma_t^{-2}$, or equivalently $J^\top W J$ with $W = \mathrm{diag}(\tilde{\sigma}_i^{-2})$ on heteroscedastic pooled rows), omitting $R_C^\top R_C$ on \emph{all} coordinates including $\theta$:
\begin{equation}
s_j(\hat{\phi}) \;=\; \bigl[I_{\mathrm{data}}\bigr]_{j,j} - \bigl[I_{\mathrm{data}}\bigr]_{j,-j} \bigl[I_{\mathrm{data}}\bigr]_{-j,-j}^{+} \bigl[I_{\mathrm{data}}\bigr]_{-j,j}.
\label{eq:schur}
\end{equation}

\begin{proposition}[Pure-Likelihood Schur Screening and Prior Non-Leakage]
\label{prop:schur}
Let $J(\hat{\phi}) = [J_\theta(\hat{\phi}),\, J_\eta(\hat{\phi})] \in \mathbb{R}^{m \times p}$ be the Jacobian of a candidate law on $m$ deduplicated observed rows at fitted point $\hat{\phi}$ under standardized noise weight $\omega > 0$, and let $I_{\mathrm{data}}(\hat{\phi}) = \omega\,J(\hat{\phi})^\top J(\hat{\phi})$ omit $R_C^\top R_C$ on every coordinate. Then:
\begin{enumerate}[leftmargin=1.6em,itemsep=1pt]
  \item For any parameter $\phi_j$, $s_j(\hat{\phi}) = 0$ if and only if $J_{\cdot, j}(\hat{\phi}) \in \operatorname{col}(J_{\cdot, -j}(\hat{\phi}))$, which covers both zero local sensitivity ($J_{\cdot, j}(\hat{\phi}) = 0$) and exact local collinearity with shared parameters.
  \item In contrast, under the MAP Gauss--Newton precision $I_{\mathrm{MAP}} = I_{\mathrm{data}} + \mathrm{diag}(R_C^\top R_C, 0)$ with positive prior precision on $\theta$, parent prior certainty can push the profiled local information (Gaussian marginal precision) $s_\eta^{\mathrm{MAP}}$ of a nonzero collinear local modifier $\eta$ strictly above zero whenever no zero-prior-penalty linear combination of the remaining columns reproduces $J_\eta$ (shown explicitly in Appendix~\ref{app:proofs}). In exact arithmetic at fixed $\hat{\phi}$, gating empirical support diagnostics and zero-call extrapolation checks on $s_j(\hat{\phi}) > \max\bigl(\epsilon_{\mathrm{schur}},\, 10^{-7}\,[I_{\mathrm{data}}]_{j,j}\bigr)$ with absolute floor $\epsilon_{\mathrm{schur}} > 0$ (default $10^{-6}$) removes this prior leakage locally at $\hat{\phi}$.
\end{enumerate}
\end{proposition}
Proposition~\ref{prop:schur} is a local first-order test evaluated at a fixed fitted point $\hat{\phi}$ in exact arithmetic: the prior can still influence the fitted point $\hat{\phi}$, the absolute floor $\epsilon_{\mathrm{schur}}$ depends on parameter units, active parameter bounds or discrete symmetries are outside first-order local screening, and finite-precision truncated-pseudoinverse behavior (relative singular-value cutoff $10^{-8}$) is documented in Appendix~\ref{app:impl-notes}. The proof is in Appendix~\ref{app:proofs}.

\subsection{Fault-Audited Dynamic Revision Blanket and Conditional Soundness}
\label{sec:blanket}

\begin{figure}[!htbp]
  \centering
  \includegraphics[width=\textwidth]{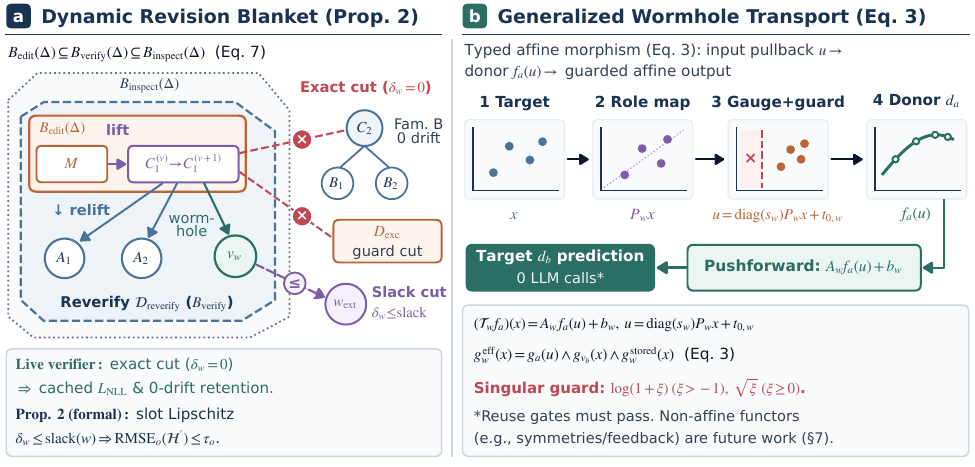}
  \caption{\textbf{Fault-Audited Dynamic Revision Blanket and Typed Affine Wormhole Transport.}
  \textbf{(a)} Nested revision blanket ($B_{\mathrm{edit}} \subseteq B_{\mathrm{verify}} \subseteq B_{\mathrm{inspect}}$, Eq.~\ref{eq:blanket}) combining upward Concept Lift ($M \to C_1$), downward relifting ($A_1, A_2$), and horizontal wormhole verification. Live runs enforce exact decoupling cuts ($\delta_w = 0$) to shield Family~B and guarded exception $D_{\mathrm{exc}}$; Proposition~\ref{prop:blanket} extends retention soundness to certified slack cuts ($\delta_w \le \mathrm{slack}(w)$).
  \textbf{(b)} Typed affine-gauge Generalized Wormhole pipeline (Eq.~\ref{eq:wormhole-eval}): target inputs $x$ pull back via role routing $P_w$ (coordinate selection/permutation) and affine input gauge $u = \mathrm{diag}(s_w) P_w x + t_{0,w}$ through donor and singular-primitive domain guards ($\log(1{+}\xi)$, $\sqrt{\xi}$) to evaluate donor law $f_a(u)$, then push forward via $A_w f_a(u) + b_w$ at zero LLM calls once reuse gates pass.}
  \label{fig:blanket-wormhole}
\end{figure}

Re-verifying every historical obligation on every edit scales poorly, while checking only the mutated leaf risks silent regression on coupled domains. Given a candidate structural diff $\Delta$ around conflict node $M$, the Hegel Machine builds three nested node sets over the dependency and wormhole graph $E_t \cup \mathcal{W}_t$ (Figure~\ref{fig:blanket-wormhole}a):
\begin{equation}
B_{\mathrm{edit}}(\Delta) \;\subseteq\; B_{\mathrm{verify}}(\Delta) \;\subseteq\; B_{\mathrm{inspect}}(\Delta).
\label{eq:blanket}
\end{equation}
Here $B_{\mathrm{edit}}(\Delta)$ holds directly mutated nodes and concepts; $B_{\mathrm{verify}}(\Delta)$ expands along upward concept attribution, downward dependent domains, and horizontal Generalized Wormhole links; and $B_{\mathrm{inspect}}(\Delta)$ adds boundary neighbors and role-compatible historical domains inspected for candidate retrieval without polluting verification certificates.

During live candidate verification, the engine uses the conservative exact-decoupling set $B_{\mathrm{verify}}^{\mathrm{exact}}(\Delta)$ ($\delta_w(o) = 0$), re-evaluating every obligation whose bound nodes, version counters, guards, routing paths, or cached certificates depend on $B_{\mathrm{verify}}^{\mathrm{exact}}(\Delta)$ (guaranteeing exact cached $L_{\mathrm{NLL}}$ and retention parity). Pre-revision inspection uses per-edge Lipschitz bounds to prune retrieval traversal. As a theoretical generalization beyond exact decoupling, Proposition~\ref{prop:blanket} considers a smaller pruned verification set $B_{\mathrm{verify}}(\Delta) \subseteq B_{\mathrm{verify}}^{\mathrm{exact}}(\Delta)$ whose reverified obligations $\mathcal{D}_{\mathrm{reverify}}(\Delta)$ cover every obligation anchored inside $B_{\mathrm{verify}}(\Delta)$ or whose guards, routing paths, or cached certificates changed, establishing the topological DAG Lipschitz envelope under which exterior obligations $o \in \mathcal{D}_t^{\mathrm{val}} \setminus \mathcal{D}_{\mathrm{reverify}}(\Delta)$ stay retention-sound. Outward pruning stops at the outgoing cut set $\partial B_{\mathrm{out}}(\Delta) := \{e=(u \to z) \in E_{\mathrm{act}} : u \in B_{\mathrm{verify}}(\Delta),\, z \notin B_{\mathrm{verify}}(\Delta)\}$ under either of two conditions: (i) \emph{exact structural decoupling} on obligation $o$, meaning the connecting wormhole's effective guard evaluates false on $o$'s routed inputs or its computational dependency edge is inactive under an active interventional query; or (ii) a \emph{topological DAG Lipschitz certificate}.

The intuition behind our pruning bound is simple: if the worst-case ripple crossing the blanket boundary stays smaller than a downstream obligation's remaining error margin ($\mathrm{slack}$), that obligation cannot cross its tolerance and needs no re-verification. Formally, fix any previously validated obligation $o \in \mathcal{D}_t^{\mathrm{val}} \setminus \mathcal{D}_{\mathrm{reverify}}(\Delta)$ ($\mathrm{RMSE}_o(\mathcal{H}_t) \le \tau_o$) anchored at node $w = v(o) \notin B_{\mathrm{verify}}(\Delta)$ whose evaluation routing path and guards are unchanged, and let $X_o^{\mathrm{routed}}(u)$ be the union of all transformed inputs evaluated at node $u$ across every invocation along $o$'s routing path. To handle both reconverging DAG paths and repeated calls to the same parent inside one node (such as $w(x)=u(x)+u(x+1)$), let $\mathcal{I}_{\partial}(z)$ and $\mathcal{I}_{\mathrm{int}}(z)$ index every active non-decoupled parent invocation slot entering any exterior node $z \notin B_{\mathrm{verify}}(\Delta)$ from a boundary node $u \in B_{\mathrm{verify}}(\Delta)$ or an unedited exterior node $p \notin B_{\mathrm{verify}}(\Delta)$. Over the directed acyclic evaluation subgraph reachable from $B_{\mathrm{edit}}(\Delta)$, we define $\delta_z(o)$ recursively in topological order for every exterior node $z \notin B_{\mathrm{verify}}(\Delta)$ and impose the slack test at the terminal anchor $w = v(o)$:
\begin{equation}
\delta_z(o) :=
\sum_{\iota=(u \to z) \in \mathcal{I}_{\partial}(z)} L_\iota(o)\,\varepsilon_\iota(o)
+ \sum_{\iota=(p \to z) \in \mathcal{I}_{\mathrm{int}}(z)} L_\iota(o)\,\delta_p(o),
\qquad
\delta_w(o) \le \mathrm{slack}(o) := \tau_o - \mathrm{RMSE}_o(\mathcal{H}_t),
\label{eq:lip-stop}
\end{equation}
with $\delta_z(o) = 0$ if $z$ has no active ancestors in $B_{\mathrm{edit}}(\Delta)$ (when boundary bounds $\varepsilon_\iota$ and slot constants $L_\iota$ hold uniformly across all obligations anchored at $w$, the terminal condition simplifies to $\delta_w \le \min_{o \in \mathcal{D}^{\mathrm{val}}(w)}(\tau_o - \mathrm{RMSE}_o(\mathcal{H}_t))$). Here $\sup_{x \in X_o^{\mathrm{routed}}(u)}|f'_u(x) - f_u(x)| \le \varepsilon_\iota(o)$ on each active boundary slot $\iota=(u \to z) \in \mathcal{I}_{\partial}(z)$ (covering every active edge in $\partial B_{\mathrm{out}}(\Delta)$ with its exact invocation multiplicity), and each $L_\iota(o)$ is a valid coordinatewise Lipschitz bound for slot $\iota$ across the mixed old/new parent-invocation hyperrectangle on $X_o^{\mathrm{routed}}(z)$.

\begin{proposition}[Conditional Bookkeeping Soundness of Blanket Retention Verification]
\label{prop:blanket}
Suppose candidate theory $\mathcal{H}'$ mutates only nodes in $B_{\mathrm{edit}}(\Delta)$, every previously validated obligation $o \in \mathcal{D}_t^{\mathrm{val}} \setminus \mathcal{D}_{\mathrm{reverify}}(\Delta)$ retains an unchanged valid evaluation routing path, fixed routed arguments (or explicit input-dependency edges represented in the DAG), unchanged active guards, and an existing passing cached certificate from $\mathcal{H}_t$, and every node $z \notin B_{\mathrm{verify}}(\Delta)$ on $o$'s active reachable subgraph from $B_{\mathrm{edit}}(\Delta)$ is either structurally decoupled on $o$'s routed inputs ($\delta_z(o) = 0$) or satisfies Eq.~\eqref{eq:lip-stop} with valid boundary bounds $\varepsilon_\iota(o)$ over $X_o^{\mathrm{routed}}(u)$ and valid mixed-input slot Lipschitz constants $L_\iota(o)$ over $X_o^{\mathrm{routed}}(z)$ covering every active invocation slot with exact multiplicity. Then every previously validated obligation $o \in \mathcal{D}_t^{\mathrm{val}} \setminus \mathcal{D}_{\mathrm{reverify}}(\Delta)$ satisfies $\mathrm{RMSE}_o(\mathcal{H}') \le \tau_o$. Consequently, under these certified assumptions, blanket-localized retention checking yields the same pass/fail retention verdict on $\mathcal{D}_t^{\mathrm{val}}$ as full-ledger re-verification.
\end{proposition}

Proposition~\ref{prop:blanket} tells us when checking only the affected neighborhood gives the exact same pass/fail retention verdict as re-verifying the entire history (proof in Appendix~\ref{app:proofs}): if an edit cannot reach a past prediction ($\delta_w(o) = 0$), its cached loss stays exact; if a bounded ripple can reach it ($\delta_w(o) > 0$), a certified error bound keeps that prediction within tolerance (while numerical $L_{\mathrm{NLL}}$ can shift within the envelope). Under the conservative exact-decoupling verifier used in our experiments, live frontier Hegel runs reverify $23.6$--$27.6\%$ of prior obligations on average; across all 144 instrumented streams in the 384-run controlled benchmark (Full Hegel 72, Local Fixed 24, Local + Policy 24, and Tree Only 24), $2{,}459$ non-trivial revisions logged blanket ratios and $311$ scheduled full-ledger parity recomputations (episodes~1, 12, and~23) passed with zero blanket-audit failures (Appendix~\ref{app:integrity}).

\subsection{Contextual Revision Policy \texorpdfstring{$\pi_t$}{pi\_t}, Closed-Loop Epistemic Revision, and Worked Trace}
\label{sec:aufhebung}

To coordinate reuse, active probing, and structural synthesis across episodes, we pair $\mathcal{H}_t$ with a lightweight contextual ranking policy $\pi_t$. From the public observation $\mathcal{O}_t$, conflict diagnosis, and inspection neighborhood $B_{\mathrm{inspect}}$, the engine extracts a standardized public feature vector $\psi_t$ covering conflict indicators, log error-to-tolerance ratio, interventional status, sample density, active graph counts, estimated blanket fraction, and obligation backlog. For each operator family $a \in \mathcal{A}$ (\emph{Local Refit}, \emph{Ancestor Reweight}, \emph{Local Split}, \emph{Concept Lift}, \emph{Retrospective Relift}, \emph{Concept Unification}, and \emph{Branch Collapse}), $\pi_t$ maintains three linear heads over $\psi_t$: predicted gate-pass probability $\hat{p}_a(\psi_t)$, expected utility gain $\hat{r}_a(\psi_t)$ (with bounded delayed cross-domain reuse credit and abstraction-debt bias), and expected verification cost $\hat{v}_a(\psi_t)$. Families are ranked by cost-normalized return on investment:
\begin{equation}
\mathrm{prio}_a(\psi_t) \;=\; \frac{\hat{p}_a(\psi_t)\,\hat{r}_a(\psi_t)}{\bigl(\hat{v}_a(\psi_t) + \epsilon_c\bigr)^{\beta_c}},
\qquad (\epsilon_c = 0.5,\;\; \beta_c = 0.75).
\label{eq:policy-roi}
\end{equation}
These scores order operator families before bounded internal evaluation and guide routing across \textsc{VerifyOrReuse}, \textsc{Acquire}, and \textsc{Explore}. Scale-normalized hypothesis disagreement crossing $\tau_q$ contributes to the acquisition score, while eligibility, zero-call authorization, and active-query budget guards control execution.

At each generation boundary, $\pi_t \to \pi_{t+1}$ refits its three linear heads solely from executed public trajectory steps with no counterfactual imputation (incorporating delayed credit when a new concept is reused on a later domain $d' \neq d_t$ and recalibrating the active-query threshold $\tau_q$; head parameterization and prior-anchored IRLS/ridge update summary in Appendix~\ref{app:impl-notes}, with full coefficients and training routines in the companion codebase). Because each operator family sees only a modest number of executed steps across six generations, prior anchoring keeps updates conservative, consistent with the inconclusive policy increment in Section~\ref{sec:ablations}.

\begin{figure}[tbp]
  \centering
  \includegraphics[width=\textwidth]{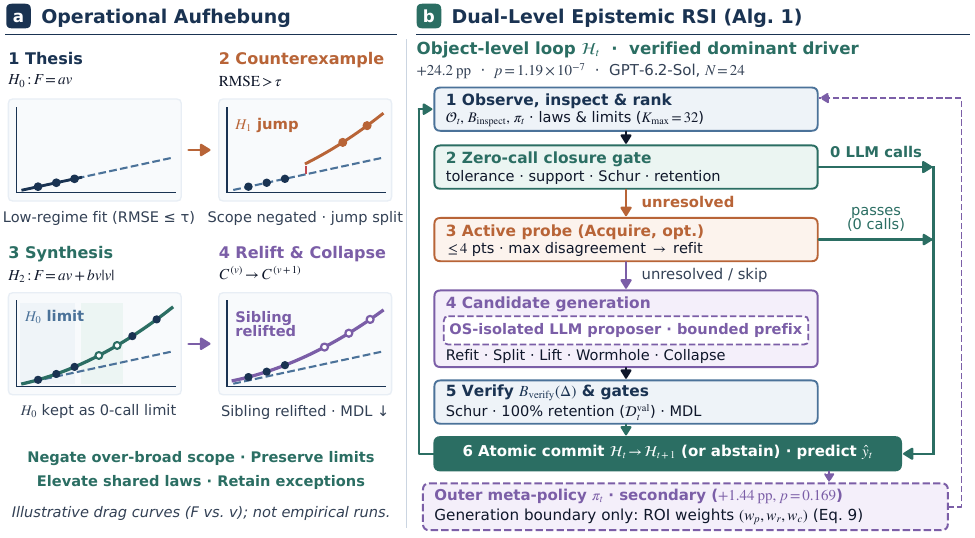}
  \caption{\textbf{Operational Hegelian \emph{Aufhebung} and Dual-Level Epistemic RSI Architecture.}
  \textbf{(a)} Four-stage dialectical sublation on physical drag (illustrative): low-regime thesis $H_0$ ($F=av$), high-regime counterexample with discontinuous split $H_1$, unified synthesis $H_2$ ($F=av+bv|v|$) keeping $H_0$ executable as a zero-call low-velocity limit, and sibling retroactive relifting with strict-MDL Collapse.
  \textbf{(b)} Dual-level continual discovery (six-stage schematic of Algorithm~\ref{alg:hegel}): the solid inner object-level loop ($\mathcal{H}_t$, primary empirical driver in Section~\ref{sec:ablations}) routes resolved batches through zero-call fast-path exits and isolates the bounded-prefix LLM proposer (Stage~4) from deterministic blanket verification and retention gating (Stage~5), while the subordinate dashed outer loop updates meta-policy ROI weights $(w_p, w_r, w_c)$ at generation boundaries (secondary, statistically inconclusive in Section~\ref{sec:ablations}).}
  \label{fig:aufhebung-loop}
\end{figure}

Putting Sections~\ref{sec:state}--\ref{sec:aufhebung} together gives the closed-loop revision engine in Figure~\ref{fig:aufhebung-loop} and Algorithm~\ref{alg:hegel}. Figure~\ref{fig:aufhebung-loop}a shows operational \emph{Aufhebung} on physical drag: the linear low-velocity thesis $H_0$ ($F=av$) fails at high velocity; a piecewise antithesis $H_1$ jumps discontinuously inside the transition band; and the unified synthesis $H_2$ ($F=av+bv|v|$) revokes $H_0$'s universal claim, keeps both limiting behaviors intact, and bridges the transition regime smoothly.

\paragraph{Separating Stochastic Proposal Space from Deterministic Verification.}
Algorithm~\ref{alg:hegel} enforces a clean wall between open-ended symbolic synthesis and audited commitment. The external LLM acts only as a stochastic proposer inside an OS-isolated call: given structured public summaries of $B_{\mathrm{inspect}}$, it suggests symbolic ASTs, scope guards, Concept Lifts, or wormhole transforms, without ever mutating $\mathcal{H}_t$ directly or seeing private benchmark metadata. Every candidate that needs parameter estimation (whether retrieved from $\mathcal{H}_t$, generated by deterministic \emph{Aufhebung} operators, or proposed by the LLM) is fitted by the canonical regularized optimizer, while exact incumbent predictors can enter verification directly without refitting. All candidates then pass identifiability screening (Proposition~\ref{prop:schur}) and blanket retention checks (Proposition~\ref{prop:blanket}) before deterministic ranking under Eq.~\eqref{eq:mdl}.

\paragraph{Scaling to Long Multi-Family Horizons.}
When streams grow to dozens of episodes across heterogeneous physical families (Section~\ref{sec:long-real-science}), three extensions preserve the exact verifier contract above without changing the core algorithm: (i) \emph{bounded-neighborhood proposal curation}, pairing a fixed system/schema prefix with a targeted public-context budget ($6{,}500$-token neighborhood digest around the pinned current observation) so prompts do not grow linearly with history; (ii) \emph{$k$-ary deferred concept adoption and version upgrades}, allowing historical domains to adopt multi-input contracts and upgrade stale bindings ($C^{(1)} \to C^{(2)} \to C^{(3)}$) whenever deterministic re-verification lowers bit-calibrated MDL; and (iii) \emph{singular-primitive domain guards}, rejecting out-of-domain shifted arguments to $\log(1+\xi)$ ($\xi \le -1$), $\sqrt{\xi}$ ($\xi < 0$), or fractional powers during covariate-shifted wormhole transport (exact serialization details in Appendix~\ref{app:impl-notes}).

\begin{algorithm}[tbp]
\caption{\textsc{HegelStep}: Closed-Loop Epistemic Revision at Episode $t$}
\label{alg:hegel}
\scriptsize
\begin{algorithmic}[1]
\Require Living theory state $\mathcal{H}_t=(V_t,E_t,\mathcal{C}_t,\mathcal{W}_t,\mathcal{D}_t)$, policy $\pi_t$, observation $\mathcal{O}_t=(d_t,\mathcal{F}_t,X_t,y_t,\tau_t)$, public box $\mathcal{B}_t$, oracle $\mathcal{Q}_t$
\Ensure Updated state $\mathcal{H}_{t+1}$ (retaining recorded evidence $\mathcal{D}_{t+1}$), held-out predictions $\hat{y}_t$ (and $\pi_{t+1}$ at generation boundary)
\State Register $\mathcal{O}_t$ into durable ledger $\mathcal{D}_t^+ \leftarrow \mathcal{D}_t \cup \{\mathcal{O}_t\}$; set $\mathrm{committed} \leftarrow \mathrm{false}$, $\mathrm{queried}_t \leftarrow \mathrm{false}$, $\mathcal{H}_t^+ \leftarrow (\mathcal{H}_t \text{ with } \mathcal{D}_t^+)$.
\State Extract initial neighborhood $B_{\mathrm{inspect}}$ around conflict node $M$; rank candidate operator families via $\pi_t$ (Eq.~\ref{eq:policy-roi}).
\State $\mathcal{K}_t \leftarrow \textsc{RetrieveLivingGraph}(\mathcal{H}_t^+, \mathcal{O}_t;\; \text{with archived limits},\; K_{\max}=32)$; evaluate incumbent reuse directly and fit internal candidates via the canonical fitter (Eq.~\ref{eq:map-pool}, or dedicated residual objective for mixed cascades).
\If{zero-call gate passes (tolerance $\tau_t$, support/Schur checks of Prop.~\ref{prop:schur}, blanket retention) \textbf{and} reuse authorization holds}
    \State Commit minimal revision $\mathcal{H}_{t+1}$ with \textbf{0 LLM calls} (fast-path reuse exit); set $\mathrm{committed} \leftarrow \mathrm{true}$.
\EndIf
\If{$\neg\mathrm{committed}$ \textbf{and} $\neg\mathrm{queried}_t$ \textbf{and} pre-proposal \textsc{Acquire} is eligible, authorized, and budgeted}
    \State Query $\mathcal{Q}_t$ on $\le 4$ points in $\mathcal{P}_t \subset \mathcal{B}_t$ (max-disagreement + diversification, or space-filling fallback); set $\mathrm{queried}_t \leftarrow \mathrm{true}$, persist new points into $\mathcal{D}_t^+$, refit, and re-check verification and reuse gates; if satisfied, commit $\mathcal{H}_{t+1}$ and set $\mathrm{committed} \leftarrow \mathrm{true}$.
\EndIf
\If{$\neg\mathrm{committed}$}
    \State Generate external LLM structural proposals alongside deterministic \emph{Aufhebung} operators (Refit, Split, Lift, Wormhole, Collapse); if $\neg\mathrm{queried}_t$ and post-proposal rivals trigger an eligible, authorized, budgeted \textsc{Acquire}, query $\mathcal{Q}_t$ (shared 1-query/ep cap), persist data into $\mathcal{D}_t^+$, and refit.
    \State Initialize passing candidate set $S \leftarrow \varnothing$.
    \For{each candidate $\mathcal{H}'$ with diff $\Delta$}
        \State Compute candidate blanket $B_{\mathrm{edit}}(\Delta) \subseteq B_{\mathrm{verify}}^{\mathrm{exact}}(\Delta) \subseteq B_{\mathrm{inspect}}(\Delta)$ and reverified obligations $\mathcal{D}_{\mathrm{reverify}}(\Delta)$.
        \State Verify integrity and hard retention ($\mathrm{RMSE}_o \le \tau_o$ for all $o \in \mathcal{D}_{\mathrm{reverify}}(\Delta) \cap \mathcal{D}_t^{\mathrm{val}}$); if all gates pass, score $\mathcal{J}_{\mathrm{MDL}}(\mathcal{H}'; \mathcal{D}_t^+)$ (Eq.~\ref{eq:mdl}, action-cost tiebreak) and set $S \leftarrow S \cup \{\mathcal{H}'\}$.
    \EndFor
    \State If $S \neq \varnothing$, commit $\mathcal{H}_{t+1} = \arg\min_{\mathcal{H}' \in S} \mathcal{J}_{\mathrm{MDL}}(\mathcal{H}'; \mathcal{D}_t^+)$ (archiving superseded laws); else abstain ($\mathcal{H}_{t+1} = \mathcal{H}_t^+$, keeping recorded data in $\mathcal{D}_{t+1}$ and existing incumbent predictors intact).
\EndIf
\State Predict held-out probes $\hat{y}_t$ using $\mathcal{H}_{t+1}$ (scoring abstentions as $0$ if no valid in-scope predictor exists). At generation end, update $\pi_t \to \pi_{t+1}$ from executed public trajectories.
\end{algorithmic}
\end{algorithm}

\begin{tracebox}{Illustrative Conceptual Walkthrough: Operational \emph{Aufhebung} Across One Synthetic World}
\small
To ground Algorithm~\ref{alg:hegel} conceptually before our measured, unedited World~16 trace in Section~\ref{sec:anatomy}, consider four turning points across one synthetic world:
\begin{enumerate}[leftmargin=1.4em,itemsep=0.5pt,topsep=2pt]
  \item \textbf{Gen~0--1 (Shared Core \& Wormhole Transfer):} Early low-regime batches from Domain~1 (Family~A) and Domain~4 (Family~B) share the same saturation core $g_0(u)$ (diagnostic terms vanish at $z=0$). Hegel extracts Concept Contract $C^{(1)}$ and transfers it via a Generalized Wormhole (Eq.~\ref{eq:wormhole-eval}) to scaled, axis-permuted peer Domain~3 at zero LLM calls.
  \item \textbf{Gen~2 (Underdetermined Inquiry \& Local Exception):} On an underdetermined $z=0$ prefix where rival modifiers tie, Hegel triggers \textsc{Acquire} on $\mathcal{P}_t$, revealing $z>0$ and falsifying the wrong branch without an LLM call. When Domain~6 shows an anomaly on $z > z_{\mathrm{cut}}$, the phase plane executes \emph{Local Split}, carving a guarded child while keeping $C^{(1)}$ intact.
  \item \textbf{Gen~3 (Sentinel Sublation \& Selective Retroactive Relift):} A high-regime sentinel ($u > u_c$) from Family~A refutes $C^{(1)}$'s universal scope. Hegel executes \emph{Concept Lift} ($C^{(1)} \to C^{(2)}$ with the quadratic hinge), archives $C^{(1)}$ (at $0.25$-bit index weight once unreferenced) as a zero-call limiting case, and propagates $C^{(2)}$ inside the Dynamic Revision Blanket. Earlier Family~A domains are lifted retroactively while cut boundaries shield Family~B and Domain~6's guarded exception.
  \item \textbf{Gen~4--5 (Superseded Re-Emergence \& Temporal Drift):} When pure low-regime physics re-emerges in Domain~11, Hegel retrieves the archived limiting case $C^{(1)}$ directly; when temporal drift arrives with observable coordinate $c_t \in [0, 2]$, the diagnostic pre-gate routes to a time-windowed branch instead of overwriting stationary laws.
\end{enumerate}
\end{tracebox}

\section{Continual Scientific Discovery Benchmark and Evaluation Protocol}
\label{sec:protocol}

Evaluating continual scientific discovery requires preventing benchmark memorization \citep{shojaee2025llmsrbench}, eliminating private-label leakage, and matching numerical optimization power across all compared agents. We design a controlled continual scientific discovery benchmark around these criteria.

\subsection{Latent Physical Worlds, Four Regimes, and Diagnostic Suites}
\label{sec:worlds}

Each evaluation world ($N=24$ disjoint worlds, separated by seed family from pilot, development, and scaling suites) instantiates a fresh latent physical universe with $M=20$ anonymized domains ($16$ sequential stream domains plus $4$ held-out few-shot calibration domains) drawn from seven physical mechanism families:
\begin{enumerate}[leftmargin=1.6em,itemsep=1.5pt]
  \item \textbf{Family~A (Shared Multi-Domain Law):} Saturation core $g_0(u) \in \{\frac{au}{1+bu}, a\tanh(bu)\}$ augmented with a high-regime quadratic hinge and linear diagnostic term, $-\gamma_a \max(u-u_c,0)^2 + m_a u z$, observed through unknown per-domain affine input/output gauges $(s_d, A_d, b_d)$ and, on wormhole domains, permuted feature axes $(x_0, x_1) \leftrightarrow (x_1, x_0)$.
  \item \textbf{Family~B (False-Sharing Control):} Shares the exact same low-regime saturation core $g_0(u)$ (where the high-regime hinge vanishes for $u \le u_c$, and the diagnostic couplings $m_a u z$ vs.\ $m_b u z^2$ vanish identically when $z=0$), yet diverges in the high regime and non-zero diagnostic slice via $+\gamma_b \max(u-u_c,0) + m_b u z^2$. Global propagation from Family~A corrupts Family~B.
  \item \textbf{Family~A Local Exception:} Obeys Family~A everywhere except on a localized diagnostic subregion $z > z_{\mathrm{cut}}$, where an additive exception $\delta_{\mathrm{exc}}\max(z-z_{\mathrm{cut}},0)u^2$ activates.
  \item \textbf{Superseded Low-Regime Law (Regime~3):} Pure low-regime Family~A without the high-regime hinge. Archiving the earlier contract $C^{(1)}$ still matters operationally even though $-\gamma_a \max(u-u_c,0)^2$ vanishes for $u \le u_c$: on low-regime batches $u \le u_c$, $C^{(1)}$ has lower bit-calibrated MDL and avoids Schur-identifiability rejection of unexcited parameters $(\gamma_a, u_c)$, while on higher-$u$ probes without the hinge $C^{(2)}$ would mispredict whereas $C^{(1)}$ closes at zero calls.
  \item \textbf{Novel Damped Wave:} Structurally unrelated oscillatory physics, $A\sin(\omega u)e^{-0.22u} + \beta z + b$, serving as both a novel-mechanism stream episode and an adversarial-prior calibration test.
  \item \textbf{Novel Exponential Surge:} Structurally unrelated transient physics, $A u e^{-\kappa u} - \beta z + b$, paired with Damped Wave to test falsification immunity against mismatched priors.
  \item \textbf{Temporal Drift (Regime~4):} Non-stationary saturation law whose parameters drift linearly with observable time coordinate $c_t \in [0, 2]$.
\end{enumerate}

Every live world runs $T=24$ sequential episodes across $G=6$ generations, covering 15 episode modes: low-regime identification, Family~B low-regime control, scaled/permuted wormhole, underdetermined $z=0$ prefix, novel mechanism, local exception, shared high-regime sentinel anomaly, sparse 3--4 point valid-prior and adversarial-prior transfers, revealed-regime refinements, superseded re-emergence, early/late temporal drift, and exact retention revisits. For each valid held-out probe $j$ with scale-calibrated tolerance $\tau_j$, probe utility is
\[
u_{t,j} = 1 - \frac{\min\bigl(10,\; \mathrm{RMSE}_{t,j} / \max(\tau_j, 10^{-6})\bigr)}{10} \in [0, 1],
\]
with abstentions or execution failures scored $0$. Episode utility $u_t$ averages over probes in episode $t$, and our primary continual metric is the online utility mean $\bar{U}_{\mathrm{online}} = \frac{1}{T}\sum_{t=0}^{T-1} u_t$.\footnote{All reported means and paired contrasts are computed from unrounded values prior to 4-decimal display rounding, so rounded column differences can differ by $0.0001$ from reported deltas.} Across all benchmarks, \emph{Terminal Utility} averages $u_{t,j}$ over frozen-state held-out probes across all seen online domains at episode $T{-}1$; \emph{Historical Retention} averages utility over held-out probes of previously seen domains across episodes; \emph{Max Forgetting} (Table~\ref{tab:real-science}) groups historical probe scores by domain and probe kind and records the largest utility drop from a running historical peak to any subsequent scored observation; and \emph{Pooled $R^2$} pools all evaluated probes carrying valid predictions and at least two target rows, computing per-stream $1 - \sum (y_i - \hat{y}_i)^2 / \sum (y_i - \bar{y})^2$ over their concatenated normalized target and prediction rows using the stream grand mean $\bar{y}$ (undefined when centered pooled $SS_T = \sum (y_i - \bar{y})^2 \le 10^{-12}$), then averages across streams within an archive block (Table~\ref{tab:real-science}) or summarizes across the six blocks by unweighted mean and median (Table~\ref{tab:long-real-science}).

To keep internal gate closure distinct from held-out tolerance checks, we report two zero-call metrics matching our recorded ledgers. \textbf{Gate-Verified Zero-Call Closure} (\texttt{0-Call Clos.}, Tables~\ref{tab:main-results}--\ref{tab:cross-model} and~\ref{tab:real-science}) counts valid episodes that issue zero LLM calls and pass the engine's internal closure gate (including zero-LLM active probing where active queries are enabled). \textbf{Zero-Call Held-Out Success} (\texttt{0-Call Held.}, Table~\ref{tab:long-real-science}) counts valid zero-LLM episodes whose held-out probes all pass tolerance, without requiring the internal gate.

After episode 23, two zero-LLM-call diagnostic suites evaluate each frozen terminal state without mutating it. \emph{Selective Propagation Probes} measure terminal utility on Family~A high-regime targets, collateral degradation on Family~B ($\downarrow$), retention of Family~A local exceptions, and terminal utility on early Family~A relift domains. \emph{Nested Few-Shot Calibration} tests $n \in \{2, 3, 4, 8, 16\}$ calibration points on four unseen domains (two valid-prior Family~A and two adversarial-prior novel). Because these seven synthetic families share structural inductive biases with our symbolic language (affine gauges, shared saturation cores, piecewise hinges, and additive diagnostic exceptions), this controlled suite is meant for zero-leakage causal attribution and equal-power comparison rather than out-of-grammar discovery (a scope boundary revisited in Section~\ref{sec:limitations}).

\subsection{Equal-Power Baselines and Paired \texorpdfstring{$2\times 2$}{2x2} Ablation Arms}
\label{sec:baselines}

To separate memory structure from numerical fitting power, every online baseline uses the \emph{exact same} canonical regularized nonlinear least-squares optimizer (verified to match graph-node fitting to machine precision on identical inputs, priors, and bounds), along with identical active-query oracle budgets and proposer isolation:
\begin{itemize}[leftmargin=1.5em,itemsep=2pt]
  \item \textbf{Flat Archive:} An equal-power continual agent storing shared families, archived models, scoped domain branches, and MAP partial pooling in a flat dictionary. It shares our structured memory and numerical fitter, but lacks the living genealogical graph, composable wormholes, and fault-audited revision blanket.
  \item \textbf{Self-Refine:} Extends \emph{Flat Archive} with an explicit critique-and-refinement loop of up to two passes on residual failures \citep{madaan2023selfrefine}.
  \item \textbf{Bare Prefix:} Conditions the LLM on the growing serialized history of prior episodes, while keeping the same numerical fitter, reuse pre-check, and active-query oracle before resynthesis.
  \item \textbf{Offline Batch (Reference):} A non-causal single-pass reference observing all 24 episodes at once, shown only for terminal-utility context and excluded from online rankings.
\end{itemize}
For mechanism attribution, we run a paired $2\times 2$ factorial suite ($N=24$) toggling the living theory graph ($\mathcal{H}_t$: Concept Contracts, instantiation, wormholes, and retroactive relifting vs.\ flat local fitting) against the contextual revision policy ($\pi_t$ vs.\ static policy): \textbf{Local Only} (\texttt{00}), \textbf{Local + Policy} (\texttt{01}), \textbf{Tree Only} (\texttt{10}), and \textbf{Hegel (Full)} (\texttt{11}).

\subsection{Cost Accounting and Experimental Controls}
\label{sec:integrity}

All runs wrap external LLM proposer calls in OS-level namespace isolation while executing deterministic numerical evaluation inside the benchmark host process, gated by automated audit checks (Appendix~\ref{app:integrity}) verifying zero ground-truth label leakage, domain-ID permutation invariance, causal timestamp ordering ($t_{\mathrm{obs}} < t_{\mathrm{rev}} < t_{\mathrm{pred}} < t_{\mathrm{score}}$), singularity screening for rational expressions, and complete per-call token logging. To reflect realistic frontier API economics, we measure \textbf{API-weighted token cost}:
\[
C_{\mathrm{tok}}(w_{\mathrm{out}}) \;=\; T_{\mathrm{unc}} \;+\; 0.1\,T_{\mathrm{cac}} \;+\; w_{\mathrm{out}}\,T_{\mathrm{out}},
\]
where $T_{\mathrm{unc}}$, $T_{\mathrm{cac}}$, and $T_{\mathrm{out}}$ denote uncached input, cached input, and completion token counts, respectively, with default output weight $w_{\mathrm{out}} = 4.0$ (written $C_{\mathrm{tok}}$ when $w_{\mathrm{out}}=4.0$, and swept over $w_{\mathrm{out}} \in [1, 8]$ in Section~\ref{sec:long-real-science}).
\paragraph{Statistical Analysis Protocol.}
We designate online utility mean $\bar{U}_{\mathrm{online}}$ on the two frontier controlled suites (\texttt{Astra} $N=16$ and \texttt{Sol} $N=24$, paired against \emph{Flat Archive} and \emph{Bare Prefix}, plus \emph{Self-Refine} on \texttt{Sol}) together with the paired $2\times 2$ living-graph contrast on \texttt{Sol} as primary confirmatory endpoints, reporting nominal two-sided $p$-values without familywise multiplicity adjustment; per-mode decompositions, nested calibration slices, and cross-tier comparisons are secondary exploratory analyses. Primary paired contrasts use each world as the paired resampling unit and report nominal two-sided Wilcoxon signed-rank $p$-values (computed in the primary benchmark ledgers via an exact dynamic-programming signed-rank test, \texttt{exact\_dp}, omitting exact zeros, assigning midranks to tied absolute differences, and counting exact sign assignments for $m \le 64$, while figure-generation scripts separately invoke SciPy's Wilcoxon routine; all six primary contrasts have zero ties and zero exact-zero differences, so both implementations yield identical two-sided $p$-values) alongside 10,000-resample paired percentile bootstrap 95\% confidence intervals for the mean difference (fixed seed \texttt{202701}; Table~\ref{tab:cross-model} reports nominal $p$-values for both contrasts and matched bootstrap CIs for \emph{Hegel} vs.\ \emph{Flat Archive}). Because mean bootstrap intervals and rank-based signed-rank tests target different summaries, on modest $N=16$ cohorts the mean CI can exclude zero while the Wilcoxon $p$-value sits marginally above $0.05$, and non-significant differences do not establish formal statistical equivalence.

\section{Empirical Results}
\label{sec:results}

\subsection{Frontier Continual Performance and Regime Decomposition}
\label{sec:main-results}

\begin{table}[!htbp]
\centering
\caption{\textbf{Flagship Continual Discovery Results (\texttt{GPT-6.2-Astra (ultra)}, $N=16$; \texttt{GPT-6.2-Sol (high)}, $N=24$).} All online methods share the identical regularized numerical optimizer and active-query budget; \emph{Offline Batch} observes all 24 episodes jointly and serves only as a non-causal terminal reference.}
\label{tab:main-results}
\footnotesize
\setlength{\tabcolsep}{5pt}
\renewcommand{\arraystretch}{1.15}
\begin{tabular}{@{}lcccccc@{}}
\toprule
\textbf{Method} & \shortstack{\textbf{Online}\\\textbf{Util.} $\uparrow$} & \shortstack{\textbf{Term.}\\\textbf{Util.} $\uparrow$} & \shortstack{\textbf{Hist.}\\\textbf{Ret.} $\uparrow$} & \shortstack{\textbf{0-Call}\\\textbf{Clos.} $\uparrow$} & \shortstack{\textbf{LLM}\\\textbf{Calls} $\downarrow$} & \shortstack{\textbf{API-Wtd.}\\\textbf{Tok.} $\downarrow$} \\
\midrule
\multicolumn{7}{@{}l}{\textbf{Panel A: Flagship \texttt{GPT-6.2-Astra (ultra)}} ($N=16$ worlds, 64 streams, 776 total calls)} \\
\textbf{Hegel Machine (Ours)} & \textbf{0.8671} & 0.7309 & \textbf{0.9634} & \textbf{54.2\%} & \textbf{170} & \textbf{5.84M} \\
Flat Archive & 0.8512 & \textbf{0.7431} & 0.9564 & 19.5\% & 309 & 6.81M \\
Bare Prefix & 0.7623 & 0.6865 & 0.8669 & 26.6\% & 281 & 14.74M \\
Offline Batch (ref.) & --- & 0.6389 & --- & 0.0\% & 16 & 1.18M \\
\midrule
\multicolumn{7}{@{}l}{\textbf{Panel B: Confirmation \texttt{GPT-6.2-Sol (high)}} ($N=24$ worlds, 120 streams, 1,677 calls)} \\
\textbf{Hegel Machine (Ours)} & \textbf{0.8526} & \textbf{0.7172} & \textbf{0.9467} & \textbf{51.9\%} & \textbf{269} & \textbf{10.65M} \\
Flat Archive & 0.8168 & 0.6960 & 0.9354 & 18.1\% & 472 & 11.70M \\
Self-Refine & 0.8160 & 0.6935 & 0.9377 & 17.5\% & 486 & 11.61M \\
Bare Prefix & 0.6845 & 0.6797 & 0.8408 & 25.9\% & 426 & 23.23M \\
Offline Batch (ref.) & --- & 0.5144 & --- & 0.0\% & 24 & 1.95M \\
\bottomrule
\end{tabular}
\par\smallskip\raggedright\footnotesize
\textbf{Panel A paired contrasts (\texttt{Astra}, $N=16$):} vs.\ \emph{Flat Archive}, $\Delta=+0.0159$, 95\% CI $[+0.0023, +0.0300]$, 10/16 wins, Wilcoxon $p=0.0833$, $-45.0\%$ calls, $0.859\times$ tokens; vs.\ \emph{Bare Prefix}, $\Delta=+0.1048$, 95\% CI $[+0.0755, +0.1347]$, \textbf{16/16 wins}, $p=3.05\times 10^{-5}$, $-39.5\%$ calls, $0.397\times$ tokens.\\
\textbf{Panel B paired contrasts (\texttt{Sol}, $N=24$; 96 primary / 1,191 calls + 24 \emph{Self-Refine} / 486 calls):} vs.\ \emph{Flat Archive}, $\Delta=+0.0358$, 95\% CI $[+0.0139, +0.0594]$, 17/24 wins, $p=0.00390$, $-43.0\%$ calls, $0.910\times$ tokens; vs.\ \emph{Self-Refine}, $\Delta=+0.0366$, 95\% CI $[+0.0186, +0.0556]$, \textbf{19/24 wins}, $p=9.63\times 10^{-4}$, $-44.7\%$ calls, $0.917\times$ tokens; vs.\ \emph{Bare Prefix}, $\Delta=+0.1681$, 95\% CI $[+0.1308, +0.2040]$, \textbf{23/24 wins}, $p=2.38\times 10^{-7}$, $-36.9\%$ calls, $0.458\times$ tokens.\\
\textbf{Hegel 0-Call Breakdown:} \texttt{Astra} $208/384$ gate-closed ($175$ zero-query + $33$ active-probed of $221$ no-LLM); \texttt{Sol} $299/576$ ($251 + 48$ of $318$).
\end{table}

\begin{figure}[!htbp]
  \centering
  \includegraphics[width=\textwidth]{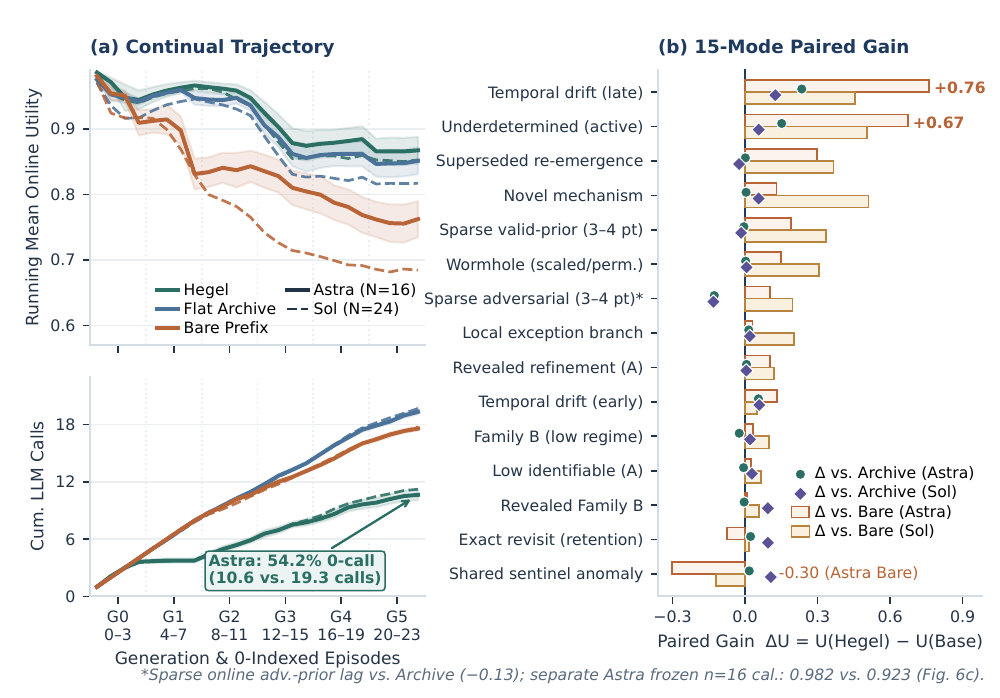}
  \caption{\textbf{Continual Learning Trajectories and 15-Mode Epistemic Decomposition.}
  \textbf{(a)} After Generation~0 (ep.~0--3), gate-verified zero-call closure cuts Hegel's cumulative LLM call slope nearly in half (bottom) while running mean online utility (top; mean $\pm 1$ SE shaded on \texttt{Astra}) leads both \emph{Flat Archive} and \emph{Bare Prefix} from episode~0 on \texttt{Sol} ($N=24$, dashed) and after early Generation-0 crossings on \texttt{Astra} ($N=16$, solid).
  \textbf{(b)} Paired episode utility gain $\Delta U$ across all 15 modes: gains concentrate in late temporal drift, underdetermined inquiry, superseded re-emergence, and wormhole transfer, while sparse online adversarial-prior episodes exhibit a minimal-commitment lag (separately, frozen-state adversarial calibration reaches $0.9815$ at $n=16$ in Figure~\ref{fig:probes}c).}
  \label{fig:traj-regimes}
\end{figure}

On frontier backbones under a shared numerical optimizer, maintaining a living genealogy of scoped laws improves on or remains empirically comparable to equal-power archives while cutting LLM calls nearly in half (Table~\ref{tab:main-results} and Figure~\ref{fig:traj-regimes}). On the 16-world flagship suite (\texttt{GPT-6.2-Astra}), the Hegel Machine reaches $0.8671$ online utility, edging \emph{Flat Archive} by $+1.59$ pp ($p=0.0833$; 95\% CI $[+0.0023, +0.0300]$) while cutting LLM calls by $45.0\%$ ($170$ vs.\ $309$; per-episode mean calls drop from $0.91$ in Generation~0, with cumulative peak $1.06$ at ep.~1, to $0.35$ across ep.~4--23 and $0.44$ cumulatively) and weighted tokens by $14.1\%$. \emph{Flat Archive} keeps a small $+1.22$ pp terminal edge ($0.7431$ vs.\ $0.7309$) by issuing $1.82\times$ as many LLM calls to synthesize bespoke late expressions, while trailing on online utility and historical retention. Against \emph{Bare Prefix}, Hegel wins all 16 worlds ($+10.48$ pp, $p=3.05\times 10^{-5}$) at $0.397\times$ the token cost. On the 24-world confirmation suite (\texttt{GPT-6.2-Sol}), the online gain widens across every comparator: $+3.58$ pp over \emph{Flat Archive} ($p=0.00390$, $-43.0\%$ calls), $+3.66$ pp over \emph{Self-Refine} ($p=9.63\times 10^{-4}$, $-44.7\%$ calls), and $+16.81$ pp over \emph{Bare Prefix} ($p=2.38\times 10^{-7}$, $0.458\times$ tokens; full paired CIs in Table~\ref{tab:main-results}).

The mechanism behind this call reduction is epistemic amortization after Generation~0 (Figure~\ref{fig:traj-regimes}a). Once core Concept Contracts form, Hegel passes its internal closure gate without calling the LLM on $51.9$--$54.2\%$ of benchmark episodes, nearly triple \emph{Flat Archive}'s $18.1$--$19.5\%$, with roughly five-sixths requiring no active oracle queries either (exact episode breakdowns in Table~\ref{tab:main-results}).

Decomposing performance across all 15 episode modes (Figure~\ref{fig:traj-regimes}b) confirms that gains concentrate precisely where causal lineage and explicit scope matter most. Time-windowed guards separate late temporal drift ($0.9586$ vs.\ $0.7241$ \emph{Flat Archive} and $0.1988$ \emph{Bare Prefix} on \texttt{Astra}; $0.7478$ vs.\ $0.6225$ and $0.2925$ on \texttt{Sol}). Disagreement probing resolves underdetermined prefixes ($0.9877$ vs.\ $0.8361$ and $0.3152$ on \texttt{Astra}; $0.9844$ vs.\ $0.9277$ and $0.4791$ on \texttt{Sol}). Archived limiting cases and typed wormholes sustain near-ceiling accuracy on superseded re-emergence ($0.9888$ / $0.9552$, avoiding LLM calls on $53$--$60\%$ of episodes) and wormhole transfer ($0.9884$ / $0.9848$, $+14.9$ to $+30.5$ pp over \emph{Bare Prefix}).

Two controlled trade-offs also emerge. On sparse 3--4 point online \emph{adversarial-prior} stream episodes, \emph{Flat Archive} scores higher ($0.9579$ vs.\ $0.8307$ on \texttt{Astra}; $0.8533$ vs.\ $0.7224$ on \texttt{Sol}; on 3-point batches alone, $0.9031$ vs.\ $0.4880$ and $0.7708$ vs.\ $0.2835$) because it calls the LLM immediately, whereas Hegel's minimal-commitment preference delays synthesis until enough residual accumulates. By $n=4$ within the online stream the gap narrows to $4.2$--$5.5$ pp; separately, in frozen-state zero-LLM adversarial calibration (Section~\ref{sec:probes}), Hegel reaches $0.9815$ vs.\ $0.9230$ at $n=16$. Across individual worlds, Hegel's worst paired deficit against \emph{Flat Archive} is $-2.73$ pp on \texttt{Astra} (World~4) and $-5.61$ pp on \texttt{Sol} (World~7).

\subsection{Selective Blanket Isolation, Retroactive Relift, and Few-Shot Transfer}
\label{sec:probes}

\begin{table}[!htbp]
\centering
\caption{\textbf{Zero-LLM-Call Diagnostic Probes: Selective Propagation (\texttt{Sol}, $N=24$) and Nested Few-Shot Calibration (\texttt{Astra}, $N=16$).} All probes execute on frozen terminal states without invoking an LLM; \texttt{Sol} includes all seven online arms while \texttt{Astra} highlights flagship transfer curves (selected \texttt{Sol}, \texttt{Terra}, and \texttt{Luna} calibration tables appear in Appendix~\ref{app:prior-study}). Bold marks the best score in each column.}
\label{tab:probes}
\footnotesize
\setlength{\tabcolsep}{4pt}
\renewcommand{\arraystretch}{1.14}
\begin{tabular}{@{}lcccc|cccc@{}}
\toprule
& \multicolumn{4}{c|}{\textbf{Selective Propagation (\texttt{Sol}, $N=24$)}} & \multicolumn{4}{c}{\textbf{Nested Calibration (\texttt{Astra}, $N=16$)}} \\
\textbf{Method} & \shortstack{\textbf{Fam.\ A}\\$\uparrow$} & \shortstack{\textbf{Fam.\ B}\\Deg.\ $\downarrow$} & \shortstack{\textbf{Loc.\ Exc.}\\$\uparrow$} & \shortstack{\textbf{Retro}\\Relift $\uparrow$} & \shortstack{\textbf{Valid}\\$n\!=\!3\ \uparrow$} & \shortstack{\textbf{Valid}\\$n\!=\!4\ \uparrow$} & \shortstack{\textbf{Valid}\\$n\!=\!16\ \uparrow$} & \shortstack{\textbf{Adv.}\\$n\!=\!16\ \uparrow$} \\
\midrule
\textbf{Hegel (Full)} & 0.5996 & 0.0076 & \textbf{0.2459} & 0.1222 & \textbf{0.1674} & \textbf{0.2932} & \textbf{0.6877} & \textbf{0.9815} \\
Tree Only ($\mathcal{H}_t$) & 0.5351 & \textbf{0.0056} & 0.2267 & 0.0946 & --- & --- & --- & --- \\
Flat Archive & 0.4581 & 0.0326 & 0.1000 & 0.0000 & 0.0164 & 0.0246 & 0.6669 & 0.9230 \\
Self-Refine & 0.4435 & 0.0108 & 0.1323 & 0.0000 & --- & --- & --- & --- \\
Bare Prefix & \textbf{0.6267} & 0.0354 & 0.0852 & \textbf{0.1546} & 0.0117 & 0.0140 & 0.2510 & 0.9717 \\
Local + Policy (\texttt{01}) & 0.0936 & 0.0058 & 0.1689 & 0.0000 & --- & --- & --- & --- \\
Local Only (\texttt{00}) & 0.0903 & 0.0059 & 0.2165 & 0.0000 & --- & --- & --- & --- \\
Offline Batch (ref.)$^\dagger$ & 0.3834 & 0.3021 & 0.0591 & 0.0332 & 0.0235 & 0.0235 & 0.2961 & 0.9811 \\
\bottomrule
\end{tabular}
\par\smallskip\raggedright\footnotesize
$^\dagger$ \emph{Fam.\ B Deg.} is a composite metric: pre/post degradation on the 18 \texttt{Sol} worlds with both windows (Hegel $0.0027$ vs.\ Archive $0.0365$), falling back to terminal shortfall on 6 worlds lacking pre/post pairs (and for \emph{Offline Batch}).
\end{table}

\begin{figure}[!htbp]
  \centering
  \includegraphics[width=\textwidth]{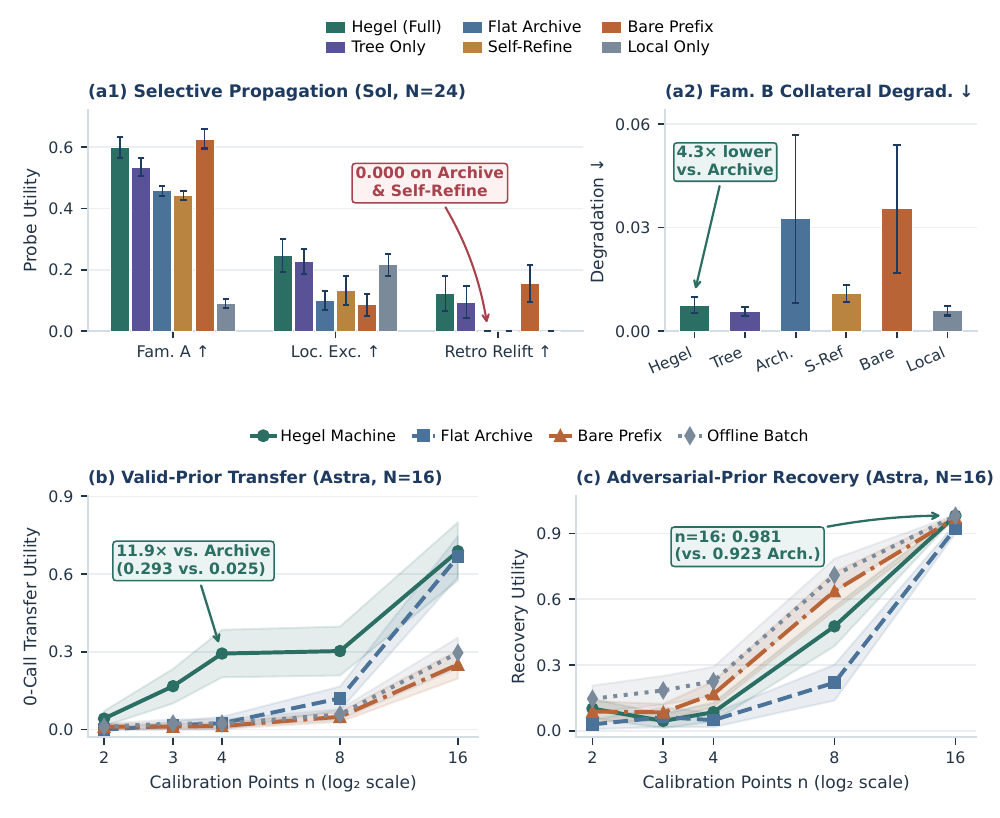}
  \caption{\textbf{Zero-LLM-Call Diagnostic Probes.}
  \textbf{(a)} Selective propagation across six online arms on \texttt{Sol} ($N=24$; \emph{Local + Policy} listed in Table~\ref{tab:probes}): left shows flat zero retroactive-relift bars for \emph{Flat Archive} and \emph{Self-Refine} against Hegel's targeted relifting and $2.46\times$ exception retention; right plots composite Family~B collateral degradation across all six arms, showing Hegel's $4.3\times$ reduction vs.\ \emph{Flat Archive} ($0.0076$ vs.\ $0.0326$).
  \textbf{(b--c)} Flagship \texttt{Astra} ($N=16$) nested calibration on $\log_2 n$ axes: $11.9\times$ higher 4-shot valid-prior transfer (b) paired with adversarial-prior recovery reaching $0.981$ at $n=16$ vs.\ $0.923$ for \emph{Flat Archive} after an early $n=3$--$8$ lag (c); selected \texttt{Sol} calibration values appear in Appendix~\ref{app:prior-study} (Table~\ref{tab:nested-appendix}).}
  \label{fig:probes}
\end{figure}

Frozen-graph diagnostic probes confirm that a living theory graph propagates shared revisions selectively, lowering collateral forgetting by $4.3\times$ while boosting zero-call 4-shot transfer by more than $+13$ pp (Table~\ref{tab:probes} and Figure~\ref{fig:probes}). On the 24-world diagnostic suite, Hegel lifts Family~A high-regime utility to $0.5996$ ($+14.2$ pp over \emph{Flat Archive}, $6.6\times$ over \emph{Local Only}) while keeping composite Family~B collateral degradation at $0.0076$, which is $4.3\times$ lower than \emph{Flat Archive} ($0.0326$) and $4.7\times$ lower than \emph{Bare Prefix} ($0.0354$). On the 18 worlds with explicit before/after windows, the direct pre/post separation sharpens to $13.6\times$ ($0.0027$ vs.\ $0.0365$; the remaining six worlds fall back to terminal shortfall in the composite score, while local-only arms stay at $0.0058$--$0.0059$ and \emph{Tree Only} at $0.0056$, and \emph{Offline Batch} suffers a $0.3021$ shortfall). At the same time, Hegel retains guarded local exceptions at $2.46\times$ the utility of \emph{Flat Archive} ($0.2459$ vs.\ $0.1000$; $0.3769$ vs.\ $0.1598$ on \texttt{Astra}) and achieves targeted retroactive relifting ($0.1222$ / $0.1358$), whereas flat archives and \emph{Self-Refine} remain at $0.0000$ ($0.0056$ on \texttt{Astra}). \emph{Bare Prefix} edges Hegel on raw Family~A and relift by re-reading the entire log, but pays $2.18\times$--$2.52\times$ the tokens and $4.7\times$ worse Family~B collateral degradation.

In zero-LLM-call nested calibration on unseen domains (Figure~\ref{fig:probes}b--c), compact Concept Contracts raise 4-shot valid-prior utility by $+26.9$ pp on \texttt{Astra} ($0.2932$ vs.\ $0.0246$, an $11.9\times$ utility ratio) and by $+13.5$ pp on \texttt{Sol} ($0.1371$ vs.\ $0.0017$, an $81.0\times$ ratio on the clipped utility scale; note that mean utilities below $0.9$ indicate partial rather than uniformly within-tolerance 4-shot recovery). When a prior is deliberately mismatched on novel physics, Hegel rejects the wrong concept and recovers to $0.9815$ at $n=16$ ($0.9698$ on \texttt{Sol}), ahead of \emph{Flat Archive} ($0.9230$ / $0.8847$). At larger sample sizes ($n=16$) under a valid prior, however, an explicit compression trade-off emerges: Hegel still leads on \texttt{Astra} ($0.6877$ vs.\ $0.6669$), but trails \emph{Flat Archive} sharply on \texttt{Sol} ($0.4697$ vs.\ $0.7930$, $-32.3$ pp; also behind \emph{Bare Prefix} at $0.5414$) and modestly on \texttt{Terra} ($0.8321$ vs.\ $0.8874$; full multi-backbone values in Table~\ref{tab:nested-appendix}). On \texttt{Sol}, one working hypothesis is that consolidating into compact shared contracts accelerates ultra-sparse 4-shot transfer but underfits specialized domains once 16 points allow \emph{Flat Archive}'s larger per-domain cache and carried precision updates to fit bespoke forms directly; testing this cleanly requires matching prior-update and search policies across arms (Section~\ref{sec:limitations}).

\subsection{Paired \texorpdfstring{$2\times 2$}{2x2} Mechanism Ablation: Living Graph \texorpdfstring{$\mathcal{H}_t$}{H\_t} vs.\ Policy \texorpdfstring{$\pi_t$}{pi\_t}}
\label{sec:ablations}

\begin{table}[!htbp]
\centering
\caption{\textbf{Paired $2\times 2$ Factorial Mechanism Ablation and \emph{Self-Refine} Control (\texttt{GPT-6.2-Sol (high)}, $N=24$).} Drawn from the unified 8-arm, 192-stream paired \texttt{Sol} campaign (combining the 96-stream primary suite of Table~\ref{tab:main-results} with the 96-stream ablation suite); Figure~\ref{fig:ablation} plots all seven online arms.}
\label{tab:ablation}
\resizebox{\textwidth}{!}{%
\renewcommand{\arraystretch}{1.15}
\begin{tabular}{@{}lccccccc@{}}
\toprule
\textbf{Arm} & \textbf{Graph $\mathcal{H}_t$} & \textbf{Policy $\pi_t$} & \textbf{Online Util.} & \textbf{Term.\ Util.} & \textbf{0-Call Clos.} & \textbf{Calls} & \textbf{API-Wtd.\ Tok.} \\
\midrule
Local Only (\texttt{00}) & $\times$ & $\times$ & 0.6049 & 0.3461 & 16.1\% & 483 & 13.46M \\
Local + Policy (\texttt{01}) & $\times$ & $\checkmark$ & 0.6110 & 0.3506 & 16.5\% & 481 & 13.05M \\
Tree Only (\texttt{10}) & $\checkmark$ & $\times$ & 0.8382 & 0.6981 & \textbf{54.0\%} & \textbf{249} & \textbf{9.73M} \\
\textbf{Hegel (Full, \texttt{11})} & $\checkmark$ & $\checkmark$ & \textbf{0.8526} & \textbf{0.7172} & 51.9\% & 269 & 10.65M \\
\midrule
Self-Refine & flat & up to 2-pass & 0.8160 & 0.6935 & 17.5\% & 486 & 11.61M \\
\midrule
\multicolumn{8}{@{}l}{\footnotesize \textbf{Paired Factorial Contrasts ($N=24$):}} \\
\multicolumn{8}{@{}l}{\footnotesize \quad \emph{Joint total (\texttt{11}$-$\texttt{00}):} $+0.2477$, 95\% CI $[+0.2262, +0.2698]$, \textbf{24/24 wins}, Wilcoxon $p=1.19\times 10^{-7}$.} \\
\multicolumn{8}{@{}l}{\footnotesize \quad \emph{Graph at learned policy (\texttt{11}$-$\texttt{01}):} $+0.2416$, 95\% CI $[+0.2187, +0.2641]$, \textbf{24/24 wins}, Wilcoxon $p=1.19\times 10^{-7}$.} \\
\multicolumn{8}{@{}l}{\footnotesize \quad \emph{Policy at living graph (\texttt{11}$-$\texttt{10}):} $+0.0144$, 95\% CI $[-0.0052, +0.0344]$, 16/24 wins, Wilcoxon $p=0.169$ (inconclusive).} \\
\multicolumn{8}{@{}l}{\footnotesize \quad \emph{Interaction ($I_U = U_{11}-U_{10}-U_{01}+U_{00}$):} $+0.0082$, 95\% CI $[-0.0162, +0.0314]$, 15/24 pos., Wilcoxon $p=0.178$ (inconclusive).} \\
\bottomrule
\end{tabular}%
}
\end{table}

\begin{figure}[!htbp]
  \centering
  \includegraphics[width=\textwidth]{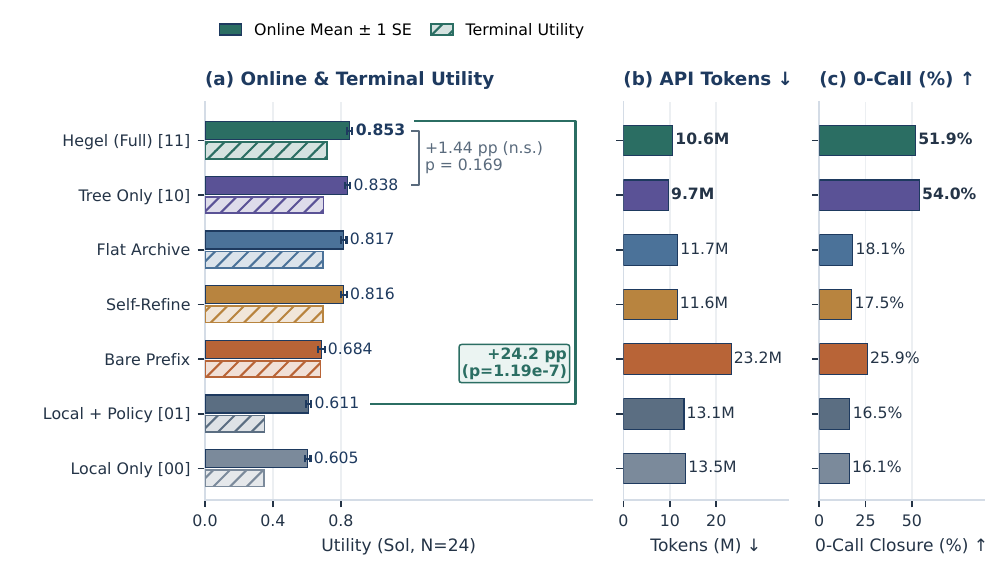}
  \caption{\textbf{Living Theory Graph $\mathcal{H}_t$ Drives Epistemic Self-Improvement; Outer Policy $\pi_t$ Remains Inconclusive (\texttt{Sol}, $N=24$).}
  \textbf{(a)} Enabling $\mathcal{H}_t$ at the learned policy (\texttt{11}$-$\texttt{01}) yields a $+24.2$ pp gain ($p=1.19\times 10^{-7}$; equally weighted factorial effect across all four arms: $+23.75$ pp) that two-pass \emph{Self-Refine} cannot close, whereas adding $\pi_t$ (\texttt{11}$-$\texttt{10}) adds an inconclusive $+1.44$ pp ($p=0.169$; solid = online mean $\pm 1$ SE; hatched = terminal).
  \textbf{(b--c)} Graph structure lowers API-weighted token spend (b) and nearly triples gate-verified zero-call closure vs.\ \emph{Flat Archive} and \emph{Self-Refine} ($2.0\times$ vs.\ \emph{Bare Prefix}) (c), with \emph{Tree Only} using the fewest calls overall.}
  \label{fig:ablation}
\end{figure}

Which level of the dual-level architecture actually drives epistemic self-improvement: the living theory graph $\mathcal{H}_t$, or updating the outer revision policy $\pi_t$? Table~\ref{tab:ablation} and Figure~\ref{fig:ablation} separate the two across 24 paired worlds. This $2\times 2$ design toggles the \emph{combined} living theory graph (Concept Contracts, wormholes, archived limiting cases, and blanket-scoped relifting together against flat local fitting) rather than sub-ablating individual graph primitives.

\textbf{The main driver of epistemic self-improvement is the evolving theory graph, not the evolving revision policy.} Keeping the learned policy while removing $\mathcal{H}_t$ (\texttt{11} vs.\ \texttt{01}) cuts online utility by $24.16$ pp; removing both (\texttt{11} vs.\ \texttt{00}) cuts it by $24.77$ pp (both $24/24$ losses, $p=1.19\times 10^{-7}$), halves terminal utility ($0.7172 \to 0.3461$), drops zero-call closure from $51.9\%$ to $16.1\%$, and raises LLM calls by $1.80\times$. Nor can extra iterative reflection replace causal structure: two-pass \emph{Self-Refine} ($0.8160$) matches single-pass \emph{Flat Archive} ($0.8168$) and trails \emph{Hegel (Full)} by $-3.66$ pp ($p=9.63\times 10^{-4}$) while making $1.81\times$ as many calls. By contrast, adding the generation-updated policy $\pi_t$ on top of $\mathcal{H}_t$ (\texttt{11} vs.\ \texttt{10}) adds a modest $+1.44$ pp online ($16/24$ wins) and $+1.92$ pp terminal at slightly higher cost ($10.65\mathrm{M}$ vs.\ $9.73\mathrm{M}$ tokens), reflecting conservative prior-anchored updates over six generations (Section~\ref{sec:aufhebung}). Because neither the policy increment ($p=0.169$) nor the interaction ($I_U=+0.0082$, $p=0.178$) reaches significance at $N=24$, verified self-improvement rests on object-level living-graph evolution $\mathcal{H}_t$, with $\pi_t$ playing a secondary, statistically inconclusive role.

\subsection{Four-Tier Cross-Model Scaling and the Architectural Scaling Crossover}
\label{sec:cross-model}

\begin{table}[!htbp]
\centering
\caption{\textbf{Four-Tier Cross-Model Scaling Matrix on Matched Worlds (Worlds 1--16, $N=16$).} Each tier holds the codebase fixed across all methods; tiers ran sequentially across four distinct revisions (\texttt{Astra} $\to$ \texttt{Sol} $\to$ \texttt{Luna} $\to$ \texttt{Terra}; changes summarized in Appendix~\ref{app:integrity}). Token columns report total API-weighted tokens across the 16 worlds; ratios give $\text{Hegel}/\text{Archive}$; exact two-sided paired Wilcoxon $p$-values are shown.}
\label{tab:cross-model}
\resizebox{\textwidth}{!}{%
\footnotesize
\setlength{\tabcolsep}{3pt}
\renewcommand{\arraystretch}{1.15}
\begin{tabular}{@{}llccccccccc@{}}
\toprule
\textbf{Backbone} & \textbf{Effort} & \textbf{Hegel} & \textbf{Archive} & \textbf{Bare} & \shortstack{\textbf{Offline}\\\textbf{(Term.)}} & \shortstack{\textbf{Hegel}\\\textbf{0-Call}} & \shortstack{\textbf{$\Delta(\text{H}-\text{Bare})$}\\($p$)} & \shortstack{\textbf{$\Delta(\text{H}-\text{Arch.})$}\\($p$)} & \shortstack{\textbf{Calls}\\(H/A)} & \shortstack{\textbf{Tokens}\\(H/A)} \\
\midrule
\texttt{GPT-6-Luna} & \texttt{high} & 0.5295 & \textbf{0.5872} & 0.3837 & 0.3984 & 7.6\% & $+0.1457$ ($7.63\times 10^{-4}$) & $-0.0577$ ($0.0577$) & 339 / 332 & \textbf{0.818$\times$} (5.44M/6.66M) \\
\texttt{GPT-6.1-Terra} & \texttt{high} & 0.6880 & \textbf{0.7099} & 0.5797 & 0.4960 & 28.6\% & $+0.1083$ ($4.18\times 10^{-3}$) & $-0.0219$ ($0.404$) & \textbf{258} / 323 & \textbf{0.720$\times$} (3.78M/5.25M) \\
\texttt{GPT-6.2-Sol} & \texttt{high} & \textbf{0.8573} & 0.8313 & 0.6623 & 0.5529 & 50.0\% & $+0.1949$ ($3.05\times 10^{-5}$) & $+0.0260$ ($0.0739$)$^\dagger$ & \textbf{187} / 315 & \textbf{0.974$\times$} (7.50M/7.70M) \\
\texttt{GPT-6.2-Astra} & \texttt{ultra} & \textbf{0.8671} & 0.8512 & 0.7623 & 0.6389 & \textbf{54.2\%} & $+0.1048$ ($3.05\times 10^{-5}$) & $+0.0159$ ($0.0833$) & \textbf{170} / 309 & \textbf{0.859$\times$} (5.84M/6.81M) \\
\bottomrule
\end{tabular}%
}
\par\smallskip\raggedright\footnotesize
$^\dagger$ On the full $N=24$ \texttt{GPT-6.2-Sol} suite (Table~\ref{tab:main-results}), $\Delta(\text{H}-\text{Arch.}) = +0.0358$ ($p=0.00390$, $17/24$ wins, $0.910\times$ tokens, $-43.0\%$ calls).\\
Matched $N=16$ bootstrap 95\% CIs for $\Delta(\text{H}-\text{Arch.})$: Luna $[-0.1040, -0.0044]$; Terra $[-0.0759, +0.0386]$ ($8/16$ wins); Sol $[+0.0008, +0.0542]$; Astra $[+0.0023, +0.0300]$.
\end{table}

\begin{figure}[!htbp]
  \centering
  \includegraphics[width=\textwidth]{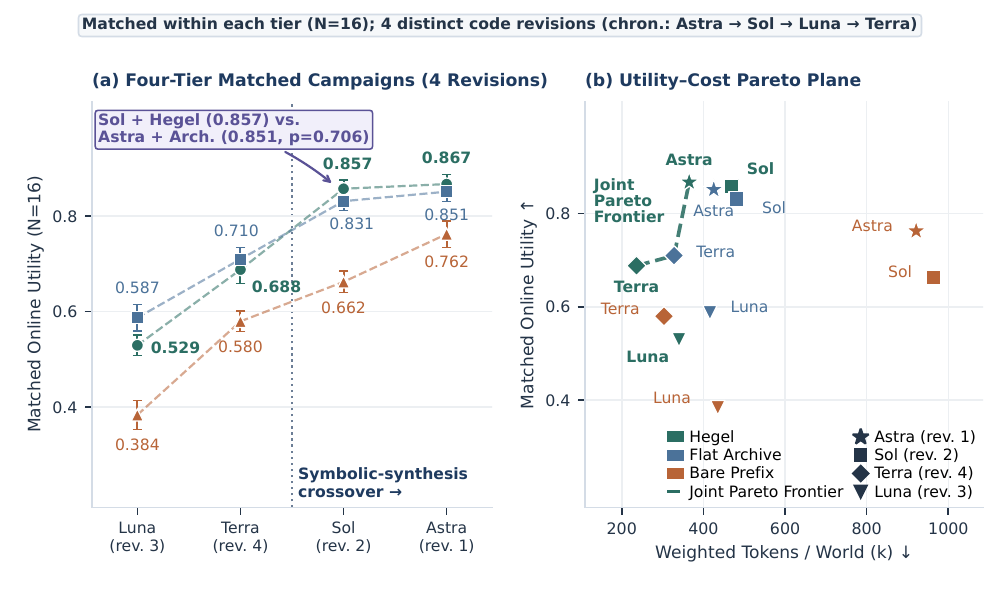}
  \caption{\textbf{Cross-Tier Trajectory Across Four Backbone--Revision Campaigns (Matched $N=16$).}
  \textbf{(a)} On the weaker backbone--revision campaigns (\texttt{Luna}, \texttt{Terra}), sparse abstraction lets \emph{Flat Archive} edge out or tie Hegel on online utility; on the stronger campaigns (\texttt{Sol}, \texttt{Astra}), Hegel leads both utility and call economy ($-41$--$45\%$ calls), while \texttt{Sol + Hegel} ($0.857$) beats \texttt{Astra + Bare} by $+9.5$ pp and sits close to \texttt{Astra + Archive} ($0.851$, $p=0.706$).
  \textbf{(b)} Utility--cost plane showing Hegel saving tokens at every tier and anchoring both extremes of the joint Pareto frontier.}
  \label{fig:cross-model}
\end{figure}

How does genealogical memory interact with the symbolic synthesis capacity of the underlying reasoning model? Table~\ref{tab:cross-model} and Figure~\ref{fig:cross-model} trace four backbone--revision configurations (matched Worlds~1--16) consistent with a \emph{symbolic-synthesis crossover}: once stronger models reliably mint reusable concepts, gate-verified zero-call closure rises from $7.6\%$ to $54.2\%$. All methods within a tier used the same code revision, whereas the four tiers used four distinct revisions (chronologically \texttt{Astra} $\to$ \texttt{Sol} $\to$ \texttt{Luna} $\to$ \texttt{Terra}), so comparisons across tiers cannot isolate model capability from implementation changes.

\paragraph{Consistent Bare-Prefix Gains and Token Economy.}
At every reasoning tier, the Hegel Machine beats \emph{Bare Prefix} by $+10.48$ to $+19.49$ pp ($p \le 0.0042$) at $0.397\times$--$0.781\times$ the token cost, and uses fewer API-weighted tokens than \emph{Flat Archive} across all four tiers ($0.720\times$--$0.974\times$). On the utility--cost plane (Figure~\ref{fig:cross-model}b), Hegel anchors both ends of the joint Pareto frontier.

\paragraph{Zero-Call Reuse Progression Across Four Backbone--Revision Campaigns.}
Gate-verified zero-call closure climbs steeply across the four campaigns ($7.6\% \to 28.6\% \to 50.0\% \to 54.2\%$), consistent with stronger proposers synthesizing cleaner reusable Concept Contracts (subject to the four-revision caveat above). None of the four matched 16-world Hegel-versus-Archive signed-rank tests crosses $p < 0.05$ (the significant $+3.58$ pp \texttt{Sol} gain appears on the full $N=24$ cohort in Table~\ref{tab:main-results}). On the weakest tier (\texttt{Luna}), shared abstractions rarely form, so \emph{Flat Archive} leads online utility by $+5.77$ pp ($p=0.058$) while spending $22.3\%$ more tokens. On \texttt{Terra}, sublation activates (retroactive relift $0.1615$ vs.\ $0.0000$), online utility is statistically indistinguishable ($p=0.404$), and Hegel cuts token cost by $28.0\%$. On the two frontier tiers (\texttt{Sol} and \texttt{Astra}), Hegel leads both online utility and call economy ($-41$--$45\%$ calls). Even on the weaker tiers, Hegel retains stronger combined 16-shot zero-call calibration means ($0.9066$ vs.\ $0.6768$ on \texttt{Luna}; $0.8717$ vs.\ $0.7600$ on \texttt{Terra}; Table~\ref{tab:nested-appendix}).

\paragraph{Cross-Tier Comparison.}
On matched Worlds~1--16, mid-tier \texttt{Sol} equipped with the Hegel Machine ($0.8573$, $187$ calls) beats flagship \texttt{Astra} running \emph{Bare Prefix} by $+9.49$ pp ($15/16$ worlds, $p=5.80\times 10^{-4}$) at half the token cost. Against flagship \texttt{Astra} running \emph{Flat Archive} ($0.8512$, $309$ calls), \texttt{Sol + Hegel} lands in a similar observed accuracy range ($+0.61$ pp, $8/16$ wins, $p=0.706$, 95\% CI $[-1.89, +3.40]$ pp; neither superiority nor equivalence established), while cutting LLM calls by $39.5\%$ at $+10.1\%$ higher weighted token spend.

\subsection{Long-Horizon Blanket Scaling Stress Test (8 to 256 Episodes)}
\label{sec:scalability}

\begin{figure}[!htbp]
  \centering
  \includegraphics[width=\textwidth]{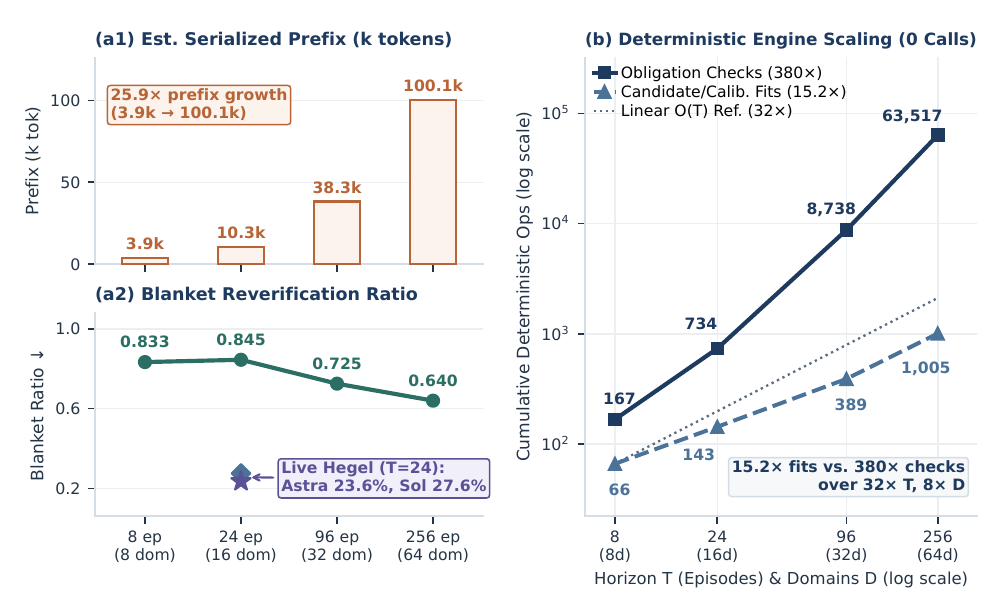}
  \caption{\textbf{Long-Horizon Verification Stress Test (8 to 256 Episodes, 8 to 64 Domains, 0 LLM Calls).}
  \textbf{(a)} Top: estimated serialized prefix grows $25.9\times$ ($3.9\mathrm{k} \to 100.1\mathrm{k}$ tokens). Bottom: zero-LLM blanket reverification ratio drops from $0.833$ to $0.640$ at 256 episodes, while live Hegel runs at $T=24$ average $23.6\%$--$27.6\%$.
  \textbf{(b)} Logged deterministic work counters on log--log axes across the joint $(T, D)$ ladder ($32\times$ horizon, $8\times$ domains): candidate-evaluation and calibration fits rise $15.2\times$ ($66 \to 1,005$) while obligation-explanation and calibration probes rise $380\times$ ($167 \to 63,517$).}
  \label{fig:scalability}
\end{figure}

To examine deterministic engine scaling beyond the 24-episode live horizon (whose serialized prefix peaks near $10.4\mathrm{k}$ estimated tokens), we evaluate a four-point zero-LLM-call structural scaling ladder growing jointly from $(8\text{ episodes}, 8\text{ domains})$ to $(256\text{ episodes}, 64\text{ domains})$ (Figure~\ref{fig:scalability}). Across both live runs and the stress test, the \emph{blanket reverification ratio} $\bar{r}(T)$ reports the run-averaged fraction $V_{\mathrm{blanket}} / V_{\mathrm{full}}$ of historical obligations checked per revision. We track deterministic workload through two audited call counters (total candidate/calibration fits and total obligation/probe evaluations) rather than low-level optimizer iterations.

As estimated serialized prefix length grows $25.9\times$ from $3.9\mathrm{k}$ to $100.1\mathrm{k}$ tokens, the zero-LLM blanket ratio falls from $0.833$ ($8$ ep) and $0.845$ ($24$ ep) to $0.725$ ($96$ ep) and $0.640$ ($256$ ep). Over the same ladder, logged candidate and calibration fits rise from $66 \to 143 \to 389 \to 1,005$, and logged obligation checks rise from $167 \to 734 \to 8,738 \to 63,517$ (Figure~\ref{fig:scalability}b). Descriptively, live frontier Hegel runs at $T=24$ maintain much smaller blanket ratios, averaging $23.6\%$ on \texttt{Astra} and $27.6\%$ on \texttt{Sol}, than the $0.845$ ratio seen under the zero-LLM deterministic-grammar fallback (online utility $0.143$--$0.393$). Because the live runs and zero-LLM ladder use different proposers and vary horizon and domain count together, we treat this comparison as descriptive rather than an asymptotic scaling fit. Zero blanket-audit failures occurred across all $311$ scheduled full-ledger parity recomputations ($2{,}459$ blanket-logged revisions across all 144 instrumented streams in the 384-run controlled benchmark: Full Hegel 72, Local Fixed 24, Local + Policy 24, and Tree Only 24).

\subsection{End-to-End Anatomy of a Live Frontier Stream}
\label{sec:anatomy}

\begin{figure}[tbp]
  \centering
  \includegraphics[width=0.90\textwidth]{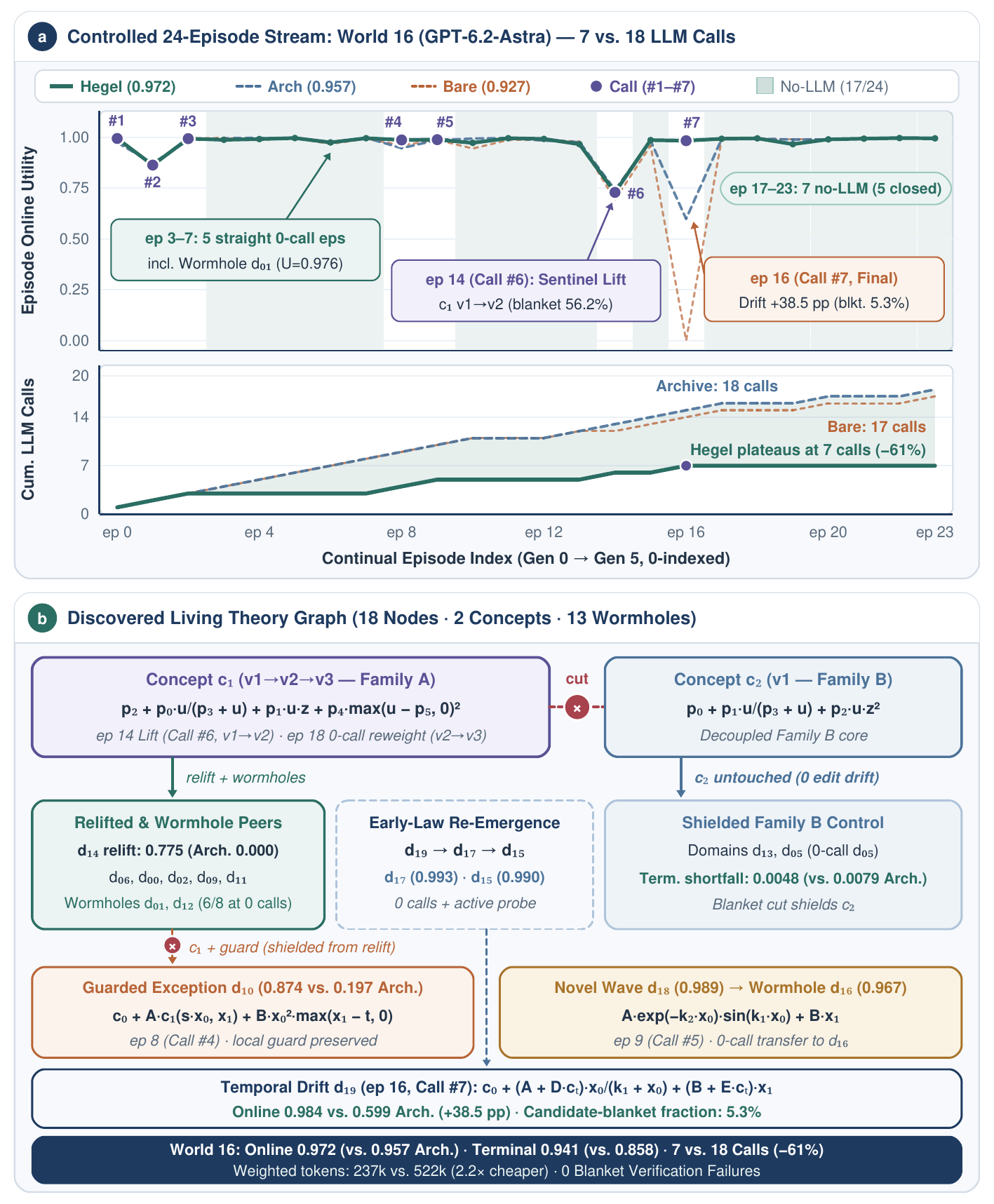}
  \caption{\textbf{Anatomy of a Live Continual Stream: Controlled World~16 on Flagship \texttt{GPT-6.2-Astra (ultra)}.}
  \textbf{(a)} Unedited 24-episode online utility (top; \emph{Hegel} $0.972$, \emph{Flat Archive} $0.957$, \emph{Bare Prefix} $0.927$) and cumulative LLM calls (bottom), plateauing at 7 calls vs.\ 18 for \emph{Flat Archive} ($-61\%$). Mint columns mark 17 zero-LLM-call episodes (15 gate-verified closures + 2 active-probing); purple dots $\#1$--$\#7$ mark the 7 LLM calls, with candidate-blanket fractions annotated at Calls~$\#6$ ($56.2\%$) and~$\#7$ ($5.3\%$).
  \textbf{(b)} Terminal living theory graph built in 7 calls (18 active nodes, 16 domains, 2 Concept Contracts, 13 wormholes), showing accepted equations, early-law re-emergence ($d_{19} \to d_{17} \to d_{15}$), wave transfer ($d_{18} \to d_{16}$), drift isolation, and frozen zero-call probes ($0.775$ relift, $0.874$ local exception, $c_2$ untouched with $0.0048$ composite Family~B degradation / terminal shortfall vs.\ $0.0079$ Archive).}
  \label{fig:real-anatomy}
\end{figure}

To show how the living theory graph works in practice, Figure~\ref{fig:real-anatomy} traces one complete, unedited 24-episode stream from our flagship \texttt{GPT-6.2-Astra (ultra)} suite (World~16). Across all 24 episodes, Hegel reaches $0.972$ online utility and $0.941$ terminal utility in just 7 LLM calls ($237\mathrm{k}$ weighted tokens). By comparison, \emph{Flat Archive} reaches $0.957$ online and $0.858$ terminal utility in 18 calls ($522\mathrm{k}$ tokens, $2.2\times$ the cost), and \emph{Bare Prefix} reaches $0.927$ / $0.811$ in 17 calls ($867\mathrm{k}$ tokens). Seventeen of Hegel's 24 episodes make no LLM calls at all: 15 pass gate-verified zero-call closure (12 with zero active queries and 3 with zero-LLM active probing), while 2 run zero-LLM active probing without passing the recorded closure gate.

The stream unfolds in four stages. First, three Generation-0 calls establish the initial rational saturation form, after which five consecutive zero-call episodes (ep~3--7) absorb new domains, including the axis-permuted wormhole $d_{01}$ ($0.976$). Call~\#4 (ep~8) builds guarded local exception $d_{10}$ directly on top of shared concept $c_1$, and Call~\#5 (ep~9) rejects the saturation prior to synthesize novel damped wave $d_{18}$ ($0.989$), which later transfers to $d_{16}$ via a validated wormhole at zero LLM calls (ep~13, $0.967$). At ep~14 (Call~\#6), high-regime sentinel $d_{06}$ triggers operational \emph{Aufhebung}: \texttt{Astra} upgrades $c_1$ ($v1 \to v2$) by adding the quadratic hinge (candidate-blanket fraction $56.2\%$), later refined to $v3$ by zero-call \emph{Ancestor Reweight} at ep~18. Call~\#7 (ep~16) isolates late temporal drift on $d_{19}$ ($0.984$ vs.\ $0.599$ Archive, $+38.5$ pp, candidate-blanket fraction $5.3\%$). The remaining seven episodes (ep~17--23) issue zero LLM calls: five close via zero-LLM, zero-query gate checks (including a second permuted wormhole $d_{12}$), while two superseded low-regime re-emergences (ep~17 $d_{17}$ and ep~20 $d_{15}$) reuse the archived early $d_{19}$ wormhole chain via zero-LLM active probing without passing the closure gate. On the frozen terminal graph, zero-call diagnostic probes score $0.775$ retroactive relift on $d_{14}$ (\emph{Flat Archive}: $0.000$), $0.874$ local-exception utility on $d_{10}$ (vs.\ $0.197$), and $0.0048$ composite Family~B degradation behind $c_2$'s cut boundary (equal here to terminal shortfall; vs.\ $0.0079$ Archive).

\subsection{External Real-World Scientific Validation}
\label{sec:real-science}

Sections~\ref{sec:main-results}--\ref{sec:anatomy} establish controlled causal attribution on synthetic continual worlds where the ground-truth laws fit our symbolic vocabulary and active probing is available. We next test whether the unmodified discovery engine transfers to noisy third-party physical archives under passive observation alone, with no core-engine edits, no active queries, and no synthetic nonlinear templates. A lightweight causal adapter applies fixed public unit conversions, fixed coordinate boxes, disjoint offline train/test splits, regime partitions, fixed tolerances (with no label-dependent standardization across episodes or splits), and domain/feature anonymization (verification controls in Appendix~\ref{app:integrity}) across four public archives:
\begin{enumerate}[leftmargin=1.6em,itemsep=1.5pt,topsep=2pt]
  \item \textbf{TU~Delft Yacht Hydrodynamics (1D; \citealt{gerritsma1981delft}):} Model-scale towing-tank experiments across 22 systematic yacht hull forms and 14 Froude speeds ($N=308$ measurements; target $\log(1+R_r)$, fixed tolerance $\tau=0.08$). Sixteen online hull forms stream across 18 episodes (early hulls enter in the low-Froude regime $\mathrm{Fr}\le 0.275$ before a sentinel hull crosses into the high-Froude wave-making regime $\mathrm{Fr}\ge 0.300$); five early hulls never receive high-Froude training data and serve as retrospective wave-drag probes, while six held-out hull forms define post-hoc calibration tasks.
  \item \textbf{NASA Langley Airfoil Self-Noise (3D; \citealt{brooks1989airfoil}):} 16 dual-regime NACA~0012 wind-tunnel configurations spanning five airfoil chords and four freestream speeds (features: scaled frequency, angle of attack $\alpha$, and log displacement thickness; target sound pressure level in $10$\,dB units, $\tau=4.0$\,dB). Twelve online configurations stream across 16 episodes transitioning from a low-angle benchmark split ($\alpha \le 5.5^\circ$) to a high-angle split ($\alpha > 5.5^\circ$).
  \item \textbf{NOAA Global Atmospheric $\mathrm{CO}_2$ Network (two time-derived coordinates; \citealt{petron2026noaacontinuous,lan2026noaaflask}):} 12 surface sampling sites (four continuous baseline observatories plus eight cooperative flask sites) spanning Northern and Southern Hemispheres over 1985--2023 (seasonal phase $x_0$ and normalized decade $c_t$; target in $20$\,ppm units, $\tau=2.8$\,ppm). Eight online sites (4N, 4S) stream across 16 episodes from Era~1 (1985--1996) through Era~3 (2010--2023) with hemisphere-flipped seasonal oscillations.
  \item \textbf{NIST StRD Heterogeneous Laboratory Physics (1D/2D; \citealt{guthrie1999strd}):} Eight distinct laboratory instruments (copper thermal expansion \texttt{Hahn1} split into cryogenic $T_{\mathrm{K}}\le 250$\,K vs.\ high-$T_{\mathrm{K}}$ sentinel, ultrasonic metal \texttt{Chwirut1}, semiconductor mobility \texttt{Thurber}, optical interference \texttt{Eckerle4}, electron microscope \texttt{Kirby2}, superconductivity \texttt{Bennett5}, iodine quantum defects \texttt{Roszman1}, and 2D dielectric breakdown \texttt{Nelson}; fixed rescaled instrument units and fixed coordinate boxes, $\tau=0.18$ on 1D instruments and $\tau=0.36$ on 2D \texttt{Nelson}) interleaved across 14 episodes to test multi-mechanism retention.
\end{enumerate}

We build two distinct split/ordering variants per archive (sharing each archive's underlying data pool, so the variants are not i.i.d.). Across all four archives, this yields 8 continual streams $\times$ 4 equal-power arms = 32 live runs on \texttt{GPT-6.2-Sol (high)} (350 unique LLM calls, $8.485\text{M}$ API-weighted tokens, with complete per-call token accounting under OS-level proposer isolation), comparing \emph{Hegel (Full)}, \emph{Flat Archive}, \emph{Bare Prefix}, and \emph{Local Only}. Here \emph{Hegel (Full)} vs.\ \emph{Local Only} toggles structural graph evolution and policy learning together, evaluating the full Hegel architecture rather than separating $\mathcal{H}_t$ from $\pi_t$. Across all real-world suites (Sections~\ref{sec:real-science}--\ref{sec:long-real-science}), \textbf{Retrospective Utility} (\texttt{Retro.\ $U$}) measures the frozen terminal state's mean held-out utility on unseen high-regime or later-era probes of early domains that never saw high-regime training data. Unlike Section~\ref{sec:probes}'s synthetic \emph{Retro Relift}, which specifically measures lifting early Family~A domains across an unobserved piecewise hinge, smooth standalone curves can earn high baseline \texttt{Retro.\ $U$} on continuous real archives without cross-domain concept sharing. As defined in Section~\ref{sec:worlds}, Table~\ref{tab:real-science} reports gate-verified zero-call closure (\texttt{0-Call Clos.}), whereas Section~\ref{sec:long-real-science} reports zero-call held-out success (\texttt{0-Call Held.}).

\begin{figure}[!htbp]
  \centering
  \includegraphics[width=\textwidth]{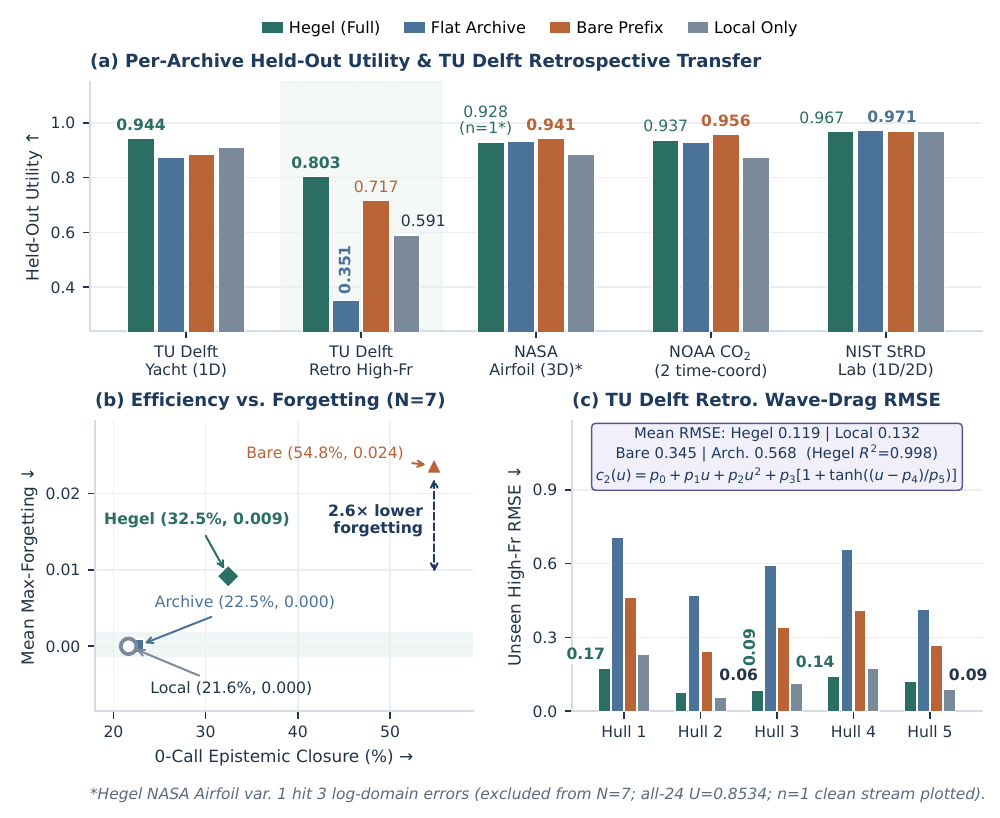}
  \caption{\textbf{Short-Horizon External Real-World Scientific Validation Across Four Third-Party Physical Archives (\texttt{GPT-6.2-Sol (high)}, Unmodified Core Engine, Strictly Causal Scaling).}
  \textbf{(a)} Per-archive held-out utility (winning comparator labeled in every group; Hegel NASA bar is $n=1$ clean stream) and TU~Delft retrospective high-Froude wave-drag transfer (shaded), where \emph{Hegel (Full)} reaches $0.803$ vs.\ $0.351$ for \emph{Flat Archive}.
  \textbf{(b)} Matched $N=7$ efficiency--forgetting trade-off: \emph{Hegel (Full)} raises zero-call closure by $+9.9$ pp over \emph{Flat Archive} and $+10.8$ pp over \emph{Local Only} while maintaining $2.6\times$ lower mean per-stream maximum forgetting than \emph{Bare Prefix} ($0.0092$ vs.\ $0.0237$; $0.0000$ across all five clean TU~Delft, NASA, and NOAA streams).
  \textbf{(c)} Per-hull unseen high-Froude RMSE on TU~Delft variant~1 across all five never-high-tested hull forms (mean $0.119$ for \emph{Hegel (Full)} vs.\ $0.132$ \emph{Local Only}, $0.345$ \emph{Bare Prefix}, and $0.568$ \emph{Flat Archive}; \emph{Local Only} edges \emph{Hegel} on $2/5$ hulls), alongside the synthesized wave-transition Concept Contract extracted from the terminal graph.}
  \label{fig:real-science}
\end{figure}

Table~\ref{tab:real-science} and Figure~\ref{fig:real-science} summarize per-archive results across both variants, including one concrete real-world failure. NASA Airfoil variant~1 exposed an unguarded input shift: a negative wormhole offset made the argument of a proposed logarithm nonpositive, causing three domain errors (one online error at episode~4 and two terminal-probe errors on $1/12$ configurations; exact shifted-input condition in Table~\ref{tab:real-science}). Physical-RMSE and pooled-$R^2$ terminal aggregates for that stream are therefore undefined; on the $22/24$ valid terminal probes it scored $0.9310$ utility ($2.76$\,dB RMSE), and under our declared failure-inclusive utility rule (scoring the two failed terminal probes at zero) its all-24 terminal utility is defined at $0.8534$. We therefore lead with the failure-inclusive all-$N=8$ utility summary across every comparator, alongside the originally designated complete-case $N=7$ clean-stream aggregate (required for finite physical-RMSE and pooled-$R^2$ comparisons; nominal stream-wise $p$-values and intervals over correlated split pairs).

\begin{table}[!htbp]
\centering
\caption{\textbf{Short-Horizon External Real-World Scientific Validation on \texttt{GPT-6.2-Sol (high)} (Unmodified Core Engine, Zero Active Queries, Strictly Causal Fixed Scaling, 32 Live Runs).} Per-archive means across two split/ordering variants per archive (RMSE in $\log(1{+}R_r)$ for TU~Delft, dB for NASA, ppm for NOAA, and fixed rescaled instrument units for NIST), followed by both the failure-inclusive \textbf{All-8} summary (scoring the 2 failed NASA Airfoil variant~1 terminal probes at $0$, giving $0.8534$) and the \textbf{Clean-Case ($N=7$)} aggregate excluding that stream (where Hegel logged 3 singular-domain errors on $1/12$ configurations).}
\label{tab:real-science}
\footnotesize
\setlength{\tabcolsep}{2.2pt}
\renewcommand{\arraystretch}{1.12}
\begin{tabular}{@{}llccccccc@{}}
\toprule
\textbf{External Archive} & \textbf{Method} & \shortstack{\textbf{Term.}\\\textbf{$U$} $\uparrow$} & \shortstack{\textbf{Phys.}\\\textbf{RMSE} $\downarrow$} & \shortstack{\textbf{Pooled}\\\textbf{$R^2$} $\uparrow$} & \shortstack{\textbf{Retro.}\\\textbf{$U$} $\uparrow$} & \shortstack{\textbf{Max}\\\textbf{Forg.} $\downarrow$} & \shortstack{\textbf{0-Call}\\\textbf{Clos.} $\uparrow$} & \textbf{Calls} \\
\midrule
\multirow{4}{*}{\shortstack[l]{\textbf{TU Delft Yacht}\\(1D, 22 hulls, $n=2$)}}
 & \textbf{Hegel (Full)} & \textbf{0.9436} & \textbf{0.0451} & \textbf{0.9952} & \textbf{0.8028} & \textbf{0.0000} & 30.6\% & 12.5 \\
 & Flat Archive & 0.8734 & 0.1014 & 0.9646 & 0.3510 & \textbf{0.0000} & 8.3\% & 16.5 \\
 & Bare Prefix & 0.8862 & 0.0689 & 0.9907 & 0.7171 & 0.0104 & \textbf{55.6\%} & \textbf{8.0} \\
 & Local Only & 0.9112 & 0.0827 & 0.9628 & 0.5906 & \textbf{0.0000} & 8.3\% & 16.5 \\
\midrule
\multirow{4}{*}{\shortstack[l]{\textbf{NASA Airfoil}\\(3D, 16 configs)}}
 & \textbf{Hegel (Full)}$^\dagger$ ($n=1$) & 0.9283 & 2.867\,dB & 0.6731 & 0.8518 & \textbf{0.0000} & 25.0\% & 12.0 \\
 & Flat Archive ($n=2$) & 0.9339 & 2.645\,dB & 0.6093 & 0.8437 & \textbf{0.0000} & 18.8\% & 13.0 \\
 & Bare Prefix ($n=2$) & \textbf{0.9414} & \textbf{2.345\,dB} & \textbf{0.7927} & \textbf{0.8810} & 0.0264 & \textbf{68.8\%} & \textbf{5.0} \\
 & Local Only ($n=2$) & 0.8865 & 6.522\,dB & $-11.68$ & 0.5969 & \textbf{0.0000} & 9.4\% & 14.5 \\
\midrule
\multirow{4}{*}{\shortstack[l]{\textbf{NOAA $\mathrm{CO}_2$}\\(2D time, 12 stns, $n=2$)}}
 & \textbf{Hegel (Full)} & 0.9371 & 1.762\,ppm & 0.9866 & 0.7550 & \textbf{0.0000} & 31.2\% & 11.0 \\
 & Flat Archive & 0.9279 & 2.018\,ppm & 0.9787 & 0.7245 & \textbf{0.0000} & 21.9\% & 12.5 \\
 & Bare Prefix & \textbf{0.9561} & \textbf{1.230\,ppm} & \textbf{0.9976} & \textbf{0.9443} & 0.0356 & \textbf{62.5\%} & \textbf{6.0} \\
 & Local Only & 0.8753 & 3.493\,ppm & 0.9590 & 0.6483 & \textbf{0.0000} & 21.9\% & 12.5 \\
\midrule
\multirow{4}{*}{\shortstack[l]{\textbf{NIST StRD Lab}\\(1D/2D, 8 instr., $n=2$)}}
 & \textbf{Hegel (Full)} & 0.9672 & 0.0714 & 0.9923 & --- & 0.0321 & \textbf{39.3\%} & \textbf{8.5} \\
 & Flat Archive & \textbf{0.9715} & \textbf{0.0638} & 0.9926 & --- & \textbf{0.0000} & \textbf{39.3\%} & \textbf{8.5} \\
 & Bare Prefix & 0.9703 & 0.0718 & 0.9888 & --- & 0.0237 & \textbf{39.3\%} & \textbf{8.5} \\
 & Local Only & 0.9687 & 0.0678 & \textbf{0.9928} & --- & \textbf{0.0000} & \textbf{39.3\%} & \textbf{8.5} \\
\midrule
\multirow{4}{*}{\shortstack[l]{\textbf{All-8 Overall}\\(failure-inclusive)}}
 & \textbf{Hegel (Full)} & 0.9347 & --- & --- & --- & 0.0080 & 30.0\% & 90 tot. \\
 & Flat Archive & 0.9267 & --- & --- & --- & \textbf{0.0000} & 22.1\% & 101 tot. \\
 & Bare Prefix & \textbf{0.9385} & --- & --- & --- & 0.0240 & \textbf{56.5\%} & \textbf{55 tot.} \\
 & Local Only & 0.9104 & --- & --- & --- & \textbf{0.0000} & 19.7\% & 104 tot. \\
\midrule
\multirow{4}{*}{\shortstack[l]{\textbf{Clean-Case}\\($N=7$ streams)}}
 & \textbf{Hegel (Full)} & \textbf{0.9463} & --- & 0.9459 & --- & 0.0092 & 32.5\% & 76 tot. \\
 & Flat Archive & 0.9251 & --- & 0.9183 & --- & \textbf{0.0000} & 22.5\% & 88 tot. \\
 & Bare Prefix & 0.9374 & --- & \textbf{0.9651} & --- & 0.0237 & \textbf{54.8\%} & \textbf{50 tot.} \\
 & Local Only & 0.9092 & --- & $-2.546$ & --- & \textbf{0.0000} & 21.6\% & 89 tot. \\
\bottomrule
\end{tabular}
\par\smallskip\raggedright\footnotesize
$^\dagger$ NASA Airfoil variant~1 logged 3 domain errors (2 terminal probes on $1/12$ configurations + 1 ep-4 online probe) when the shifted argument $\xi_{\mathrm{sh}} = \xi - 1$ to $\log(1{+}\xi_{\mathrm{sh}})$ reached $\xi_{\mathrm{sh}} \le -1$ ($\xi \le 0$); conditional $22/24$ utility $=0.9310$ ($2.76$\,dB), all-24 utility $=0.8534$. Because comparators average $n=2$ variants in the NASA block while Hegel reports clean variant~0 ($n=1$), matched variant-0 ($n=1$) comparator scores are: \emph{Flat Archive} $0.9304$ ($2.784$\,dB, $R^2=0.5566$), \emph{Bare Prefix} $0.9365$ ($2.539$\,dB, $R^2=0.8013$), and \emph{Local Only} $0.8544$ ($9.791$\,dB, $R^2=-23.652$).
\end{table}

Table~\ref{tab:real-science} and Figure~\ref{fig:real-science} highlight three findings. First, the unmodified engine transfers directly to noisy physical archives: on TU~Delft Yachts it cuts unseen high-Froude wave-drag RMSE in $\log(1{+}R_r)$ by $3.3\times$ over \emph{Flat Archive} ($0.158$ vs.\ $0.520$, reaching $4.8\times$ on variant~1; Figure~\ref{fig:real-science}c), and on NASA Airfoil variant~0 it prevents \emph{Local Only}'s severe extrapolation blowup ($R^2 = 0.673$ vs.\ $-23.652$). Across all $N=8$ streams under the declared failure-inclusive rule (scoring the two failed NASA Airfoil variant~1 probes at zero, giving $0.8534$), \emph{Hegel (Full)} averages $0.9347$ terminal utility, ahead of \emph{Local Only} ($0.9104$; $+2.43$ pp, $p=0.195$; equal-weight 4-archive mean identically $+2.43$ pp, $p=0.250$) and \emph{Flat Archive} ($0.9267$; $+0.80$ pp, $p=0.461$), while trailing \emph{Bare Prefix} ($0.9385$; $-0.38$ pp, $p=0.195$). In the separate complete-case sensitivity over the $N=7$ cleanly completed streams (conditioning on Hegel completing without domain errors across correlated split pairs), \emph{Hegel (Full)} averages $0.9463$, leading \emph{Local Only} by $+3.71$ pp ($0.9092$, 95\% CI $[+1.40, +5.93]$ pp, $p=0.0469$, $6/7$ streams; 4-archive clean-case mean using Airfoil variant~0 only: $+4.17$ pp; $+10.8$ pp zero-call closure, $-14.6\%$ calls, $-8.0\%$ weighted tokens), \emph{Flat Archive} by $+2.12$ pp ($0.9251$, $p=0.156$; $+9.9$ pp zero-call closure, $p=0.0625$, $-13.6\%$ calls), and \emph{Bare Prefix} by $+0.89$ pp ($0.9374$, $p=0.297$).

Second, the engine discovers compact, reusable symbolic concepts directly from anonymized real data. On TU~Delft variant~1, it synthesizes a shared wave-transition curve $c_2(u) = p_0 + p_1 u + p_2 u^2 + p_3(1 + \tanh((u-p_4)/p_5))$ linked across 15 validated hull wormholes (pooled terminal $R^2 = 0.9981$). On NOAA $\mathrm{CO}_2$, it extracts composed secular-harmonic curves ($c_3(c_2)$, $R^2 = 0.9806$; $c_2(c_1)$, $R^2 = 0.9927$), and on NIST StRD it achieves $0.901$--$0.997$ per-probe terminal utility across all 18 probes in both variants (per-probe $R^2 \in [0.945, 0.99998]$ on $17/18$ probes and $0.701$ on one high-$T$ probe in variant~1; pooled $R^2 = 0.9923$) with only $3$--$5$ validated wormholes.

Third, these short streams ($T=14$--$18$) leave two open questions. On homogeneous single-family streams short enough to fit inside one prompt (NASA variant~0 and NOAA $\mathrm{CO}_2$), \emph{Bare Prefix} resynthesis uses fewer calls and tokens overall ($50$ calls / $1.422\text{M}$ tokens vs.\ Hegel's $76$ / $2.089\text{M}$ across $N=7$), at the price of $2.6\times$ higher forgetting ($0.0237$ vs.\ $0.0092$). Together with the NASA Airfoil domain error, this directly motivates testing our bounded-prefix, $k$-ary, domain-guarded extensions on longer multi-family streams ($T=48$--$56$) across multiple backbones.

\subsection{Long-Horizon Multi-Family Real-World Replication}
\label{sec:long-real-science}

To test those questions under a single frozen implementation with all three extensions enabled (Section~\ref{sec:aufhebung}), we keep strictly causal fixed scaling, zero active queries, domain/feature anonymization, and symmetric OS-level isolation identical across every arm, and construct three longer multi-family benchmarks ($T=48$--$56$ episodes) from third-party observational and physical-simulation archives:
\begin{enumerate}[leftmargin=1.6em,itemsep=1.5pt,topsep=2pt]
  \item \textbf{NOAA 4-Gas Global Atmospheric Network ($T=48$, 36 online + 12 nested domains; \citealt{lan2026noaaflask,noaagml2019ch4,noaagml2019n2o,noaagml2019sf6}):} Monthly surface flask dry-air mole fractions for four trace gases ($\mathrm{CO}_2$, $\mathrm{CH}_4$, $\mathrm{N}_2\mathrm{O}$, $\mathrm{SF}_6$) across 15 Northern and Southern Hemisphere observatories (1998--2025; seasonal phase $x_0$ and normalized time $c_t$; fixed physical unit offsets/scales and tolerances: $3.2$\,ppm, $17.6$\,ppb, $1.4$\,ppb, $0.35$\,ppt), combining four distinct atmospheric kinetic families, hemisphere phase inversions, post-2011 unseen-decade transfer, and early-era revisits.
  \item \textbf{NASA Ames C-MAPSS Turbofan Fleet ($T=48$, 36 online + 8 nested engines; \citealt{saxena2008damage}):} Raw unsmoothed fuel-flow-to-static-pressure ratio trajectories (sensor $s_{12}$, in $\mathrm{lb}\,\mathrm{s}^{-1}\,\mathrm{psi}^{-1}$, fixed tolerance $\tau=0.65$) from the single-operating-condition, two-fault \texttt{FD003} subset of the NASA C-MAPSS \emph{physical turbofan degradation simulation}, interleaving two opposite-sign accelerating fault modes (high-pressure compressor vs.\ fan degradation), early-life to late-life extrapolation, and historical revisits. At prediction time, the predictor observes strictly causal elapsed operational age ($x_0 = \mathrm{cycle}/100$, exposing neither remaining useful life nor lifetime fraction), while cohort selection (engines with realized lifetime $\ge 160$ cycles) and the $60\%/40\%$ early/late partition are retrospective offline benchmark constructions rather than prospective online prognostics.
  \item \textbf{Four-Discipline Multi-Physics Super-Stream ($T=56$, 44 online systems):} Interleaves all four third-party archives from Section~\ref{sec:real-science} (12 TU~Delft hulls in 1D, 12 NASA Langley airfoils in 3D, 12 NOAA $\mathrm{CO}_2$ sites in 2D, and 8 NIST StRD laboratory instruments in 1D/2D) into a single heterogeneous 56-episode stream.
\end{enumerate}

Our main long-horizon evaluation comprises 48 paired runs ($T=48$--$56$) comparing \emph{Hegel (Full)}, \emph{Flat Archive}, \emph{Bare Prefix}, and \emph{Local Only} across both split/ordering variants ($v \in \{0, 1\}$, with $v=1$ frozen prospectively under a one-shot stopping rule) of all three suites on \texttt{GPT-6.2-Sol (high)} and \texttt{GPT-6.1-Terra (high)}, with zero runtime or verification errors. Because paired variants share each underlying archive (and Multi-Physics $v=1$ also served as our upgrade diagnostic), these six blocks per backbone are correlated rather than 12 independent datasets; we therefore report descriptive contrasts without independent-sample $p$-values. Ten auxiliary checks from the same 58-run frozen campaign ($2{,}099$ calls total: a 2-run prompt-budget diagnostic and 8 short-archive variant-0 coverage runs, leaving NASA Airfoil variant~1 un-rerun under our frozen-protocol stopping rule) are tallied separately in Appendix~\ref{app:integrity}.

\begin{table}[!htbp]
\centering
\caption{\textbf{Long-Horizon Multi-Family Real-World Paired Replication (48 Live Runs, $T=48$--$56$; 6 Paired Blocks per Backend).} Split into two stacked panels for print legibility. Panel~A reports 6-block means for utilities and per-stream pooled $R^2$ (mean / median), minimum worst-probe $R^2$, and pooled catastrophic failure rate across 450 terminal probes per arm (invalid, $R^2<0$, or $\mathrm{RMSE}/\tau>5$). Panel~B reports unweighted 6-block means for zero-call held-out success (\texttt{0-Call Held.}: episodes with zero LLM calls, a valid step, and held-out probes passing tolerance without requiring the internal gate; e.g., $10/56$ held-out successes vs.\ $11/56$ no-LLM episodes on \texttt{Sol} Multi-Physics $v=1$), 6-block total calls, maximum single-call prompt length (Peak In), aggregate token-weighted cache hit share ($T_{\mathrm{cac}} / (T_{\mathrm{unc}} + T_{\mathrm{cac}})$ across all 6 blocks), and 6-block aggregate API-weighted token cost $C_{\mathrm{tok}} = T_{\mathrm{unc}} + 0.1\,T_{\mathrm{cac}} + 4\,T_{\mathrm{out}}$. Complete per-block breakdowns appear in Appendix~\ref{app:prior-study} (Table~\ref{tab:long-per-block-appendix}); per-trigger catastrophe sub-counts and per-episode validated-obligation coverage fractions are not separately disaggregated in these summary tables.}
\label{tab:long-real-science}
\footnotesize
\setlength{\tabcolsep}{4.5pt}
\renewcommand{\arraystretch}{1.12}
\begin{tabular}{@{}llcccccc@{}}
\toprule
\multicolumn{8}{@{}l}{\textbf{Panel A: Predictive Accuracy, Retrospective Transfer, and Extrapolation Tails}} \\
\midrule
\textbf{Backend} & \textbf{Method} & \shortstack{\textbf{Online}\\\textbf{$U$} $\uparrow$} & \shortstack{\textbf{Term.}\\\textbf{$U$} $\uparrow$} & \shortstack{\textbf{Retro.}\\\textbf{$U$} $\uparrow$} & \shortstack{\textbf{Mean / Med.}\\\textbf{Pooled $R^2$}} & \shortstack{\textbf{Worst}\\\textbf{$R^2$}} & \shortstack{\textbf{Cat.\ Rate}\\(450 probes) $\downarrow$} \\
\midrule
\multirow{4}{*}{\shortstack[l]{\texttt{GPT-6.2-Sol}\\(\texttt{high}, 6 blocks)}}
 & \textbf{Hegel (Full)} & \textbf{0.9542} & 0.9203 & 0.7050 & 0.8142 / 0.9471 & $-150.45$ & 9.33\% (42) \\
 & Flat Archive & 0.9482 & 0.9172 & 0.6850 & \textbf{0.9420} / 0.9643 & \textbf{$-3.00$} & 12.67\% (57) \\
 & Bare Prefix & 0.9457 & \textbf{0.9454} & \textbf{0.8653} & 0.8541 / \textbf{0.9828} & $-26.67$ & \textbf{7.11\% (32)} \\
 & Local Only & 0.9372 & 0.9083 & 0.7303 & 0.9198 / 0.9589 & $-4.19$ & 12.89\% (58) \\
\midrule
\multirow{4}{*}{\shortstack[l]{\texttt{GPT-6.1-Terra}\\(\texttt{high}, 6 blocks)}}
 & \textbf{Hegel (Full)} & 0.9495 & 0.9102 & 0.6504 & 0.3756 / 0.9431 & $-1{,}625.61$ & \textbf{10.00\% (45)} \\
 & Flat Archive & \textbf{0.9563} & \textbf{0.9252} & \textbf{0.7300} & \textbf{0.9441 / 0.9578} & $-15.54$ & 10.89\% (49) \\
 & Bare Prefix & 0.8224 & 0.8728 & 0.6528 & $-3{,}626.75$ / 0.9492 & $-1.15\times 10^6$ & 14.44\% (65) \\
 & Local Only & 0.9361 & 0.9026 & 0.6853 & 0.9247 / 0.9451 & \textbf{$-4.19$} & 12.89\% (58) \\
\bottomrule
\end{tabular}

\vspace{0.55em}
\begin{tabular}{@{}llccccc@{}}
\toprule
\multicolumn{7}{@{}l}{\textbf{Panel B: Zero-Call Reuse, Prompt Footprint, and API-Weighted Token Economy}} \\
\midrule
\textbf{Backend} & \textbf{Method} & \textbf{0-Call Held.\ $\uparrow$} & \textbf{Calls} & \textbf{Peak In $\downarrow$} & \textbf{Cache \%} & \textbf{$C_{\mathrm{tok}}$ (M) $\downarrow$} \\
\midrule
\multirow{4}{*}{\shortstack[l]{\texttt{GPT-6.2-Sol}\\(\texttt{high}, 6 blocks)}}
 & \textbf{Hegel (Full)} & 24.1\% & 231 & \textbf{20.8K} & \textbf{22.2\%} & \textbf{6.192} \\
 & Flat Archive & 13.8\% & 256 & 59.1K & 8.7\% & 7.168 \\
 & Bare Prefix & \textbf{44.7\%} & \textbf{159} & 25.6K & 18.3\% & 7.778 \\
 & Local Only & 13.4\% & 260 & 21.5K & 16.5\% & 7.420 \\
\midrule
\multirow{4}{*}{\shortstack[l]{\texttt{GPT-6.1-Terra}\\(\texttt{high}, 6 blocks)}}
 & \textbf{Hegel (Full)} & \textbf{29.9\%} & \textbf{215} & 17.4K & 45.1\% & \textbf{2.614} \\
 & Flat Archive & 11.0\% & 270 & 50.5K & 20.7\% & 5.548 \\
 & Bare Prefix & 11.8\% & 269 & 25.4K & 34.3\% & 5.191 \\
 & Local Only & 13.2\% & 259 & \textbf{16.9K} & \textbf{47.9\%} & 3.007 \\
\bottomrule
\end{tabular}
\par\smallskip\raggedright\footnotesize
Completion-weight sensitivity ($C_{\mathrm{tok}}(w_{\mathrm{out}}) = T_{\mathrm{unc}} + 0.1\,T_{\mathrm{cac}} + w_{\mathrm{out}}\,T_{\mathrm{out}}$): at the registered weight $w_{\mathrm{out}}=4$, \emph{Hegel (Full)} is cheaper on \texttt{Sol} in $5/6$ blocks vs.\ \emph{Flat Archive} (exception: Multi-Physics $v=0$, $1.476\text{M}$ vs.\ $1.322\text{M}$), $5/6$ vs.\ \emph{Local Only} (exception: Multi-Physics $v=1$, $+0.48\%$), and $6/6$ vs.\ \emph{Bare Prefix}, and on \texttt{Terra} in $6/6$ blocks vs.\ every comparator. In aggregate across $w_{\mathrm{out}}$, \emph{Hegel (Full)} stays cheaper on \texttt{Sol} for $w_{\mathrm{out}} \lesssim 6.00$ vs.\ \emph{Flat Archive}, $w_{\mathrm{out}} \gtrsim 1.78$ vs.\ \emph{Bare Prefix}, and all $w_{\mathrm{out}} \ge 0$ vs.\ \emph{Local Only}; on \texttt{Terra}, it stays cheaper in aggregate for $w_{\mathrm{out}} \lesssim 67.43$ vs.\ \emph{Flat Archive} and all $w_{\mathrm{out}} \ge 0$ vs.\ \emph{Bare Prefix} and \emph{Local Only} (at $w_{\mathrm{out}}=1$, \emph{Hegel} beats \emph{Terra Local Only} in $4/6$ blocks).
\end{table}

\begin{figure}[!htbp]
  \centering
  \includegraphics[width=\textwidth]{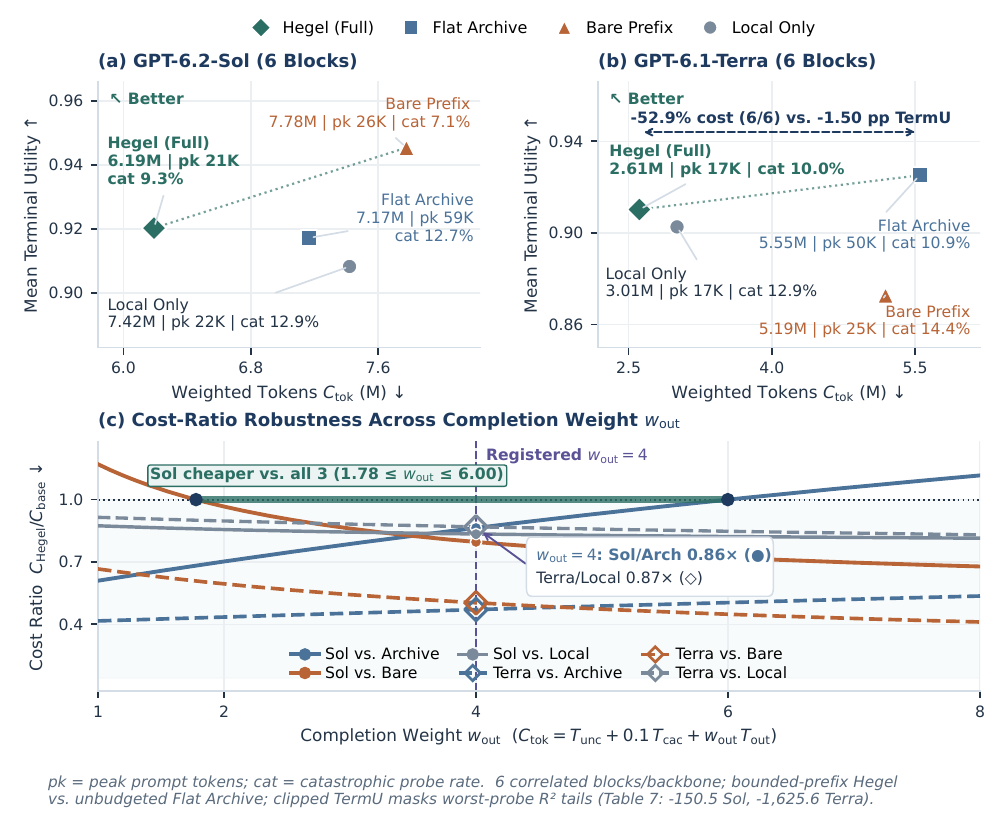}
  \caption{\textbf{Long-Horizon Multi-Family Replication Across Two Backends (48 Paired Runs = 6 Correlated Blocks per Backend).}
  Over longer heterogeneous streams, bounded living-graph memory lowers aggregate token cost on both backends, while accuracy depends on the backbone and the validity of reused laws.
  \textbf{(a)} On \texttt{Sol}, \emph{Hegel (Full)} reaches the lowest cost ($6.19\text{M}$, peak prompt $20.8\text{K}$) and edges \emph{Flat Archive} ($+0.30$ pp) and \emph{Local Only} ($+1.20$ pp) on terminal utility, while \emph{Bare Prefix} scores higher ($0.9454$) at the highest cost ($7.78\text{M}$).
  \textbf{(b)} On \texttt{Terra}, \emph{Hegel (Full)} cuts aggregate cost in half vs.\ \emph{Flat Archive} ($-52.9\%$, $6/6$ blocks, peak $17.4\text{K}$ vs.\ $50.5\text{K}$) and \emph{Bare Prefix} ($-49.7\%$), tracing an accuracy--cost frontier against \emph{Flat Archive} ($-1.50$ pp terminal utility) while avoiding \emph{Bare Prefix} collapse ($0.8728$, $14.4\%$ catastrophic).
  \textbf{(c)} Cost-ratio robustness across completion weights $w_{\mathrm{out}} \in [1, 8]$ (registered $w_{\mathrm{out}}=4$ and \texttt{Sol} crossovers $w_{\mathrm{out}} \approx 1.78$ vs.\ \emph{Bare Prefix}, $6.00$ vs.\ \emph{Flat Archive}; clipped terminal utility masks Table~\ref{tab:long-real-science}'s worst-probe $R^2$ tails).}
  \label{fig:long-real-science}
\end{figure}

Across these longer real-world streams, compute economy and predictive accuracy pull apart (Table~\ref{tab:long-real-science} and Figure~\ref{fig:long-real-science}). System-level token savings hold on both backbones, while predictive accuracy shows backbone-dependent trade-offs and serious high-regime extrapolation risk. Four findings summarize the 48 paired runs:

\begin{enumerate}[leftmargin=1.6em,itemsep=2.5pt,topsep=2pt]
  \item \textbf{System-Level Token Economy, Prompt-Budget Scope, Retention, and Multi-Arity Reuse:} At the registered completion weight ($w_{\mathrm{out}}=4$), \emph{Hegel (Full)} records the lowest aggregate API-weighted token cost on both backbones: $6.192\text{M}$ on \texttt{Sol} ($-13.6\%$ to $-20.4\%$, cheaper in $5/6$--$6/6$ blocks) and $2.614\text{M}$ on \texttt{Terra} ($-13.1\%$ to $-52.9\%$, cheaper in $6/6$ blocks against every baseline), with peak prompts ($20.8\text{K}$ and $17.4\text{K}$) roughly $65\%$ smaller than \emph{Flat Archive}'s $59.1\text{K}$ and $50.5\text{K}$ (full $w_{\mathrm{out}}$ crossover bounds in Table~\ref{tab:long-real-science} and Figure~\ref{fig:long-real-science}c).

  This cost win is a system-level comparison between bounded-prefix curation and unbudgeted archive serialization, not an isolated graph-versus-flat test under identical prompt budgets. \emph{Bare Prefix} omits archived model state and serializes accumulating observations and diagnostics ($25.4$--$25.6\text{K}$ peak), whereas \emph{Flat Archive} appends both that payload and its full unbudgeted archive state ($50.5$--$59.1\text{K}$ peak, $8.7$--$20.7\%$ cache hit). Hegel's $6{,}500$-token setting targets only the pinned observation and living-graph neighborhood digest (outside fixed system instructions and output schemas, explaining the $17.4$--$20.8\text{K}$ full prompt shared with \emph{Local Only}; Appendix~\ref{app:impl-notes}). Because the earlier unbounded-prompt variant of Hegel ($1.972\text{M}$) exceeded \emph{Flat Archive} ($1.711\text{M}$) on \texttt{Sol} Multi-Physics $v=1$, a symmetrically budgeted \emph{Flat Archive} remains an important future control (Section~\ref{sec:limitations}). Across all $1{,}216$ instrumented primary episodes, validated obligations held $100\%$ retention, and primary Hegel graphs logged $106$ multi-arity bindings and upgrades including $27$ in-place version bumps ($23$ $C^{(1)} \to C^{(2)}$ and $4$ $C^{(2)} \to C^{(3)}$; $140$ / $35$ across all 58 runs).

  \item \textbf{Backend-Dependent \emph{Bare Prefix} Sign Flip:} On \texttt{Sol}, \emph{Hegel (Full)} leads \emph{Bare Prefix} on online utility ($0.9542$ vs.\ $0.9457$), whereas \emph{Bare Prefix} (which re-synthesizes candidate laws from the full observation prefix after resetting prior state) remains the top terminal and retrospective accuracy arm, beating Hegel by $+2.51$ pp terminal utility ($5/6$ blocks) and $+16.03$ pp retrospective utility with fewer catastrophic probes ($7.11\%$ vs.\ $9.33\%$), while costing $+25.6\%$ more tokens ($1.90\times$ completions) and hitting one C-MAPSS $v=0$ blowup ($R^2 = 0.201$, worst $-26.67$). On \texttt{Terra}, that advantage flips: \emph{Bare Prefix} costs $1.99\times$ as much and trails Hegel by $12.71$ pp online ($5/6$ blocks) and $3.74$ pp terminal ($3/6$ blocks), an average driven largely by Multi-Physics $v=1$ ($-20.70$ pp vs.\ $-0.34$ pp across the other five blocks), while suffering extreme C-MAPSS blowups ($R^2 = -21{,}760$ on $v=0$ and $-4.49$ on $v=1$).

  \item \textbf{Cost--Accuracy Frontier vs.\ \emph{Flat Archive} and \emph{Local Only}'s Retrospective Lead:} Against \emph{Flat Archive}, Hegel records closely similar terminal utility on \texttt{Sol} ($+0.30$ pp, within observed run-to-run variability on Multi-Physics $v=1$) at $-13.6\%$ cost, whereas on \texttt{Terra} \emph{Flat Archive} wins accuracy consistently ($5/6$ terminal, $+1.50$ pp; $5/6$ retrospective, $+7.96$ pp) at $2.12\times$ the token cost and $2.89\times$ the peak prompt, placing the two on an explicit cost--accuracy frontier. Against \emph{Local Only}, Hegel leads on online utility, terminal utility, catastrophic rate, zero-call held-out success ($1.8\times$--$2.3\times$), and cost, yet trails on retrospective utility ($-2.54$ pp \texttt{Sol}, $-3.49$ pp \texttt{Terra}). That retrospective deficit concentrates on heterogeneous multi-physics and degradation streams (while Hegel beats \emph{Local Only} in $3/4$ NOAA 4-Gas blocks where shared secular-harmonic atmospheric trends transfer cleanly). Trace inspection indicates a contributing rather than exclusive mechanism: early zero-call reuse of an un-upgraded low-regime contract hurt domain $d_{15}$ on \texttt{Sol} Multi-Physics $v=0$, yet on $v=1$ the worst failing domains ($d_{09}$, $d_{26}$) did invoke the LLM on a $v3$ concept, showing that poor high-regime extrapolations also arise after active synthesis.

  \item \textbf{High-Regime Extrapolation Tails, Clipped-Utility Masking, and Run-to-Run Tail Variance:} A theory can become cheaper to reuse without becoming safer to extrapolate. \emph{Hegel (Full)} records the lowest median per-stream pooled $R^2$ of all four arms on both backbones ($0.9471$ on \texttt{Sol}; $0.9431$ on \texttt{Terra}) and suffers genuine high-regime misses with large tolerance-normalized physical errors: up to $R^2 = -150.45$ ($\mathrm{RMSE}/\tau = 23.70$) on \texttt{Sol} Multi-Physics $v=1$ (where all three comparators also scored negative $R^2 \in [-0.49, -0.26]$) and $R^2 = -1{,}625.61$, $-497.72$, and $-93.81$ ($\mathrm{RMSE}/\tau = 43.79$, $18.18$, $55.92$) on \texttt{Terra} C-MAPSS $v=1$. Clipped utility cannot distinguish a $55.9\tau$ blowup from a $10\tau$ miss: both receive the same penalty, so \texttt{Terra} terminal utility ($0.9102$) looks close to \emph{Flat Archive} ($0.9252$) even though mean $R^2$ drops to $0.3756$. These failures bring the scoping duality of Section~\ref{sec:genesis} to life on real data: a law can stay reliable where it has been tested and fail sharply outside its observed covariates until a counterexample arrives (with active synthesis also capable of producing high-regime misses, as noted above). Finally, repeating \texttt{Sol} Multi-Physics $v=1$ under identical code and ordering kept mean online/terminal utility ($0.45$ pp spread) and cost ($+2.5\%$) stable, yet dropped retrospective utility by $5.10$ pp ($0.6859 \to 0.6349$) and worsened worst-probe $R^2$ from $-6.74$ to $-150.45$, showing substantial stochastic tail variance.
\end{enumerate}

\FloatBarrier
\section{Cognitive Science Synthesis and Related Work}
\label{sec:discussion}

\subsection{Post-Results Cognitive Science Synthesis}
\label{sec:cog-synth}

Table~\ref{tab:cognitive-map} aligns the executable mechanisms of Section~\ref{sec:method} and the controlled empirical signatures of Sections~\ref{sec:main-results}--\ref{sec:scalability} with the core computational principles of \citet{griffiths2024bayesian}, showing how each principle operates under non-stationary continual drift.

\begin{table}[!htbp]
\centering
\caption{\textbf{Cognitive-Science Analogies (\citealt{griffiths2024bayesian}) Mapped to Hegel Machine Modules and Measured System-Level Observables.} Each row pairs a cognitive analogy with the corresponding module in Section~\ref{sec:method} and the measured system-level observable from Sections~\ref{sec:main-results}--\ref{sec:scalability} (which evaluate bundled architectures rather than isolating every primitive individually); real-world boundary conditions from Sections~\ref{sec:real-science}--\ref{sec:long-real-science} are synthesized in Section~\ref{sec:cog-synth}.}
\label{tab:cognitive-map}
\footnotesize
\setlength{\tabcolsep}{4.5pt}
\renewcommand{\arraystretch}{1.18}
\begin{tabularx}{\textwidth}{@{}>{\raggedright\arraybackslash}p{3.15cm}>{\raggedright\arraybackslash}p{3.75cm}>{\raggedright\arraybackslash}p{4.15cm}>{\raggedright\arraybackslash}X@{}}
\toprule
\textbf{Cognitive Principle} & \textbf{Core Intuition} (\citealt{griffiths2024bayesian}) & \textbf{Hegel Machine Mechanism} & \textbf{Measured System Observable} \\
\midrule
Bayesian Occam's Razor (Ch.~3; \citealt{mackay2003information}, Ch.~28) & Penalize gratuitous complexity; prevent small-sample overfitting & Bit-calibrated MDL (Eq.~\ref{eq:mdl}) + pure-likelihood Schur screening (Prop.~\ref{prop:schur}) & Blocks unidentifiable splits and local modifiers (full system) \\
Graphical Screening (Ch.~4; \citealt{pearl2009causality}) & Markov blankets isolate local causal neighborhoods & Fault-audited Dynamic Revision Blanket (Prop.~\ref{prop:blanket}) & Reverifies $23.6$--$27.6\%$ prior obligations live; $4.3\times$ lower composite Fam.\ B degrad.\ vs.\ Archive \\
Active Experimental Inquiry (Ch.~7; \citealt{cortes2019disagreement}) & Select discriminating probes between rival theories & Finite-pool disagreement active probing (\textsc{Acquire}) & $0.9877$ vs.\ $0.3152$ \emph{Bare Prefix} on underdetermined regimes (full system) \\
Hierarchical Overhypotheses (Ch.~8; \citealt{kemp2007learning,kemp2008discovery}) & Abstract priors share statistical strength across domains & MAP-pooled Concept Contracts + Generalized Wormholes & $+13.5$--$26.9$ pp ($11.9\times$--$81.0\times$ utility ratio) 4-shot transfer vs.\ Archive at 0 calls \\
Open-Ended Structure Growth (Ch.~9) & Representational complexity expands when data demand it & Open-ended branching (Split / Lift) + Collapse compression & Reverified fraction falls to $64.0\%$ at 256 ep while graph grows across 64 domains \\
Resource-Rationality (Ch.~13; \citealt{lieder2020resource}) & Allocate finite compute only when marginal value warrants it & Identifiability-gated zero-call closure + blanket localization & Gate-closes $51.9$--$54.2\%$ episodes with 0 LLM calls; $-43$--$45\%$ calls vs.\ Archive \\
Executable Program LoT (Ch.~18--19; \citealt{goodman2008rational,rule2020child}) & Concepts are executable programs composed from a growing library & Audited symbolic mechanisms + online operator invention & Autonomously synthesizes, composes, and reuses executable concepts (World~16, TU~Delft, NOAA) \\
Rational Constructivism (Ch.~20; \citealt{gopnik2007bayesian,xu2013rational}) & ``Child as scientist'': anomalies trigger structural theory shifts & Operational \emph{Aufhebung} (Thesis $\to$ Antithesis $\to$ Synthesis) & Preserves limiting cases ($0.9888$ re-emergence) \& targeted relift ($0.1222$ vs.\ $0.0000$ Archive) \\
\bottomrule
\end{tabularx}
\end{table}

Adding the real-world results (Sections~\ref{sec:real-science}--\ref{sec:long-real-science}) refines two parts of this correspondence. First, under noisy measurements without an active oracle, \emph{Bayesian Occam's razor} and \emph{minimal commitment} cut both ways. In full-system comparisons, the Hegel architecture lowers unseen high-Froude wave-drag error by $3.3\times$ on TU~Delft Yacht vs.\ \emph{Flat Archive} and beats \emph{Local Only} in $3/4$ NOAA 4-Gas retrospective blocks. Yet on heterogeneous streams, leaving locally validated fits unguarded outside their observed covariate hull permits severe high-regime extrapolation tails and leaves \emph{Hegel (Full)} behind \emph{Local Only} on aggregate retrospective utility. Second, \emph{resource-rationality} shifts from clear frontier-model wins on the controlled benchmark into a real cost--accuracy trade-off on longer multi-family streams: bounded-prefix curation and zero-call reuse lower aggregate API-weighted cost by $13.1\%$--$52.9\%$ on both backends, while trading off accuracy against costlier full-prefix resynthesis on \texttt{Sol} and unbudgeted archive conditioning on \texttt{Terra}. Adding prospective covariate-hull guards, so the engine knows \emph{when not to extrapolate} before a counterexample arrives, follows directly from these real-world stress tests.

\subsection{Related Work}
\label{sec:related}

\paragraph{Autonomous Scientific Discovery and Recursive Self-Improvement.}
Recent self-improving and scientific agents advance automated discovery within bounded settings: \textsc{AlphaEvolve} \citep{novikov2025alphaevolve} evolves algorithmic programs under fixed human evaluators; the \emph{Darwin G\"odel Machine} \citep{zhang2026dgm} realizes an empirical archive approximation to \citet{schmidhuber2007godel}'s G\"odel Machine by rewriting its own coding agent; \emph{The AI Scientist-v2} \citep{yamada2025aiscientistv2} runs agentic tree search over research plans; \emph{Co-Scientist} \citep{gottweis2026coscientist} and \emph{Robin} \citep{ghareeb2026robin} orchestrate multi-agent biomedical workflows; and the \emph{Red Queen G\"odel Machine} \citep{iacob2026redqueen} co-evolves task agents with evaluators. Whereas these systems evolve isolated programs, research plans, iterative laboratory workflows, or co-evolving evaluators, the Hegel Machine pursues epistemic RSI by maintaining a shared executable genealogy of scientific laws, keeping superseded limiting cases alive and localizing retention checks under regime change.

\paragraph{Falsification-Driven Discovery and Symbolic Regression.}
Separating genuine law discovery from textbook memorization has motivated anti-memorization benchmarks such as \textsc{LLM-SRBench} \citep{shojaee2025llmsrbench}, while \textsc{POPPER} \citep{huang2025popper} turns Karl Popper's falsificationism \citep{popper1959logic} into multi-agent sequential hypothesis testing with statistical error control. The Hegel Machine shares this focus on active falsification, targeting online restructuring of a shared multi-domain library of executable equations under deterministic tolerance and retention gates (without claiming \textsc{POPPER}'s sequential statistical error-rate control).

\paragraph{Program Library Learning and Continual Agent Memory.}
Our versioned Concept Contract library connects directly to wake--sleep Bayesian program learning (\textsc{DreamCoder}; \citealt{ellis2023dreamcoder}; \textsc{LAPS}; \citealt{wong2021laps}) and statistical or LLM-driven predicate invention \citep{kok2007statistical,yu2026advent}. Both \textsc{DreamCoder} and \textsc{LAPS} already learn reusable executable abstractions via offline wake--sleep consolidation; our contribution is an online dialectical revision and verification procedure that versions shared contracts under non-stationary regime shifts while keeping superseded fits runnable as scope-guarded limiting cases. On the memory side, continual LLM agents such as \textsc{Voyager} \citep{wang2024voyager}, \textsc{Reflexion} \citep{shinn2023reflexion}, \textsc{Self-Refine} \citep{madaan2023selfrefine}, \textsc{HippoRAG} \citep{gutierrez2024hipporag}, and \textsc{HippoRAG~2} \citep{gutierrez2025hipporag2} store skills, verbal critiques, or associative passages for non-parametric retrieval (with \textsc{HippoRAG} representing an associative retrieval paradigm rather than a scored head-to-head comparator in our regression benchmarks). On the controlled benchmark, head-to-head comparisons against equal-power \emph{Flat Archive} and two-pass \emph{Self-Refine} show that the combined living-graph architecture cuts both composite Family~B degradation and deliberative LLM calls.

\paragraph{Applied Category Theory and Categorical Scientific Discovery.}
Applied category theory offers a compositional language for typed schemas, structure-preserving morphisms, and functorial data migration \citep{spivak2014category,fong2019seven}. Most closely related in agentic science, \citet{wang2026categorical} formalize self-revising scientific discovery systems by representing committed states as copresheaves over typed artifact schemas, realized provenance as categories of elements, and discovery moves as verified regime transitions that transport prior evidence via left Kan extension and compare against the post-transition state to isolate residual discovery content, audited on protein-mechanics and alloy-fatigue case studies. The Hegel Machine shares this commitment to typed provenance and auditable regime transitions, drawing directly on the same morphism-based perspective for Generalized Wormholes. Our focus is complementary: whereas \citet{wang2026categorical} emphasize categorical schema-extension semantics for scientific workflows, we operationalize continual multi-domain epistemic RSI over executable equations, combining affine-gauge wormholes and non-transitive Lipschitz error composition with preserved zero-call limiting cases, pure-likelihood Schur identifiability screening, and dynamic revision blankets evaluated across controlled continual benchmarks and real physical archives.

\paragraph{Philosophy of Science, Belief Revision, and Bayesian Cognition.}
Our architecture also connects to classic accounts of scientific change. In \citet{lakatos1978methodology}'s methodology of scientific research programmes, a protected \emph{hard core} sits behind a revisable \emph{protective belt} of auxiliary hypotheses. In the Hegel Machine, shared Concept Contracts act as revisable cores while scoped local branches and wormhole guards form an executable protective belt whose boundary shifts whenever bit-calibrated MDL favors Concept Lift over local patching. Compared to AGM belief revision \citep{huber2013belief}, which enforces minimal change on propositional belief sets through abstract epistemic entrenchment, our revision blanket localizes verification for proposed edits to executable symbolic programs under quantitative retention constraints (analogous to posterior predictive model checking; \citealt{gelman1996posterior}), addressing evidence that raw LLMs struggle to update hypotheses systematically \citep{xiong2026hypothesis}.

\section{Limitations and Future Directions}
\label{sec:limitations}

Four boundaries limit our current empirical conclusions and point to concrete next steps.

First, our primary controlled benchmark (Sections~\ref{sec:protocol}--\ref{sec:anatomy}) uses synthetic continuous nonlinear mechanisms whose ground-truth forms fit our symbolic vocabulary, with known tolerances and an active measurement oracle. Our external real-world validation spans both unmodified short-horizon archives (Section~\ref{sec:real-science}; $T=14$--$18$) and a 58-run frozen-implementation campaign anchored by 48 paired long-horizon runs ($T=48$--$56$; Section~\ref{sec:long-real-science}). Zero domain or runtime errors occurred across those 58 frozen runs (the earlier failing NASA Airfoil variant~1 stream was not rerun), and the bounded-prefix Hegel system reached the lowest aggregate API-weighted token cost on both evaluated backends. Three real-data limitations remain:
\begin{enumerate}[leftmargin=1.6em,itemsep=1.5pt,topsep=2pt]
  \item \emph{Asymmetric archive budgeting:} The long-horizon cost comparison pairs bounded-prefix Hegel (and \emph{Local Only}) against unbudgeted \emph{Flat Archive} serialization ($50.5$--$59.1\text{K}$ peak prompt). A symmetrically budgeted \emph{Flat Archive} control is needed to separate graph compression from prompt-curation engineering.
  \item \emph{Low dimension and correlated blocks:} The suites remain low-dimensional ($1$--$3$ inputs) and consist of six correlated blocks per backend across three benchmark families rather than a large unseen testbed.
  \item \emph{Accuracy trade-offs and high-regime tails:} \emph{Hegel (Full)} trails \emph{Bare Prefix} on \texttt{Sol} terminal and retrospective utility (while leading online) and trails \emph{Flat Archive} on \texttt{Terra} accuracy, trails \emph{Local Only} on retrospective utility across both backends, posts the lowest median pooled $R^2$, and remains exposed to severe high-regime extrapolation tails under minimal-commitment scoping.
\end{enumerate}
In the terms of Section~\ref{sec:genesis}, those extrapolation tails show the practical cost of lacking an explicit \emph{robustification operator} (widening nominal point laws into uncertainty envelopes or conservative covariate-hull guards), which is the counterpart to explicit \emph{idealization operators} (approximated here only passively through MDL length preference). Clamping or abstaining outside verified covariate hulls, adding symmetrically budgeted archive and unconstrained code-agent baselines, and scaling to higher-dimensional ($p > 5$) unseen scientific campaigns are our immediate priorities.

Second, while the $N=24$ paired ablation isolates the combined living theory graph $\mathcal{H}_t$ as the main driver ($+24.16$ pp, $p=1.19\times 10^{-7}$), it does not sub-ablate Concept Contracts, wormholes, archival limits, and blanket localization individually. In addition, the primary \emph{Hegel} vs.\ \emph{Flat Archive} comparison leaves prior-precision propagation asymmetric (fixed donor-centered priors vs.\ carried Gauss--Newton precision; Appendix~\ref{app:impl-notes}), and our Schur screen can be hardened numerically by replacing truncated Gram-matrix pseudoinverses with scale-invariant rank-revealing Jacobian decompositions. Meanwhile, the generation-updated policy $\pi_t$ gives a positive but statistically inconclusive gain ($+1.44$ pp, $p=0.169$; interaction $I_U=+0.0082$, $p=0.178$) across 24-episode, 6-generation streams. Longer live horizons ($T \ge 96$), granular graph sub-ablations under matched prior-update policies, and richer meta-policies are needed to isolate each graph primitive on its own and test whether $\pi_t$ compounds over dozens of generations.

Third, prioritizing zero-call structural reuse lowers API-weighted token spend and LLM calls overall, but trails \emph{Flat Archive} on ultra-sparse 3--4 point online adversarial-prior episodes (narrowing to $-4.2$ to $-5.5$ pp on 4-point stream batches; separately, in frozen-state zero-LLM adversarial calibration at $n=16$, Hegel reaches $0.9815 > 0.9230$ on \texttt{Astra}, while trailing \emph{Flat Archive} on valid-prior $n=16$ calibration on \texttt{Sol} by $-32.33$ pp and \texttt{Terra} by $-5.53$ pp). Tighter early-falsification triggers for sparse anomalies are a direct fix. Fourth, our four-tier scaling study (Section~\ref{sec:cross-model}) spans four distinct codebase revisions across tiers (every within-tier comparison holds the revision fixed) and exhibits a pattern consistent with stronger proposers synthesizing more reusable abstractions and reaching higher zero-call closure, while weaker models still gain large bare-prefix rescues and token savings; isolating a causal model-capability threshold requires rerunning all tiers on one frozen revision.

Beyond these immediate engineering fixes, the fixed-feature regression engine evaluated here is a scoped object-level step within a broader Hegelian discovery programme. Four foundational extensions remain open:
\begin{enumerate}[leftmargin=1.6em,itemsep=1.5pt,topsep=2pt]
  \item \emph{Generalized non-affine morphisms and multi-scale renormalization:} Move beyond affine gauge wormholes (Eq.~\ref{eq:wormhole-eval}) toward non-affine functors and natural transformations capturing symmetry, conservation, negative-feedback spans (such as Le Chatelier--Lenz), and coarse-graining projections connecting microscopic and emergent scales.
  \item \emph{Representation and observation co-evolution:} Add representation-collision lower-bound diagnostics (flagging identical feature views with conflicting targets) and primal--dual probe-induced geometries that expand latent variables or measurement features rather than holding $\mathcal{F}_t$ fixed.
  \item \emph{Formal out-of-language invention certification:} Pair open-ended symbolic synthesis with extensional quotient-closure checks that certify when a new operator genuinely escapes the expressive closure of prior primitives.
  \item \emph{Non-regression and real-world agent domains:} Extend living theory graphs from low-dimensional continuous equations to executable program DAGs, combinatorial optimization meta-priors, and multi-step experimental workflows.
\end{enumerate}

\section{Conclusion}
\label{sec:conclusion}

Continual scientific discovery breaks down when agents either drown in raw history or overwrite falsified laws and erase their causal lineage. The Hegel Machine builds epistemic recursive self-improvement around a single structural commitment: \emph{the history of assumptions is the theory itself}. By keeping superseded laws, shared Concept Contracts, typed cross-domain wormholes, and scope-guarded exceptions inside one executable, versioned theory graph, the engine turns falsification from destructive erasure into structured sublation.

Empirically, our 474-run evaluation separates verified systems gains from open boundaries. Controlled paired ablations on \texttt{Sol} ($N=24$) isolate $+24.16$ pp of online utility ($p=1.19\times 10^{-7}$) in enabling the combined living-graph package $\mathcal{H}_t$ over graph-free \emph{Local + Policy}, whereas outer policy tuning $\pi_t$ remains statistically inconclusive ($+1.44$ pp, $p=0.169$). Against a structured \emph{Flat Archive}, the Hegel Machine raises \texttt{Sol} online utility by $+3.58$ pp ($p=0.00390$; $+1.59$ pp, $p=0.0833$ on \texttt{Astra}), cuts frontier LLM calls by $43$--$45\%$, lowers composite Family~B degradation by $4.3\times$ ($0.0076$ vs.\ $0.0326$; local-only arms score $0.0058$--$0.0059$ without cross-domain sharing), and lifts 4-shot valid-prior utility by $+13.5$ to $+26.9$ pp (while trailing \emph{Flat Archive} on \texttt{Sol} valid $n=16$ calibration by $32.3$ pp). Passive external archives show both immediate short-horizon transfer ($3.3\times$ lower unseen wave-drag $\log(1{+}R_r)$ RMSE on TU~Delft Yachts vs.\ \emph{Flat Archive}, with all-8 terminal means trailing \emph{Bare Prefix} by $0.38$ pp when two failed terminal probes in one stream with three logged errors score zero) and system-level API-weighted token economy with zero runtime errors on longer multi-family streams, while exposing backbone-dependent accuracy trade-offs and unguarded high-regime extrapolation tails.

Scientific progress is not merely the replacement of old beliefs by new ones; it is the accumulation of structured knowledge about where those beliefs work, where they break, and how they fit together. Our positive results show that structuring executable memory for reuse and localized verification yields substantial call and token savings alongside strong online continual performance. Our failures point to the equally clear lesson ahead: remembering a law is not the same as knowing where it remains safe to extrapolate. The history matters because its surviving parts remain executable.

\paragraph{Code, Data, and Reproducibility.}
The complete frozen implementation of the Hegel Machine, equal-power baseline harnesses, automated contract-verification tests, deterministic figure-generation scripts, and machine-readable JSON provenance ledgers covering all 474 live runs and the zero-LLM scaling ladder are available at \url{https://github.com/erzhu419/Assumption-Agent} (under \texttt{Hegel Machine/}). External benchmark streams rely exclusively on publicly released archival and physical-simulation datasets (TU~Delft Yacht Hydrodynamics, NASA Langley Airfoil Self-Noise, NOAA GML Atmospheric Trace Gases, NIST StRD Nonlinear Reference Datasets, and the NASA Ames C-MAPSS Turbofan Degradation Simulation), with deterministic seed, protocol, and implementation specifications documented in Appendices~\ref{app:integrity}--\ref{app:impl-notes}.

\clearpage
{\sloppy\raggedright
\bibliographystyle{elsarticle-harv}
\bibliography{references}
}

\clearpage
\appendix
\section{Proofs of Propositions \ref{prop:schur} and \ref{prop:blanket}}
\label{app:proofs}

\begin{proof}[Proof of Proposition~\ref{prop:schur}]
Let $J(\hat{\phi}) = [J_\theta(\hat{\phi}),\, J_\eta(\hat{\phi})] \in \mathbb{R}^{m \times (p_\theta + p_\eta)}$ denote the Jacobian of the candidate mechanism evaluated at fitted parameters $\hat{\phi}$ on the $m$ deduplicated observed rows $(X_t, y_t)$, with variance weight $\omega = \sigma^{-2} > 0$, so that the pure-likelihood empirical Fisher matrix is $I_{\mathrm{data}} = \omega\,J(\hat{\phi})^\top J(\hat{\phi}) \succeq 0$. For any target coordinate $\phi_j$, let $v = J_{\cdot, j}(\hat{\phi}) \in \mathbb{R}^m$ and let $J_{-j} \in \mathbb{R}^{m \times (p-1)}$ collect the remaining columns, with Gram matrix $G_{-j} = J_{-j}^\top J_{-j}$. The scalar Schur complement in Eq.~\eqref{eq:schur} equals
\[
s_j(\hat{\phi})
\;=\; \omega\bigl(v^\top v - v^\top J_{-j} G_{-j}^{+} J_{-j}^\top v\bigr)
\;=\; \omega\,\bigl\|(I_m - P_{-j}) v\bigr\|_2^2,
\]
where $P_{-j} = J_{-j} G_{-j}^{+} J_{-j}^\top$ is the orthogonal projection onto $\operatorname{col}(J_{-j})$ and $G_{-j}^{+}$ is the Moore--Penrose pseudoinverse. Since $\omega > 0$, $s_j(\hat{\phi}) = 0$ if and only if $(I_m - P_{-j}) v = 0$, i.e., $v \in \operatorname{col}(J_{-j})$. This subsumes both zero local sensitivity ($v = 0$, e.g., an additive modifier $\gamma u z$ on $z \equiv 0$) and exact local collinearity with shared parameters (e.g., an unanchored scale factor redundant with a shared slope).

To establish Claim~(2), note that the profiled local MAP information (marginal precision under the local Gaussian approximation) of an unprioritized coordinate $\eta$ equals the minimum of the quadratic form $\min_{\alpha} \bigl(\omega\|J_\eta - J_{-\eta}\alpha\|_2^2 + \|R_C \alpha_\theta\|_2^2\bigr)$, which is strictly positive whenever $J_\eta \neq 0$ and no zero-prior-penalty linear combination of the remaining columns reproduces $J_\eta$. Concretely, for a scalar shared parameter $\theta$ and collinear local modifier $\eta$ with $J_\eta = J_\theta = u \neq 0$ and inherited prior precision $r_C^2 > 0$ on $\theta$ alone,
\[
I_{\mathrm{MAP}}
\;=\; \omega \begin{pmatrix} \|u\|_2^2 & \|u\|_2^2 \\ \|u\|_2^2 & \|u\|_2^2 \end{pmatrix}
+ \begin{pmatrix} r_C^2 & 0 \\ 0 & 0 \end{pmatrix}
\quad\Longrightarrow\quad
s_{\eta}^{\mathrm{MAP}}
\;=\; \omega\|u\|_2^2 - \frac{(\omega\|u\|_2^2)^2}{\omega\|u\|_2^2 + r_C^2}
\;=\; \frac{\omega\|u\|_2^2\, r_C^2}{\omega\|u\|_2^2 + r_C^2} \;>\; 0,
\]
purely because prior certainty $r_C^2$ on $\theta$ penalizes compensating perturbations in $\theta$. Because $I_{\mathrm{data}}$ omits $R_C^\top R_C$ on \emph{all} coordinates (including $\theta$), $s_\eta(\hat{\phi}) = 0$ identically whenever $J_\eta \in \operatorname{col}(J_{-\eta})$. In exact arithmetic, requiring $s_j(\hat{\phi}) > \max\bigl(\epsilon_{\mathrm{schur}},\, 10^{-7}\,[I_{\mathrm{data}}]_{j,j}\bigr)$ (with absolute floor $\epsilon_{\mathrm{schur}} = 10^{-6}$ by default) therefore prevents parent prior certainty from certifying collinear or unobserved local modifiers locally at $\hat{\phi}$ (subject to the finite-precision truncated-pseudoinverse caveat in Appendix~\ref{app:impl-notes}).
\end{proof}

\begin{proof}[Proof of Proposition~\ref{prop:blanket}]
Consider any previously validated obligation $o \in \mathcal{D}_t^{\mathrm{val}} \setminus \mathcal{D}_{\mathrm{reverify}}(\Delta)$ anchored at node $w = v(o) \notin B_{\mathrm{verify}}(\Delta)$ with observed inputs $X_o$, targets $y_o$, and accuracy tolerance $\tau_o$. By hypothesis, $\mathrm{RMSE}_o(\mathcal{H}_t) \le \tau_o$ and $o$ retains the same valid directed acyclic evaluation routing path in $\mathcal{H}'$. For each node $u$ on that path, let $X_o^{\mathrm{routed}}(u)$ denote the union of all transformed inputs evaluated at $u$ across every invocation along $o$'s routing path. Let $G_{\mathrm{act}}(w)$ be the subgraph of nodes outside $B_{\mathrm{verify}}(\Delta)$ reachable from $B_{\mathrm{edit}}(\Delta)$ along active edges that are not structurally decoupled on $o$'s routed inputs (neither guard-inactive nor blocked in the active causal DAG under intervention), ordered topologically.

We prove by topological induction over every node $z \in G_{\mathrm{act}}(w)$ that the uniform output shift over $X_o^{\mathrm{routed}}(z)$ satisfies
\[
\sup_{x \in X_o^{\mathrm{routed}}(z)} \bigl|f'_z(x) - f_z(x)\bigr| \;\le\; \delta_z(o),
\]
where $\delta_z(o)$ obeys Eq.~\eqref{eq:lip-stop}. If $G_{\mathrm{act}}(w)$ is empty (no active ancestors in $B_{\mathrm{edit}}(\Delta)$), then $\delta_w(o) = 0$ and $\hat{y}_o(\mathcal{H}') = \hat{y}_o(\mathcal{H}_t)$ exactly (yielding exact cached $L_{\mathrm{NLL}}$ equivalence and $\mathrm{RMSE}_o(\mathcal{H}') = \mathrm{RMSE}_o(\mathcal{H}_t) \le \tau_o$).

Otherwise, consider any $z \in G_{\mathrm{act}}(w)$ and any routed evaluation point $x \in X_o^{\mathrm{routed}}(z)$. Because $z \notin B_{\mathrm{verify}}(\Delta)$ and $B_{\mathrm{edit}}(\Delta) \subseteq B_{\mathrm{verify}}(\Delta)$, every active parent invocation slot feeding $z$ at $x$ falls into one of two multisets: either the boundary slot multiset $\mathcal{I}_{\partial}(z)$ (calling a boundary node $u \in B_{\mathrm{verify}}(\Delta)$ whose output at its routed input in $X_o^{\mathrm{routed}}(u)$ shifts by at most $\varepsilon_\iota(o)$ by hypothesis) or the exterior slot multiset $\mathcal{I}_{\mathrm{int}}(z)$ (calling an unedited exterior parent $p \notin B_{\mathrm{verify}}(\Delta)$ whose output over $X_o^{\mathrm{routed}}(p)$ shifts by at most $\delta_p(o)$ by the induction hypothesis, with repeated invocations of the same parent listed as distinct slots). Ordering all active incoming invocation slots $\iota_1, \dots, \iota_k$ of $z$ and telescoping from the old parent-invocation vector $a^{(0)}$ (under $\mathcal{H}_t$) to the new vector $a^{(k)}$ (under $\mathcal{H}'$) one slot at a time via mixed intermediate vectors $a^{(0)}, a^{(1)}, \dots, a^{(k)}$ inside the mixed old/new hyperrectangle, the unedited evaluation function at $z$ obeys the valid mixed-input slot Lipschitz constants $L_\iota(o)$ at every step, yielding
\[
\sup_{x \in X_o^{\mathrm{routed}}(z)} \bigl|f'_z(x) - f_z(x)\bigr|
\;\le\; \sum_{\iota=(u \to z) \in \mathcal{I}_{\partial}(z)} L_\iota(o)\,\varepsilon_\iota(o)
\;+\; \sum_{\iota=(p \to z) \in \mathcal{I}_{\mathrm{int}}(z)} L_\iota(o)\,\delta_p(o)
\;=\; \delta_z(o).
\]
Evaluating at the terminal anchor $z = w = v(o)$ (accounting simultaneously for all reconverging active paths and repeated parent invocations in the DAG) and applying Eq.~\eqref{eq:lip-stop} gives
\[
\mathrm{RMSE}\bigl(\hat{y}_o(\mathcal{H}'),\; \hat{y}_o(\mathcal{H}_t)\bigr)
\;\le\; \|\hat{y}_o(\mathcal{H}') - \hat{y}_o(\mathcal{H}_t)\|_\infty
\;\le\; \delta_w(o)
\;\le\; \mathrm{slack}(o)
\;=\; \tau_o - \mathrm{RMSE}_o(\mathcal{H}_t).
\]
Finally, the triangle inequality on the normalized $\ell_2$ RMSE norm yields
\[
\mathrm{RMSE}_o(\mathcal{H}')
\;\le\; \mathrm{RMSE}_o(\mathcal{H}_t) + \mathrm{RMSE}\bigl(\hat{y}_o(\mathcal{H}'),\; \hat{y}_o(\mathcal{H}_t)\bigr)
\;\le\; \mathrm{RMSE}_o(\mathcal{H}_t) + \bigl(\tau_o - \mathrm{RMSE}_o(\mathcal{H}_t)\bigr)
\;=\; \tau_o.
\]
Thus every previously validated obligation $o \in \mathcal{D}_t^{\mathrm{val}} \setminus \mathcal{D}_{\mathrm{reverify}}(\Delta)$ satisfies $\mathrm{RMSE}_o(\mathcal{H}') \le \tau_o$. Because every previously validated obligation inside $\mathcal{D}_{\mathrm{reverify}}(\Delta) \cap \mathcal{D}_t^{\mathrm{val}}$ is explicitly re-evaluated in $\mathcal{H}'$, blanket retention passes on $\mathcal{D}_t^{\mathrm{val}}$ if and only if full-ledger re-verification passes.
\end{proof}

\section{Prior-Protocol Robustness and Selected Multi-Backbone Calibration Tables}
\label{app:prior-study}

\paragraph{Prior-Protocol Multi-Effort Study and Protocol Differences.}
Prior to constructing the online equal-power benchmark of Section~\ref{sec:protocol}, we ran nine earlier multi-effort campaigns ($N=8$ worlds each; 256 streams total) across \texttt{GPT-6.1-Terra}, \texttt{GPT-6.2-Sol}, and \texttt{GPT-6.2-Astra} at four reasoning efforts (\texttt{low}, \texttt{medium}, \texttt{high}, \texttt{xhigh}). Seven campaigns (224 streams, Table~\ref{tab:u3-appendix}) tested the $2\times 2$ co-evolution grid, comparing \emph{Frozen} (\texttt{00}) against \emph{Structure Only} (\texttt{10}) and \emph{Unified Co-Evolution} (\texttt{11}). The \emph{Frozen} baseline still issued $95$--$109$ paid calls per cohort ($727$ calls across the seven cohorts) while disabling graph promotion, keeping its evaluation score identically $0.1228$. Two companion campaigns (32 streams total: 8 \emph{Direct} and 8 \emph{Self-Refine} streams per effort) ran an unconstrained legacy bare-LLM reference on \texttt{Astra} (\texttt{high} Direct: $0.9513$, $+30.74$ pp over legacy Hegel $0.6439$; \texttt{xhigh} Direct: $0.9710$, $+26.68$ pp over legacy Hegel $0.7042$).

Two major protocol differences distinguished that legacy study from Section~\ref{sec:protocol}: (i) legacy \emph{Direct} received all 150 exploration points jointly in a single offline call across four generations without continual online scoring, whereas (ii) the legacy sequential harness used generation-level promotion gating (with generation-level promotion rejections). Moving to online continual scoring ($\bar{U}_{\mathrm{online}}$), per-domain atomic commits, and explicit separation of non-causal \emph{Offline Batch} from equal-power online baselines yielded the benchmark in Section~\ref{sec:protocol}. Across all seven legacy factorial cells in Table~\ref{tab:u3-appendix}, structural growth achieves unanimous $8/8$ ($p=0.00781$) gains over fixed-promotion \emph{Frozen} (\texttt{00}), while \texttt{11}$-$\texttt{10} policy increments remain modest.

\begin{table}[!htbp]
\centering
\caption{\textbf{Prior-Protocol Multi-Model and Multi-Effort Robustness Matrix ($N=8$ Worlds per Cell; 224 Factorial + 32 Legacy Bare-LLM Streams = 256 Total).} Every cell shows unanimous $8/8$ ($p=0.00781$) structural gains over fixed-promotion Frozen (\texttt{00}, 727 total calls across cohorts); \texttt{11}$-$\texttt{10} policy increments remain modest.}
\label{tab:u3-appendix}
\footnotesize
\setlength{\tabcolsep}{4pt}
\renewcommand{\arraystretch}{1.12}
\begin{tabular}{@{}llcccccc@{}}
\toprule
\textbf{Backbone} & \textbf{Effort} & \shortstack{\textbf{Frozen}\\(\texttt{00})} & \shortstack{\textbf{Struct.}\\(\texttt{10})} & \shortstack{\textbf{Unified}\\(\texttt{11})} & \textbf{$\Delta(\texttt{10}-\texttt{00})$} & \shortstack{\textbf{$\Delta(\texttt{11}-\texttt{00})$}\\($p$)} & \shortstack{\textbf{$\Delta(\texttt{11}-\texttt{10})$}\\($p$)} \\
\midrule
\texttt{GPT-6.2-Astra} & \texttt{low} & 0.1228 & 0.5792 & 0.6879 & $+0.4564$ & $+0.5651$ ($0.00781$) & $+0.1087$ ($0.109$) \\
\texttt{GPT-6.2-Astra} & \texttt{medium} & 0.1228 & 0.6450 & 0.6351 & $+0.5222$ & $+0.5123$ ($0.00781$) & $-0.0098$ ($0.813$) \\
\texttt{GPT-6.2-Astra} & \texttt{high}$^\dagger$ & 0.1228 & 0.6346 & 0.6439 & $+0.5118$ & $+0.5211$ ($0.00781$) & $+0.0094$ ($0.938$) \\
\texttt{GPT-6.2-Astra} & \texttt{xhigh}$^\dagger$ & 0.1228 & 0.6978 & \textbf{0.7042} & $+0.5750$ & $+0.5814$ ($0.00781$) & $+0.0064$ ($0.125$) \\
\texttt{GPT-6.2-Sol} & \texttt{medium} & 0.1228 & 0.6332 & 0.6636 & $+0.5104$ & $+0.5408$ ($0.00781$) & $+0.0304$ ($0.313$) \\
\texttt{GPT-6.2-Sol} & \texttt{xhigh} & 0.1228 & 0.6570 & 0.6725 & $+0.5342$ & $+0.5497$ ($0.00781$) & $+0.0155$ ($0.578$) \\
\texttt{GPT-6.1-Terra} & \texttt{high} & 0.1228 & 0.6463 & 0.6262 & $+0.5235$ & $+0.5034$ ($0.00781$) & $-0.0201$ ($0.375$) \\
\bottomrule
\end{tabular}
\par\smallskip\raggedright\footnotesize
$^\dagger$ Legacy companion bare-LLM campaigns (8 Direct + 8 Self-Refine streams per effort; 150 joint rows in 1 Direct call): Direct mean $0.9513$ (\texttt{high}) and $0.9710$ (\texttt{xhigh}).
\end{table}

\paragraph{Selected Multi-Backbone Nested Calibration Results.}
Complementing flagship \texttt{Astra} in Table~\ref{tab:probes}, Table~\ref{tab:nested-appendix} lists zero-LLM-call nested calibration across selected primary arms and sample sizes ($n \in \{4, 8, 16\}$) for \texttt{Sol} ($N=24$), \texttt{Terra} ($N=16$), and \texttt{Luna} ($N=16$). Across the displayed arms and sizes, the Hegel Machine leads every displayed $n=4$ and $n=8$ valid-prior comparison as well as every displayed $n=16$ adversarial-prior recovery cell, while showing the $n=16$ valid-prior compression trade-off against \emph{Flat Archive} on \texttt{Sol} and \texttt{Terra}.

\begin{table}[!htbp]
\centering
\caption{\textbf{Selected Multi-Backbone Zero-LLM-Call Nested Calibration Results (\texttt{Sol} $N=24$, \texttt{Terra} $N=16$, \texttt{Luna} $N=16$).} Reports frozen terminal states across primary online arms (plus \emph{Offline Batch} on \texttt{Sol}) at $n \in \{4, 8, 16\}$ calibration points.}
\label{tab:nested-appendix}
\resizebox{\textwidth}{!}{%
\renewcommand{\arraystretch}{1.08}
\begin{tabular}{@{}llccccc@{}}
\toprule
\textbf{Backbone ($N$)} & \textbf{Method} & \textbf{Valid $n\!=\!4$} $\uparrow$ & \textbf{Valid $n\!=\!8$} $\uparrow$ & \textbf{Valid $n\!=\!16$} $\uparrow$ & \textbf{Adv.\ $n\!=\!8$} $\uparrow$ & \textbf{Adv.\ $n\!=\!16$} $\uparrow$ \\
\midrule
\multirow{4}{*}{\texttt{GPT-6.2-Sol} ($N=24$)}
 & \textbf{Hegel (Full)} & \textbf{0.1371} & \textbf{0.2066} & 0.4697 & 0.5431 & \textbf{0.9698} \\
 & Flat Archive & 0.0017 & 0.1226 & \textbf{0.7930} & 0.0468 & 0.8847 \\
 & Bare Prefix & 0.0992 & 0.1001 & 0.5414 & 0.3185 & 0.9275 \\
 & Offline Batch (ref.) & 0.0000 & 0.0482 & 0.2669 & \textbf{0.6005} & 0.9357 \\
\midrule
\multirow{3}{*}{\texttt{GPT-6.1-Terra} ($N=16$)}
 & \textbf{Hegel (Full)} & \textbf{0.1048} & \textbf{0.2313} & 0.8321 & \textbf{0.2390} & \textbf{0.9113} \\
 & Flat Archive & 0.0000 & 0.0257 & \textbf{0.8874} & 0.0000 & 0.6325 \\
 & Bare Prefix & 0.0022 & 0.1076 & 0.8648 & 0.0586 & 0.6655 \\
\midrule
\multirow{3}{*}{\texttt{GPT-6-Luna} ($N=16$)}
 & \textbf{Hegel (Full)} & \textbf{0.0687} & \textbf{0.2706} & \textbf{0.8684} & 0.0624 & \textbf{0.9448} \\
 & Flat Archive & 0.0467 & 0.1518 & 0.7711 & 0.0000 & 0.5825 \\
 & Bare Prefix & 0.0000 & 0.1505 & 0.8573 & \textbf{0.0734} & 0.8399 \\
\bottomrule
\end{tabular}%
}
\end{table}

\paragraph{Per-Block Long-Horizon Real-World Replication Breakdown.}
Complementing the aggregate Table~\ref{tab:long-real-science}, Table~\ref{tab:long-per-block-appendix} lists all 12 backend--block combinations (six paired blocks per backend; 48 runs total) for completeness.

\begin{table}[!htbp]
\centering
\caption{\textbf{Complete Per-Block Long-Horizon Multi-Family Real-World Replication Results (48 Paired Runs).} Each stacked cell reports \textbf{Top:} Online Utility / Terminal Utility; \textbf{Bottom:} Per-Stream Pooled $R^2$ / API-Weighted Token Cost $C_{\mathrm{tok}}$ (in millions) for every suite--variant block across \texttt{GPT-6.2-Sol (high)} and \texttt{GPT-6.1-Terra (high)} in the same arm order as Table~\ref{tab:long-real-science}.}
\label{tab:long-per-block-appendix}
\footnotesize
\setlength{\tabcolsep}{4.5pt}
\renewcommand{\arraystretch}{1.28}
\begin{tabular}{@{}llcccc@{}}
\toprule
\textbf{Backend} & \textbf{Suite--Variant Block} & \textbf{Hegel (Full)} & \textbf{Flat Archive} & \textbf{Bare Prefix} & \textbf{Local Only} \\
\midrule
\multirow{6}{*}{\texttt{GPT-6.2-Sol}}
 & \shortstack[l]{NOAA 4-Gas\\($v=0$)} & \shortstack{$0.9588 / 0.9402$\\$0.9737 / \mathbf{0.886}$} & \shortstack{$\mathbf{0.9724} / 0.9499$\\$0.9699 / 1.131$} & \shortstack{$0.9635 / \mathbf{0.9660}$\\$\mathbf{0.9947} / 1.383$} & \shortstack{$0.9608 / 0.9336$\\$0.9565 / 1.103$} \\
\addlinespace[2.5pt]
 & \shortstack[l]{NOAA 4-Gas\\($v=1$)} & \shortstack{$\mathbf{0.9627} / 0.9416$\\$0.9595 / \mathbf{0.785}$} & \shortstack{$0.9273 / 0.9518$\\$0.9735 / 1.209$} & \shortstack{$0.9475 / \mathbf{0.9683}$\\$\mathbf{0.9934} / 0.822$} & \shortstack{$0.9614 / 0.9382$\\$0.9653 / 1.063$} \\
\addlinespace[2.5pt]
 & \shortstack[l]{C-MAPSS Fleet\\($v=0$)} & \shortstack{$\mathbf{0.9412} / \mathbf{0.8980}$\\$\mathbf{0.8948} / \mathbf{0.749}$} & \shortstack{$0.9393 / 0.8898$\\$0.8780 / 0.889$} & \shortstack{$0.9375 / 0.8905$\\$0.2011 / 1.305$} & \shortstack{$0.8961 / 0.8557$\\$0.8717 / 0.972$} \\
\addlinespace[2.5pt]
 & \shortstack[l]{C-MAPSS Fleet\\($v=1$)} & \shortstack{$\mathbf{0.9400} / 0.9098$\\$0.9347 / \mathbf{0.720}$} & \shortstack{$0.9398 / 0.9018$\\$0.9019 / 0.906$} & \shortstack{$0.9353 / \mathbf{0.9386}$\\$\mathbf{0.9864} / 0.911$} & \shortstack{$0.8945 / 0.8641$\\$0.7965 / 1.023$} \\
\addlinespace[2.5pt]
 & \shortstack[l]{Multi-Physics\\($v=0$)} & \shortstack{$\mathbf{0.9607} / 0.9131$\\$0.9656 / 1.476$} & \shortstack{$0.9483 / 0.9019$\\$0.9636 / \mathbf{1.322}$} & \shortstack{$0.9326 / \mathbf{0.9554}$\\$\mathbf{0.9793} / 1.491$} & \shortstack{$0.9553 / 0.9286$\\$0.9673 / 1.690$} \\
\addlinespace[2.5pt]
 & \shortstack[l]{Multi-Physics\\($v=1$)} & \shortstack{$0.9616 / 0.9191$\\$0.1571 / 1.576$} & \shortstack{$\mathbf{0.9624} / 0.9081$\\$0.9650 / 1.711$} & \shortstack{$0.9578 / \mathbf{0.9536}$\\$\mathbf{0.9697} / 1.867$} & \shortstack{$0.9551 / 0.9295$\\$0.9613 / \mathbf{1.568}$} \\
\midrule
\multirow{6}{*}{\texttt{GPT-6.1-Terra}}
 & \shortstack[l]{NOAA 4-Gas\\($v=0$)} & \shortstack{$0.9605 / 0.9383$\\$0.9700 / \mathbf{0.321}$} & \shortstack{$\mathbf{0.9729} / \mathbf{0.9635}$\\$\mathbf{0.9904} / 0.861$} & \shortstack{$0.9685 / 0.9566$\\$0.9866 / 0.849$} & \shortstack{$0.9538 / 0.9232$\\$0.9455 / 0.463$} \\
\addlinespace[2.5pt]
 & \shortstack[l]{NOAA 4-Gas\\($v=1$)} & \shortstack{$0.9616 / 0.9441$\\$0.9607 / \mathbf{0.329}$} & \shortstack{$\mathbf{0.9676} / 0.9543$\\$0.9797 / 0.853$} & \shortstack{$0.9448 / \mathbf{0.9548}$\\$\mathbf{0.9801} / 0.794$} & \shortstack{$0.9596 / 0.9299$\\$0.9520 / 0.471$} \\
\addlinespace[2.5pt]
 & \shortstack[l]{C-MAPSS Fleet\\($v=0$)} & \shortstack{$0.9385 / 0.8888$\\$0.8847 / \mathbf{0.421}$} & \shortstack{$\mathbf{0.9393} / 0.8905$\\$0.8774 / 0.683$} & \shortstack{$0.9281 / 0.8594$\\$-21{,}760 / 0.658$} & \shortstack{$0.9330 / \mathbf{0.8915}$\\$\mathbf{0.8969} / 0.423$} \\
\addlinespace[2.5pt]
 & \shortstack[l]{C-MAPSS Fleet\\($v=1$)} & \shortstack{$0.9363 / 0.8644$\\$-2.463 / \mathbf{0.377}$} & \shortstack{$\mathbf{0.9398} / \mathbf{0.9012}$\\$\mathbf{0.9014} / 0.718$} & \shortstack{$0.8132 / 0.8260$\\$-4.489 / 0.648$} & \shortstack{$0.9071 / 0.8788$\\$0.8430 / 0.429$} \\
\addlinespace[2.5pt]
 & \shortstack[l]{Multi-Physics\\($v=0$)} & \shortstack{$0.9456 / 0.9012$\\$0.9255 / \mathbf{0.618}$} & \shortstack{$\mathbf{0.9590} / 0.9177$\\$\mathbf{0.9656} / 1.299$} & \shortstack{$0.7926 / \mathbf{0.9227}$\\$0.9647 / 1.117$} & \shortstack{$0.9123 / 0.8783$\\$0.9447 / 0.630$} \\
\addlinespace[2.5pt]
 & \shortstack[l]{Multi-Physics\\($v=1$)} & \shortstack{$0.9543 / \mathbf{0.9245}$\\$\mathbf{0.9754} / \mathbf{0.547}$} & \shortstack{$\mathbf{0.9590} / 0.9237$\\$0.9501 / 1.135$} & \shortstack{$0.4872 / 0.7175$\\$0.9337 / 1.126$} & \shortstack{$0.9508 / 0.9141$\\$0.9659 / 0.590$} \\
\bottomrule
\end{tabular}
\end{table}

\section{Benchmark Mechanics, Verification Controls, and Contract-Integrity Audit}
\label{app:integrity}

Every experiment in Section~\ref{sec:results} was gated before execution by an automated contract verification suite covering world generation, epistemic invariants, benchmark execution, equal-power baselines, and numerical transport safety, enforcing six core experimental controls:
\begin{itemize}[leftmargin=1.5em,itemsep=1pt,topsep=2pt]
  \item \textbf{Optimizer Parity:} The shared canonical regularized symbolic fitter matches to machine precision on identical inputs, priors, and parameter bounds whether invoked by a Hegel theory node or a flat dictionary baseline.
  \item \textbf{Zero Leakage and Permutation Invariance:} Automated canary checks verify that no private family or regime label enters any public payload; stateless slot-keyed Gaussian noise guarantees exact invariance under arbitrary permutations of anonymized domain IDs.
  \item \textbf{Tolerance-Calibrated Retention and Temporal Separation:} Committed structural updates satisfy $\mathrm{RMSE}_o(\mathcal{H}') \le \tau_o$ on every previously validated obligation, while temporal drift isolates time-dependent regimes via explicit guards or $c_t$-dependent laws on observable time $c_t$.
  \item \textbf{Fault-Audited Blanket Parity:} Blanket localization includes pre-run fault-injection tests spanning five named fault modes (dropped dependency edge, missing dependency, stale certificate, skipped cache invalidation, and cache poisoning) alongside scheduled live full-ledger parity recomputations at episodes $\{1, \lfloor T/2 \rfloor, T{-}1\}$ on non-trivial revisions ($311$ scheduled full-ledger parity checks across $2{,}459$ blanket-logged revisions in all 144 instrumented controlled streams, with $0$ failures).
  \item \textbf{Schur Screening and Rational Singularity Safety:} Pure-likelihood Schur-complement Fisher diagnostics screen unobserved modifiers and unanchored gauges (Proposition~\ref{prop:schur}); finite-grid sampled pole checks screen candidate rational expressions on observed points and domain box corners across all campaigns, augmented with 257-point per-axis slices in later codebase revisions to screen grid-visible singularities during out-of-sample transport without guaranteeing pole-freedom between grid points.
  \item \textbf{Causal Provenance and Process Isolation:} Every episode enforces causal timestamp ordering ($t_{\mathrm{obs}} < t_{\mathrm{rev}} < t_{\mathrm{pred}} < t_{\mathrm{score}}$), wraps external LLM proposer calls in OS-level namespace isolation while deterministic numerical evaluation executes in the benchmark host process, logs complete per-call token accounting, and records SHA-256 directory checksums on completion.
\end{itemize}

\begin{table}[!htbp]
\centering
\caption{\textbf{Contract-Integrity Audit Across Experimental Suites Reported in Section~\ref{sec:results}.} All five controlled live suites, the zero-LLM ladder, and the 58-run frozen-implementation real-world campaign passed with zero runtime or verification errors and exact token accounting; the earlier unmodified short-archive suite (32 runs) achieved 31/32 clean completions alongside 1 affected run (3 logged $\log(1{+}\xi)$ domain errors).}
\label{tab:campaign-summary}
\resizebox{\textwidth}{!}{%
\renewcommand{\arraystretch}{1.08}
\begin{tabular}{@{}llcccc@{}}
\toprule
\textbf{Suite Role} & \textbf{Backbone / Setting} & \textbf{Worlds / Blocks} & \textbf{Streams} & \textbf{Total LLM Calls} & \textbf{Audit} \\
\midrule
Cross-Model Tier 1 & \texttt{GPT-6-Luna (high)} & 16 worlds & 64 & 1,031 & Passed \\
Cross-Model Tier 2 & \texttt{GPT-6.1-Terra (high)} & 16 worlds & 64 & 920 & Passed \\
Primary Confirmation & \texttt{GPT-6.2-Sol (high)} & 24 worlds & 96 & 1,191 & Passed \\
Paired $2\times 2$ Ablation + Self-Refine & \texttt{GPT-6.2-Sol (high)} & 24 worlds & 96 & 1,699 & Passed \\
Flagship Confirmation & \texttt{GPT-6.2-Astra (ultra)} & 16 worlds & 64 & 776 & Passed \\
Long-Horizon Scaling Stress Test & Zero-LLM ladder (8--256 ep) & 4 presets & 4 & 0 & Recorded \\
Short Real-World Validation (unmodified) & \texttt{GPT-6.2-Sol (high)} & 8 streams & 32 & 350 & 31/32 clean$^\star$ \\
Frozen Real-World Campaign (long + checks) & \texttt{Sol} \& \texttt{Terra (high)} & 12 blocks + checks$^\dagger$ & 58 & 2,099 & Passed$^\dagger$ \\
\midrule
\textbf{Total Benchmark Suite} & \textbf{4 synthetic tiers + real suites} & --- & \textbf{474 live$^\ddagger$} & \textbf{8,066} & \textbf{473/474 clean} \\
\bottomrule
\end{tabular}%
}
\par\smallskip\raggedright\footnotesize
$^\star$ Complete per-call weighted-token accounting ($8{,}484{,}973.4$ units) and 0 blanket failures; 1/32 stream (NASA Airfoil $v=1$, Hegel) logged 3 $\log(1{+}\xi)$ extrapolation errors.\\
$^\dagger$ Comprises 48 paired long-horizon runs ($T=48$--$56$; 6 blocks/backend), 2 upgrade-diagnostic runs ($T=56$), and 8 short-archive coverage runs ($T=14$--$18$): $2{,}099$ OS-isolated calls, 0 runtime or verification errors, $50{,}156{,}343.4$ exact API-weighted tokens, and $100\%$ validated-obligation retention across all 34 instrumented streams ($1{,}456$ episodes; retention metric not applicable to the 24 external-baseline streams).\\
$^\ddagger$ Comprises 402 online continual streams (312 controlled + 90 real-world) plus 72 non-causal \emph{Offline Batch} reference runs.
\end{table}

\paragraph{Backbone Specifications and Controlled-Tier Revision Changelog.}
All live campaigns invoked provider reasoning endpoints under provider-default reasoning decoding with explicit effort settings (\texttt{gpt-6-luna}, \texttt{gpt-6.1-terra}, and \texttt{gpt-6.2-sol} at \texttt{high}; \texttt{gpt-6.2-astra} at \texttt{ultra}), identical per-lineage budgets on controlled suites (24 LLM calls, 4 patches, 6 active queries of up to 4 points each, 1 retry, 2,400\,s call timeout), and default output pricing weight $w_{\mathrm{out}}=4.0$ (reflecting standard frontier output-to-input API ratios, swept over $[1, 8]$ in Section~\ref{sec:long-real-science}). Across the four controlled tiers (Table~\ref{tab:cross-model}), all arms within each tier shared one frozen code digest, while successive campaigns incorporated defensive numerical fixes without altering core \emph{Aufhebung} operators or scoring: Revision~1 (\texttt{Astra}) ran the baseline controlled engine; Revision~2 (\texttt{Sol}) added dense 257-point per-axis interior pole screening for rational expressions; Revision~3 (\texttt{Luna}) added guards against composing revoked wormhole chains, degenerate least-squares bounds, and unbound variables during read-only nested calibration; and Revision~4 (\texttt{Terra}) clamped out-of-bounds parameter initialization during concept canonicalization and lifting.

\paragraph{Auxiliary Frozen-Campaign Tallies (Excluded from Table~\ref{tab:long-real-science}).}
In the 2-run upgrade diagnostic on \texttt{GPT-6.2-Sol (high)} Multi-Physics $v=1$, replacing the earlier unbounded-prompt context and unary deferred adoption with bounded-prefix curation and $k$-ary deferred adoption reduced total input tokens by $41.1\%$ ($1{,}324{,}624 \to 780{,}236$), uncached input by $52.2\%$, peak single-call prompt by $64.4\%$ ($51{,}404 \to 18{,}298$), and API-weighted cost by $22.0\%$ ($1.972\text{M} \to 1.538\text{M}$). Completion tokens rose by $+30.0\%$ and wall-clock runtime rose by $+35.2\%$, while terminal utility rose by $+1.82$ pp ($0.9054 \to 0.9236$), retrospective utility rose by $+11.89$ pp ($0.5670 \to 0.6859$), and per-stream pooled $R^2$ rose by $+3.32$ pp ($0.8983 \to 0.9315$). In the 8 Hegel-only short-archive coverage runs over variant~0 of the four Section~\ref{sec:real-science} archives, \texttt{Sol} averaged $0.9521$ online utility, $0.9256$ terminal utility, and $29.9\%$ zero-call held-out success (4 runs), while \texttt{Terra} averaged $0.9176$ online utility, $0.8942$ terminal utility, $0.9213$ mean pooled $R^2$, and $31.7\%$ zero-call held-out success (4 runs), all with zero errors. Across all 58 frozen runs, instrumented Hegel graphs logged $140$ domain-level multi-arity concept bindings and upgrades including $35$ literal in-place version bumps ($31$ $C^{(1)}\to C^{(2)}$ and $4$ $C^{(2)}\to C^{(3)}$), alongside $100\%$ episode-level validated-obligation retention across all $1{,}456$ instrumented episodes ($608$ primary Hegel, $608$ primary Local Only, $184$ auxiliary updated-engine Hegel, and $56$ earlier unbounded control).

\section{Implementation, Live Fitting Pathways, and Numerical Qualifications}
\label{app:impl-notes}

{\small
To keep Section~\ref{sec:method} concise without omitting operational subtleties, this appendix records the exact pathway-level implementation details underlying Equations~\eqref{eq:dedup}--\eqref{eq:policy-roi} and Propositions~\ref{prop:schur}--\ref{prop:blanket}:

\begin{enumerate}[leftmargin=1.5em,itemsep=1pt,topsep=2pt]
  \item \textbf{Live MAP Prior Pathways and Baseline Precision Propagation (Section~\ref{sec:state}, Eqs.~\ref{eq:dedup}--\ref{eq:map-pool}):} All online agents invoke the same canonical regularized nonlinear least-squares optimizer (implemented via NumPy/SciPy). Along the Hegel Machine's executed benchmark pathways, partial pooling applies fixed donor-centered precision, nested calibration uses frozen or fixed-strength priors, direct shared-concept revisions warm-start from updated shared parameters without carrying a quadratic precision matrix across rounds, and mixed cascades optimize their own residual objective. By contrast, the \emph{Flat Archive} baseline can carry a local Gauss--Newton (empirical Fisher) Schur-marginalized precision approximation into its live and nested-calibration fits, computed over the active bound domain support incorporated at each concept update. Letting $J_\theta, J_\eta$ denote the Jacobians of pooled standardized predictions $f_{d}(\tilde{x}_{d,i}; \cdot) / \tilde{\sigma}_{d,i}$ at $\hat{\phi}=(\hat{\theta}, \hat{\eta})$ and $I_{\theta \mid \eta}^{\mathrm{data}} = J_\theta^\top J_\theta - J_\theta^\top J_\eta (J_\eta^\top J_\eta)^{+} J_\eta^\top J_\theta$, that fitter update computes
  \[
  \mu_{C'} = \hat{\theta},
  \qquad
  I_{\theta}^{\mathrm{post}} = I_{\theta \mid \eta}^{\mathrm{data}} + R_C^\top R_C = U \Lambda U^\top,
  \qquad
  R_{C'} = \Lambda_+^{1/2} U^\top,
  \]
  clamping eigenvalues $\le 10^{-9}$ to zero so rank-deficient directions remain unregularized (exact nonlinear posterior Hessians can differ whenever residual-times-second-derivative terms are nonzero).
  \item \textbf{Bit-Calibrated MDL Weights, Cap Constants, and Promotion Certificates (Section~\ref{sec:mdl}, Eq.~\ref{eq:mdl}):} Table~\ref{tab:mdl-weights} lists the structural bit weights and ordered unresolved-anomaly penalty used by $L_{\mathrm{graph}}(\mathcal{H}')$ and $L_{\mathrm{NLL}}(\mathcal{D}_t \mid \mathcal{H}')$ (configured noise-scale ratio default $q = 0.20$, distinct from realized $\sigma_o / \tau_o$). Every AST node pays $0.5$ bits, with numeric literals charged $0.125$ bits per character of their decimal string representation for floating-point values and $0.25\lfloor \log_2|v| + 1 \rfloor$ bits for nonzero integers ($0$ for $v=0$); canonical fixed constants (parameters fixed with equal bounds at $0$, $1$, or $-1$ within numeric tolerance) pay $0$ parameter bits. Structural promotion paths emit a data-computed conservative-extension certificate over bound nodes and obligations enforcing $100\%$ historical preservation, anti-bloat, required promotion relations, retroactive-projection checks when evaluated, and strict MDL decrease on \emph{Collapse}, while logging six quantitative audit metrics (old-success preservation, residual explanation gain, limiting-case reduction fidelity, MDL compression delta, novel-prediction readiness, and max historical regression).
  \item \textbf{Schur Screening Finite-Precision Truncation (Section~\ref{sec:mdl}, Proposition~\ref{prop:schur}):} As a local first-order diagnostic evaluated at $\hat{\phi}$ (with default absolute precision floor $\epsilon_{\mathrm{schur}} = 10^{-6}$), Proposition~\ref{prop:schur} screens continuous local collinearities rather than discrete global symmetries or degenerate evaluation points (e.g., $\hat{a}=0$). While Proposition~\ref{prop:schur} blocks every exact collinearity in exact arithmetic, the numerical analyzer computes $[I_{\mathrm{data}}]_{-j,-j}^{+}$ via a truncated pseudoinverse with relative singular-value cutoff $10^{-8}$ on the Fisher submatrix. Extreme ill-conditioned collinearities whose compensating Gram singular value falls below that cutoff (such as $[e_1, 10^{-5}e_2, e_2]$, where column norm $10^{-5}$ gives a relative Fisher-submatrix singular value of $10^{-10} < 10^{-8}$) can therefore pass numerically even though exact algebra rejects them.
  \item \textbf{Blanket Bookkeeping vs.\ Runtime Execution (Section~\ref{sec:blanket}, Proposition~\ref{prop:blanket}):} Proposition~\ref{prop:blanket} establishes retention pass/fail parity under certified bounds rather than universal closed-form Lipschitz constants or exact MDL score equality across nonzero boundary cuts. Cached $L_{\mathrm{NLL}}$ reuse in Eq.~\eqref{eq:mdl} agrees \emph{exactly} with full recomputation on structurally decoupled components ($\delta_w = 0$), whereas nonzero boundary perturbations ($\delta_w > 0$) preserve retention pass/fail ($\mathrm{RMSE}_o(\mathcal{H}') \le \tau_o$) while perturbing $L_{\mathrm{NLL}}$ within the certified envelope. In our live engine, per-edge Lipschitz truncation ($L_e \varepsilon_e \le \mathrm{slack}(v)$) guides pre-revision inspection traversal, whereas the candidate verifier conservatively re-checks all affected executable dependencies and routing obligations while logging combined perturbation certificates.
  \item \textbf{Contextual Policy $\pi_t$ Head Parameterization and Fallback Anchoring (Section~\ref{sec:aufhebung}, Eq.~\ref{eq:policy-roi}):} For each operator family $a \in \mathcal{A}$, $\pi_t$ computes base pass probability $\hat{p}_a^{(0)} = \sigma(w_{p,a}^\top \psi_t)$ (fit via $L_2$-anchored logistic IRLS), clipped base reward $\hat{r}_a^{(0)} = \mathrm{clip}(w_{r,a}^\top \psi_t,\, 0.05,\, 1.50)$ (fit via $L_2$-anchored ridge regression), and expected verification cost $\hat{v}_a(\psi_t)$ from an $L_2$-anchored log-link quasi-Poisson IRLS head $w_{c,a}$. Adding delayed cross-domain reuse credit $c_a^{\mathrm{del}}$ and abstraction-debt bias $b_a^{\mathrm{abs}}$ yields the bonus-adjusted reward $\hat{r}_a(\psi_t) = \mathrm{clip}(\hat{r}_a^{(0)} + c_a^{\mathrm{del}} + b_a^{\mathrm{abs}},\, 0.05,\, 2.50)$ and adjusted pass probability $\hat{p}_a = \min(0.995,\, \hat{p}_a^{(0)} + 0.25\min(1,\, c_a^{\mathrm{del}} + b_a^{\mathrm{abs}}))$ whenever those bonuses are positive. At generation boundaries, passing rewards combine immediate and delayed terms via $r_t = r_t^{\mathrm{imm}} + \lambda_{\mathrm{del}} r_t^{\mathrm{del}}$ (without counterfactual imputation); if an executed family records failures with zero passes, its reward head refits on those executed steps under doubled $L_2$ prior anchoring (complete default hyperparameters, prior centers, and update routines are frozen in the companion policy module).
  \item \textbf{Long-Horizon Proposal Serialization, Multi-Arity Adoption, and Singular-Primitive Safety (Section~\ref{sec:long-real-science}):} On long multi-family benchmarks ($T=48$--$56$), \emph{Hegel (Full)} pairs a stable append-only system/schema prefix with an estimated $6{,}500$-token public-context target covering the pinned current observation plus a prioritized living-graph neighborhood digest (active blanket nodes, top relevant Concept Contracts, transfer debt, and top-ranked domain summaries). This estimate can be exceeded when the pinned core cannot be trimmed, and fixed system instructions and output schemas sit outside it, which accounts for observed full prompts of $17.4$--$20.8\text{K}$ tokens (\emph{Local Only} shares this serialization without cross-domain graph summaries). By contrast, external \emph{Bare Prefix} omits archived model state entirely and serializes accumulating public observations with residual diagnostics, per-domain groupings, and context metadata ($25.4$--$25.6\text{K}$ peak), whereas \emph{Flat Archive} serializes both that observation/diagnostic payload and its full unbudgeted archive state (fitted domain models, shared families, parameter bounds, and precision matrices; $50.5$--$59.1\text{K}$ peak). Deferred concept adoption extends instantiation to $k$-ary contracts and stale-binding version upgrades ($C^{(1)} \to C^{(2)}$ and $C^{(2)} \to C^{(3)}$) up to 8 candidate target domains per trigger, accepting only revisions that satisfy retention and improve Eq.~\eqref{eq:mdl}. Singular-primitive domain checks reject shifted arguments violating $\log(1{+}\xi)$ ($\xi > -1$), $\sqrt{\xi}$ ($\xi \ge 0$), or fractional-power domains during wormhole transport. API-weighted token cost ($C_{\mathrm{tok}} = T_{\mathrm{unc}} + 0.1\,T_{\mathrm{cac}} + 4\,T_{\mathrm{out}}$) is summed at exact one-tenth-token precision prior to rounding, and all proposer calls execute inside identical isolated working directories.
\end{enumerate}

\begin{table}[!tbp]
\centering
\caption{\textbf{Bit-Calibrated MDL Representation Weights and Ordered Evidence Penalty Rules (Eq.~\ref{eq:mdl}).} Weights and ordered piecewise penalty rules used by $L_{\mathrm{graph}}(\mathcal{H}')$ and $L_{\mathrm{NLL}}(\mathcal{D}_t \mid \mathcal{H}')$ across all experiments (configured noise-scale ratio default $q = 0.20$, distinct from realized $\sigma_o / \tau_o$).}
\label{tab:mdl-weights}
\footnotesize
\setlength{\tabcolsep}{4.5pt}
\renewcommand{\arraystretch}{1.12}
\begin{tabularx}{\textwidth}{@{}>{\raggedright\arraybackslash}p{4.6cm}>{\raggedright\arraybackslash}X@{}}
\toprule
\textbf{Graph / Evidence Component} & \textbf{Bit Weight / Penalty Rule} \\
\midrule
Archived / unreferenced Concept Contract & $0.25$ bits (index-retention charge) \\
Archived / inactive domain predictor node & $0.35$ bits (index-retention charge) \\
Active / referenced Concept Contract & $1.5$ base $+$ AST bits $+ 0.5$/input role $+ 0.5$/dep.\ version $+$ $(1.0 + \text{num.\ bits})$/free param $+$ $(1.0 + \text{guard bits})$/guard \\
Active domain predictor node & $2.0$ base $+ 0.35$/feature role $+$ $(0.5 + |\text{map}|)$/domain map $+$ equation/AST bits $+$ guards \\
Wormhole call overhead & $0.75$ bits (Concept Contract call) vs.\ $6.0$ bits (ad-hoc domain-to-domain wormhole) \\
Non-identity affine gauge or local free param & $1.0 + \text{numeric bits}$ per non-identity scale ($\neq 1$), shift ($\neq 0$), or free local parameter \\
AST primitive \& numeric precision & $0.5$ bits/AST node; $0.125$ bits/char of decimal float string; $0.25\lfloor \log_2|v|+1 \rfloor$ bits for integer $v \neq 0$ ($0$ if $v=0$) \\
$L_{\mathrm{NLL}}$ ordered evaluation rule & Checked in order: (1a) structurally invalid return (bad status, empty path, or wrong length, including NaN no-predictor placeholders) on an existing obligation $o$ with \texttt{ever\_validated = False} and status in \{\texttt{unresolved}, \texttt{refuted}\} pays $(4.0 / \max(q, 10^{-3}))^2$ per row ($400$ per row, i.e., $400 / (2\ln 2) \approx 288.54$ bits/row at configured $q = 0.20$); (1b) structurally invalid on any other $o$ returns $+\infty$; (2) structurally valid with any non-finite value returns $+\infty$; (3) structurally valid and finite pays standardized squared residuals scaled by $\sigma_o = \max(\sigma_o^{\mathrm{pub},+},\, \max(q, 10^{-4})\max(\tau_o, 10^{-6}),\, 10^{-6})$ (separate hard retention gate enforces $\mathrm{RMSE}_o \le \tau_o$ on every $o \in \mathcal{D}_t^{\mathrm{val}}$) \\
\bottomrule
\end{tabularx}
\end{table}
}

\end{document}